%% file: main.tex
\documentclass[10pt,twocolumn,letterpaper]{article}

\usepackage{qhformat}
\usepackage{multirow}
\usepackage{booktabs}
\usepackage{cuted}
\usepackage{caption}

\definecolor{cvprblue}{rgb}{0.21,0.49,0.74}
\usepackage[pagebackref,breaklinks,colorlinks,allcolors=cvprblue]{hyperref}
\input{supplement/setup.tex}

\title{QH Align: Pre-Adaptation Selection of Vision Language Action Models via First-Step Noise--Representation Alignment}

\author{
Zheyu Lin$^{1,3}$ \quad
Tianle Shi$^{2,3}$ \quad
Xiaolong Wu$^{3}$ \quad
Songlin Dong$^{3}$ \\
Xinyuan Chang$^{4}$ \quad
Xin Geng$^{1}$ \quad
Zhiheng Ma$^{3}$ \\[3pt]
$^{1}$Southeast University \quad
$^{2}$Shenzhen University \\
$^{3}$Shenzhen University of Advanced Technology \quad
$^{4}$Alibaba Group \\[3pt]
{\small\textbf{Project Page:}
\url{https://linzheyu1298.github.io/QH_Align_Project_Page/}}
}

\begin{document}
\maketitle

\begin{strip}
  \centering
  \includegraphics[width=\textwidth]{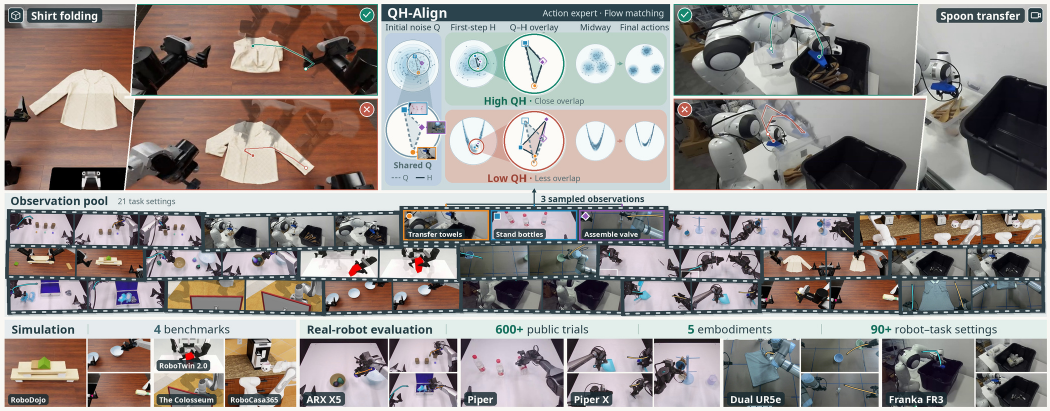}
  \captionof{figure}{\textbf{QH Align for pretrained VLA base selection.}
    The center illustrates how the geometry of the initial noise \(Q\)
 is reflected in the first-call hidden states \(H\) of the flow -matching action expert. Each color pairs one of three task observations with a noise sample. The dashed triangle connects the initial noise samples \(Q\), and the solid triangle connects their corresponding hidden responses \(H\) from the action expert's first call in action generation space. Each side shows how far apart two samples are. When a close pair in \(Q\) stays close in \(H\) and a distant pair stays distant, the triangles have similar shapes. Close overlap illustrates high QH Align, and a change in shape illustrates lower alignment. QH Align measures this agreement using linear CKA on the full representations.}
  \label{fig:teaser}
\end{strip}

\begin{abstract}
Selecting a pretrained vision-language-action (VLA) base for a new deployment typically requires costly adaptation and closed-loop evaluation. Public rankings provide useful but incomplete evidence, as model ordering may change across settings and some candidates lack external scores. We introduce QH Align, an offline, deployment-conditioned score that compares heterogeneous frozen action generators using partial target demonstration observations. By reusing each model's native initial noise across observations, QH Align measures the alignment of noise-sample relationships with first-call action-head input representations using linear centered kernel alignment. Scoring requires no target action labels, parameter updates, or closed-loop rollouts. Across four simulation benchmarks, QH Align reduces mean direct-selection regret to $1.43$ percentage points (pp), versus over $23$ pp for $S^2$ and random selection. In cross-simulation comparisons, its top-two shortlists retain the target winner in all 20 cases, versus 14 for transferred source leaderboards. When external scores cover only six of 22 candidates, QH-guided shortlist completion reduces verified regret from $10.83$ to $2.81$ pp relative to random filling. Real-robot evaluations further assess deployment-specific selection and distinguish models with different action-pretraining recipes under a shared architecture. These results support early noise--representation alignment as complementary evidence for budgeted pre-adaptation selection.
\end{abstract}

\section{Introduction}
Large-scale, multi-source action pretraining has produced vision-language-action (VLA) base models with diverse architectures, training data, and action-generation mechanisms~\cite{black2025pi05}. These models provide starting points for downstream adaptation, yet their relative value often becomes clear only after posttraining and closed-loop evaluation. Adapting and evaluating every candidate is costly.
This raises a practical question: which pretrained bases should be retained for adaptation to a new deployment?

Existing public benchmarks provide useful performance records, but their rankings may not reliably transfer to new deployment settings. Differences in robot embodiments, perception and control interfaces, task collections, and evaluation protocols can change the relative advantages of pretrained bases~\cite{playground2026sim2real,jiang2026benchmarkaudit}. Although rankings may retain substantial agreement across settings, misorderings among leading candidates can exclude strong models from a limited shortlist. Public records also cover only a subset of available candidates, leaving others without comparable performance evidence. Both limitations matter for model selection: once a strong candidate is excluded, subsequent verification cannot recover it. Alternative methods rely on closed-loop evaluations or additional evidence, such as target action labels, annotated environment states, or reference motion. These requirements may be difficult to satisfy during pre-adaptation screening~\cite{
li2025simpler,li2025worldeval,sun2026beyondvalidationloss,kim2026race,xie2026sensorimotor}. However, a new deployment is rarely completely unobserved. A few observations from partial target demonstrations may reveal object configurations, language instructions, robot states, and operating conditions, even when target actions and complete task outcomes are unavailable. Such observations allow frozen models to be examined directly under target conditions. We therefore study whether limited target observations can support the selection of pretrained bases for a broader downstream task collection. Our objective is to identify a shortlist of pretrained bases for adaptation and verification over the full target task collection, while minimizing the risk of excluding high-value candidates.

Our approach is based on the intuition that a pretrained stochastic action generator may already contain reusable structure for organizing possible actions, even before learning the target deployment. Its native initial noise provides a controlled reference for examining this structure. We ask whether relationships among the same noise samples remain recognizable in early action representations across different target observations. We hypothesize that such relational consistency reflects pretrained action organization that may remain useful during downstream adaptation. When this organization is preserved under target conditions, adaptation may focus more on target-specific conditioning and details; otherwise, more substantial changes to the internal action representation may be needed.

Motivated by this intuition, we introduce QH Align, an offline score for selecting heterogeneous frozen VLA bases before target adaptation. Given observations from partial target demonstrations, we reuse each model's native initial-noise samples across observations and record the representation before the action output head during the first network call. We then compare the pairwise relations among the initial noise samples with the corresponding relations among the hidden representations using centered kernel alignment (CKA)~\cite{kornblith2019similarity}. The score quantifies the extent to which noise-related structure is preserved in early action representations under target-conditioned forward passes. It requires one frozen checkpoint per candidate and offline forward passes, without target action labels, gradient updates, or closed-loop execution. Each candidate is queried through its native generation interface and noise distribution.

We evaluate QH Align on four simulation benchmarks---RoboDojo~\cite{chen2026robodojo}, RoboTwin~\cite{chen2026robotwin2}, RoboCasa365~\cite{nasiriany2026robocasa365}, and RoboColiseum~\cite{yin2026geniesim30,huang2026frontierllmsenterworld}---and multiple real-robot settings. Spearman's $\rho$ measures full-ranking agreement, rank-biased overlap (RBO)~\cite{webber2010rbo} emphasizes leading candidates, and selection regret $R(L,T)$ measures the final performance loss after verifying a top-$L$ shortlist on $T$ shared tasks. We further investigate cross-benchmark ranking disagreement, model screening from partial target observations, and the complementary use of target-conditioned QH Align scores and public performance records for candidate coverage and cross-setting selection. Finally, we examine models trained with different data recipes under a shared architecture and conduct ablations on sampling positions, representation locations and alignment metrics.

Across four simulation benchmarks, QH Align reduces mean direct-selection regret to $1.43$ percentage points (pp), compared with over $23$ pp for both $S^2$ and random selection. It also achieves substantially better agreement among leading candidates, with a benchmark-macro RBO of $0.731$, compared with $0.124$ for $S^2$. In cross-simulation comparisons, it retains the target winner in all 20 top-two shortlists, compared with 14 for transferred source leaderboards. When external records cover only six of 22 Dojo candidates, using QH Align to fill missing shortlist slots reduces verified regret from $10.83$ to $2.81$ pp relative to random filling. Real-robot experiments further assess deployment selection and show that early alignment can distinguish different action-pretraining recipes within a shared architecture. These findings support QH Align as an offline source of model evidence for budgeted pre-adaptation selection.

Our contributions are summarized as follows:
\begin{itemize}
     \item We formulate pre-adaptation selection problem of heterogeneous VLA under sparse target observations, limited verification budgets, and incomplete external rankings.

    \item We introduce QH Align, an offline score for heterogeneous frozen bases that measures alignment between pairwise relations in initial action noise and first-call hidden representations, requiring no target action labels, gradient updates, or closed-loop execution.

    \item We demonstrate the decision value of QH Align across simulation and real-robot settings. It supports competitive model shortlists, improves candidate retention across environments, and reduces selection regret when public model records are incomplete.
\end{itemize}

\section{Related work}
\paragraph{Action Policy Selection and Transferability Estimation}
SIMPLER and WorldEval require closed-loop execution in a simulator and a learned world model, respectively, which puts both in the verification stage of our
protocol~\citep{li2025simpler,li2025worldeval}. Offline selectors avoid
rollouts but still need action evidence. The quantile criterion of
\citet{sun2026beyondvalidationloss} requires repeated, completed action
samples and a paired expert action at each observation. Our first-step
queries stop before action generation is complete. RACE needs ordered
successful reference trajectories to calibrate and accumulate action
deviations, which isolated observation anchors cannot
supply~\citep{kim2026race}. Transferability estimators can score frozen models before adaptation,
but require inputs beyond our observations. LogME supports continuous
regression given paired target actions, and state-decoding probes require
annotated environment states. Both forms of supervision are outside our
screening inputs~\citep{you2021logme,dong2026environmentstructure}.
LEEP requires class probabilities that continuous action heads do not
produce~\citep{nguyen2020leep}. Task2Vec needs source-task embeddings or
prior transfer outcomes to turn a target-task embedding into a candidate
ranking. Our protocol provides neither for the released
bases ~\citep{achille2019task2vec}. BVL ~\cite{sun2026beyondvalidationloss}
normalizes held-out action-error quantiles across checkpoints from the same
supervised pretraining run. It selects the checkpoint for posttraining by
minimizing the larger of the coverage and reliability risks. Our setting
provides one checkpoint per independently released action-pretrained base,
leaving the within-run checkpoint series required for normalization unavailable.

\paragraph{Representation Alignment in Robotic Perception and Control}
Representation alignment in robotics studies how different feature spaces encode shared structure for perception and control. Kornblith and Huh et al.\cite{kornblith2019similarity,huh2024platonic} quantify alignment through relations among matched samples. Balestriero and LeCun \cite{balestriero2026jepa} derive conditions under which shared positive pairs lead independently trained JEPAs to recover a common geometry. In VLAs, Spatial Forcing and RIGID \cite{li2026spatialforcing,zhu2026rigid} transfer 3D structure into visual features, with RIGID matching pairwise feature relations. Xu et al.\cite{xu2026semanticanchoring} align a shared component of action representations with manipulation semantics and retain a separate component for execution details. The value of shared structure for reuse can be seen when the task or the control interface changes. XSkill \cite{xu2023xskill} aligns human and robot video embeddings through shared skill prototypes and recombines learned skills for unseen tasks. UniAct keeps its learned action representation fixed while fitting control heads for a new robot \cite{zheng2025uniact}. These studies motivate our focus on which relations remain consistent in action representations as task conditions change.
Concurrent work ($S^2$) \cite{xie2026sensorimotor} compares neighborhoods defined by sensory embeddings and recorded robot motion. It scores fine-tuned VLAs and separately assesses raw VLMs and frozen vision encoders before policy training. QH Align measures alignment between initial noise and early action representations in released action-pretrained bases before target adaptation.

\begin{figure*}
    \centering
    \includegraphics[width=1\linewidth]{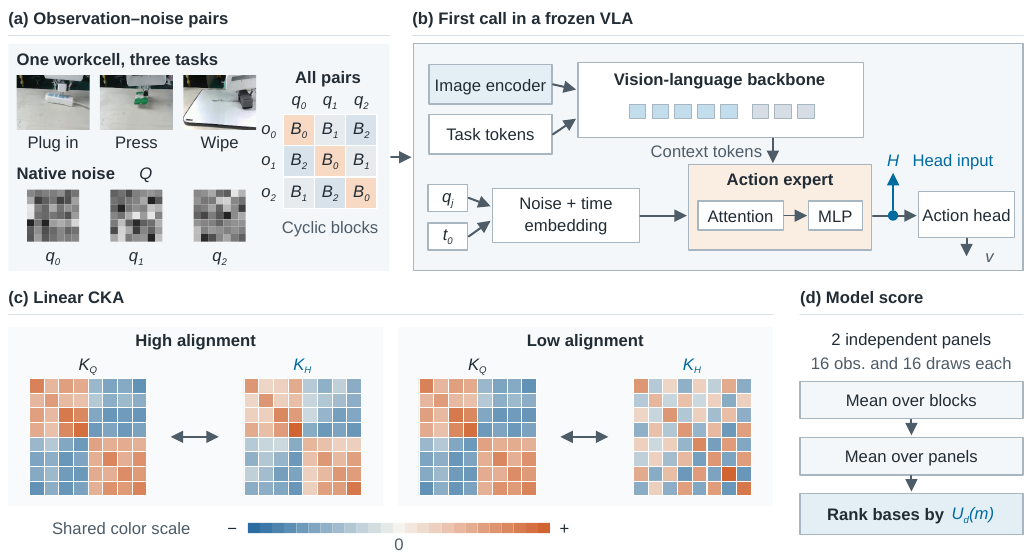}
    \caption{\textbf{QH Align for pre-adaptation VLA selection.}
    \textbf{(a) Observation--noise pairing.}
    Target observations from multiple tasks are paired with each model's native noise samples. The full query grid is divided into cyclic blocks, each containing every observation and noise sample once.
    \textbf{(b) First-call readout.}
    Each pair enters the frozen VLA; hidden state $H$ is extracted at the action-head input before any sampling update.
    \textbf{(c) Relational alignment.}
    Within each block, row-normalized $Q$ and $H$ form centered similarity matrices $K_Q$ and $K_H$. Each cell represents the relationship between two samples: orange is positive, blue negative, and white near zero. High alignment measured by linear CKA means matching relational patterns across matrices.
    \textbf{(d) Model scoring.}
    Alignment is averaged over blocks and two independent panels, yielding $U_d(m)$ to rank candidate bases.}
    \label{fig:qh-method}
\end{figure*}

\section{Methodology}
\textbf{Motivation.}
To assess a pretrained VLA base before target adaptation,
we examine how its frozen action generator responds to a
small set of target demonstration observations.
The generator's native initial noise $Q$ provides a
controlled reference: reusing the same noise samples
across observations allows us to examine its pretrained
structure under different target conditions. We extract the hidden representation $H$ at the
action-head input during the first network call,
where observation conditions and initial noise jointly
influence action generation.
Our intuition is that reusable pretrained action
structure may be reflected in how pairwise relationships
among noise samples persist in $H$ as observations vary.
Pairwise relational alignment measures this consistency
across representation spaces~\citep{kornblith2019similarity}.
Aggregating alignment over mixed-observation blocks
yields a model-level score of noise-related structural
preservation under target conditions.
Figure~\ref{fig:qh-method} summarizes the pipeline.

\textbf{Theoretical Highlights.}
Before detailing the algorithm, we summarize three formal results from our theoretical analysis (Secs.~\ref{sec:formulation}--\ref{sec:app-c}) that directly answer the three core design questions behind QH Align, without requiring the full derivations.

\textbf{\emph{Why noise?}}
In a stochastic action generator, native initial noise $Q \sim \mathcal{N}(0, I_{d_q})$ is drawn independently of observations ($Q \perp O$), providing every target scene with an identical, label-free input coordinate frame. Let $X = Q/\|Q\|_2$ denote the unit-normalized noise. Even when a policy's reusable action variations occupy only a low-dimensional subspace ($k \ll d_q$)---captured by an observation-averaged linear response $B \in \mathbb{R}^{k \times d_q}$---isotropy of $X$ guarantees that ambient Euclidean distance in noise space acts as an unbiased ruler for the shared response (Sec.~\ref{sec:geometry}):
\begin{equation}
\mathbb{E}\!\left[\|B(X - X')\|_2^2 \mid \|X - X'\|_2 = \ell\right]
= \frac{\|B\|_F^2}{d_q}\,\ell^2.
\label{eq:theory-why-noise}
\end{equation}
Thus, pairs of noise draws separated by a larger distance in $Q$ probe proportionally larger separations along the model's shared sensitive directions, without requiring target action labels or explicitly estimating the action subspace.

\textbf{\emph{Why first-step readout?}}
Consider a straight-line Flow Matching generator with latent demonstration actions $L$ under observation $O=o$, conditional mean $\mu_o^L = \mathbb{E}[L \mid O=o]$, and covariance $\Sigma_o^L = \operatorname{Cov}(L \mid O=o)$. Along the reference path $s_t = (1-t)q + t\mu_o^L$, the Bayes-optimal velocity satisfies (Sec.~\ref{sec:flow-matching}):
\begin{equation}
\begin{aligned}
v^\star(q, 0, o) &= \mu_o^L - q, \\
v^\star(s_t, t, o) &= \mu_o^L - q + t\,\Sigma_o^L q + o(t),
\end{aligned}
\label{eq:theory-why-first-step}
\end{equation}
as $t \downarrow 0$. At $t=0$, pairwise velocity differences satisfy $\|v^\star(q,0,o) - v^\star(q',0,o)\|_2 = \|q - q'\|_2$, anchoring all observations to a common starting geometry; immediately after onset, the leading correction modulates $q$ directly through the learned action covariance $\Sigma_o^L$. Reading out the first-call hidden state $H_0(o,q)$ (from which shared action variations are linearly readable under Assumption~H1, Sec.~\ref{sec:h1}) exposes this early covariance-shaped organization in a single forward pass, before iterative solver updates entangle the initial-noise reference.

\textbf{\emph{Why alignment?}}
Let $Y = H_0/\|H_0\|_2$ denote the unit-normalized first-call hidden state and $W \in \mathbb{R}^{d_h \times k}$ ($W^\top W = I_k$) the shared hidden subspace. Under cross-observation compatibility (Assumption~H2) and $Q \perp O$, mixing observations cancels scene-specific mean shifts so the shared response survives cleanly in cross-covariance, $W^\top \operatorname{Cov}(Y, X) = B/d_q$ (contributing $\|B\|_F^2 / d_q^2$ to the population CKA numerator; Sec.~\ref{sec:cross-cov}). On any $n$-query mixed-observation block with centered Gram matrices $K_Q, K_H$ (equivalently, identically centered squared-distance matrices on the unit sphere), linear CKA compares heterogeneous architectures without matching dimensions and decomposes orthogonally as (Sec.~\ref{sec:decomposition}):
\begin{equation}
\mathrm{CKA}
= \underbrace{\frac{\sqrt{r(K_Q)\,r(K_H)}}{n-1}}_{\mathrm{Rank}}
+ \underbrace{\frac{\langle E_Q,E_H\rangle_F}{\|K_Q\|_F\,\|K_H\|_F}}_{\mathrm{Rel}},
\label{eq:theory-why-alignment}
\end{equation}
where $r(K) = (\operatorname{tr} K)^2 / \|K\|_F^2$ is the effective rank and $E_M = K_M - \frac{\operatorname{tr}(K_M)}{n-1} C_n$ ($M \in \{Q, H\}$) subtracts the uniform random-permutation baseline. Both terms are directly tied to pre-adaptation base selection: $\mathrm{Rank}$ reflects whether the frozen representation keeps capacity spread across multiple independent variation directions rather than collapsing onto a narrow subspace, providing a richer basis to reuse across multi-mode target tasks; $\mathrm{Rel}$ verifies that this spread is not merely unorganized variance, but preserves a coherent, cross-observation coordinate system with the initial noise beyond chance, so downstream adaptation can focus on target-specific calibration rather than rebuilding internal action organization from scratch. Full derivations, spectral-representativeness boundaries, and the downstream adaptation hypothesis are given in Secs.~\ref{sec:formulation}--\ref{sec:app-c}. Guided by these three answers, we now formalize the QH Align scoring procedure.

\textbf{Observation--Noise Queries.}
Let $m$ denote a candidate VLA base and
$\mathcal{O}_d=\{o_i\}_{i=0}^{n-1}$ a set of observations
sampled from partial demonstrations in deployment setting $d$.
For each frozen model $m$, we draw $n$ initial noise samples
$\mathcal{Q}_m=\{q_j\}_{j=0}^{n-1}$ from its native sampler.
We evaluate every observation with the same noise samples,
forming $n^2$ observation--noise pairs.
For each pair $(o_i,q_j)$, we record the hidden representation
$h_m(o_i,q_j)$ at the input to the action head during the first
action-network call, before any sampling update. This early readout exposes how the pretrained generator initially organizes noise and observation inputs, before iterative action refinement. Model-specific noise sampling, first-call readouts, and implementation details are provided in Supp.~Sec.~\qhsuppref{S10.1}.

\textbf{Mixed-Observation Alignment.}
We organize these queries into $n$ blocks.
Block $B_b$ pairs observation $o_i$ with noise
$q_{(i+b)\bmod n}$ for $i=0,\ldots,n-1$.
Thus, each block contains every observation and every noise
sample exactly once, while all $n$ blocks together cover
the full query grid. Mixing target observations within each block lets us
examine whether noise-related structure remains recognizable
across different operating conditions. For each block, let $\bar X_B$ contain the row-wise
unit-normalized features for $X\in\{Q,H\}$, where $Q$ denotes
the noise samples and $H$ their corresponding hidden
representations. With the centering matrix
$C_n=I_n-\frac{1}{n}\mathbf{1}\mathbf{1}^{\top}$,
we compute
\begin{equation}
\begin{aligned}
K_{X,B} &= C_n\bar X_B\bar X_B^\top C_n,\\
a_B &= \frac{\langle K_{Q,B},K_{H,B}\rangle_F}
{\|K_{Q,B}\|_F\|K_{H,B}\|_F}.
\end{aligned}
\label{eq:qh-block-alignment}
\end{equation}
Equation~\eqref{eq:qh-block-alignment} computes the
block-level linear CKA score $a_B$~\citep{kornblith2019similarity},
measuring agreement between pairwise sample relationships
in the noise and hidden representation spaces.

\textbf{Model-Level Scoring.}
We average the alignment over mixed-observation blocks
and sampling panels:
\begin{equation}
U_d(m)=
\frac{1}{|\mathcal{P}|}
\sum_{p\in\mathcal{P}}
\frac{1}{|\mathcal{B}_p|}
\sum_{B\in\mathcal{B}_p} a_B,
\label{eq:qh-panel-score}
\end{equation}
In Eq.~\eqref{eq:qh-panel-score}, $\mathcal{P}$ denotes
the independent sampling panels and $\mathcal{B}_p$
the mixed-observation blocks in panel $p$.
Our evaluation uses $n=16$ observations and noise samples
per panel, with two independent panels. While mixed-observation blocks capture relational consistency within a sampled query grid, independent panels reduce sensitivity to the particular target observations used for scoring. Further details on query-block construction, panel sampling, and score aggregation are provided in Supp.~Sec.~\qhsuppref{S10.2}. A higher $U_d(m)$ indicates stronger preservation of relationships in the early action representations across the sampled target conditions. Each model is scored independently using its native noise distribution and action interface. Motivated by the hypothesis that such relational consistency reflects reusable pretrained action organization, we rank candidate bases by $U_d(m)$ and evaluate its value through downstream model selection.

\section{Experiments}\label{experiments}

\subsection{Evaluation setup}\label{evaluation-setup}

\textbf{Selection setting.}
For each deployment setting $d$, we fix a candidate pool $\mathcal{M}_d$
and a target task collection $\mathcal{T}_d$. We score each frozen base
using partial target demonstration observations and evaluate its ranking
against aggregate downstream performance on the target collection. Candidate eligibility, checkpoint identities, evaluation protocols, and metric definitions are detailed in Supp.~Sec.~\qhsuppref{S11} (with the real-robot task atlas in Supp.~Sec.~\qhsuppref{S9}). Screening uses observation-only inputs and does not access target actions, success labels, rollout outcomes, or held-out evaluation scores. Evaluation outcomes are used only after the candidate ranking has been fixed.

\textbf{Metrics.}
Spearman's $\rho$ measures full-ranking agreement, and RBO ($p=0.5$)
emphasizes leading candidates. Regret $R(L,T)$ is the held-out
closed-loop performance gap between the best
candidate and the finalist selected from a top-$L$ shortlist after
$T$ shared verification tasks. $R(1,0)$ is direct selection without
verification. Top-two exclusion is the gap between the best candidate
in the full pool and the best shortlisted candidate on held-out tasks.

\textbf{Evaluation pools.}
We use RoboDojo (22 candidates), RoboTwin (11), RoboCasa365 (7), and
RoboColiseum (7-8/category), alongside six real-robot settings spanning 11
checkpoints. We retain each benchmark's native protocol
and audit checkpoint identities and task-level records.

\subsection{Model rankings across environments}
\label{model-rankings-across-environments}

\begin{figure*}
    \centering
    \includegraphics[width=1\linewidth]{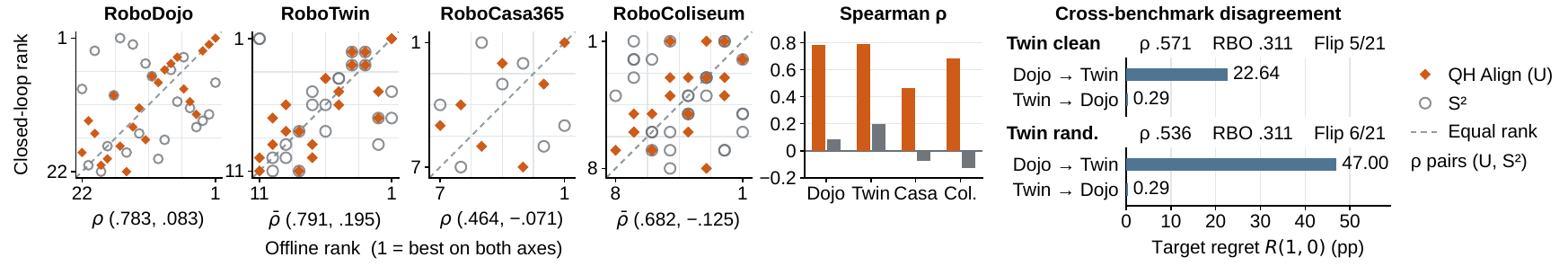}
    \caption{\textbf{Cross-benchmark ranking disagreement
and deployment-conditioned model ranking.}}
    \label{fig:sim-rankings}
\end{figure*}

\textbf{Cross-benchmark ranking disagreement.}
We first compare published rankings of seven pretrained bases shared
by RoboDojo and RoboTwin (Fig.~\ref{fig:sim-rankings}). Their rankings
retain partial agreement, but leading-candidate reversals can produce
substantial, direction-dependent target regret. This motivates
assessing frozen bases under the intended deployment conditions rather
than relying solely on a transferred ranking. Because the published
downstream evaluations can differ in specialization and checkpoint
revision, this comparison is descriptive rather than a controlled
same-policy transfer test.

\begin{table*}[t]
\centering
\small
\caption{\textbf{Simulation ranking evaluation.}
Dojo and Coliseum use progress scores; Twin uses success rates; Casa365 uses its overall score. Direct regret and top-two exclusion are in pp. Overall is a benchmark macro-average, averaging conditions within each one first.}
\label{tab:sim-rankings}
\vspace{-0.4mm}
\begingroup
\setlength{\tabcolsep}{2.4pt}
\begin{tabular*}{\textwidth}{@{\extracolsep{\fill}}llrrrrrrrrrrr@{}}
\toprule
\multirow{2}{*}{Benchmark} & \multirow{2}{*}{Setting}
 & \multicolumn{2}{c}{$\rho$ $\uparrow$}
 & \multicolumn{3}{c}{RBO $\uparrow$}
 & \multicolumn{3}{c}{Direct $R$ (pp) $\downarrow$}
 & \multicolumn{3}{c}{Top-two exclusion (pp) $\downarrow$} \\
\cmidrule(lr){3-4}\cmidrule(lr){5-7}\cmidrule(lr){8-10}\cmidrule(l){11-13}
 & & $S^2$ & $U$ & $S^2$ & Rand. & $U$ & $S^2$ & Rand. & $U$ & $S^2$ & Rand. & $U$ \\
\midrule
Dojo & All tasks & .083 & \textbf{.783} & .007 & .091 & \textbf{.959} & 13.75 & 16.78 & \textbf{0.00} & 13.75 & 12.84 & \textbf{0.00} \\
\addlinespace[2pt]
\multirow{2}{*}{Twin}
 & Clean      & .109 & \textbf{.773} & .116 & .182 & \textbf{.807} & 26.80 & 22.93 & \textbf{0.00} & 26.80 & 11.17 & \textbf{0.00} \\
 & Randomized & .282 & \textbf{.809} & .122 & .182 & \textbf{.809} & 25.38 & 40.88 & \textbf{0.00} & 25.38 & 20.43 & \textbf{0.00} \\
\addlinespace[2pt]
\multirow{4}{*}{Coliseum}
 & Instruction  & .179 & \textbf{.821} & .309 & .283 & \textbf{.357} & 19.44 & 15.28 & \textbf{2.77} & \textbf{0.00} & 6.28 & 2.77 \\
 & Manipulation & $-.071$ & \textbf{.786} & .252 & .283 & \textbf{.476} & \textbf{0.50} & 12.17 & \textbf{0.50} & 0.50 & 4.75 & \textbf{0.00} \\
 & Spatial      & $-.679$ & \textbf{.714} & .120 & .283 & \textbf{.315} & 34.06 & 26.57 & \textbf{14.17} & 34.06 & 17.12 & \textbf{14.17} \\
 & Robustness   & .071 & \textbf{.405} & \textbf{.283} & .249 & .266 & 15.94 & 14.13 & \textbf{5.44} & \textbf{0.00} & 7.11 & 5.44 \\
\addlinespace[2pt]
Casa365 & - & $-.071$ & \textbf{.464} & .127 & .283 & \textbf{.803} & 35.50 & 27.33 & \textbf{0.00} & 35.50 & 18.41 & \textbf{0.00} \\
\addlinespace[2pt]
\midrule
\textbf{Overall} & - & 0.021 & \textbf{0.680} & 0.124 & 0.208 & \textbf{0.731} & 23.21 & 23.26 & \textbf{1.43} & 21.00 & 13.97 & \textbf{1.40} \\
\bottomrule
\end{tabular*}
\endgroup
\end{table*}

\textbf{Simulation model rankings.}
We next compare target-conditioned $U$ with $S^2$ and uniform random
against downstream rankings within each benchmark
(Table~\ref{tab:sim-rankings} and Fig.~\ref{fig:sim-rankings}).
Across the simulation pools, $U$ shows stronger full-ranking agreement
than $S^2$ and generally preserves leading candidates. The Coliseum
conditions also show that favorable overall correlation does not
always imply the lowest selection regret, motivating the decision
analysis below. Cross-benchmark candidate matching and extended ranking comparisons are provided in Supp.~Secs.~\qhsuppref{S1.3} and~\qhsuppref{S12.1}.

\textbf{Partial target-task coverage.}
On Twin, we hold the observation budget fixed while sampling from
one to eight target tasks and evaluating each ranking on the same
full 50-task collection. Limited coverage can retain useful
shortlists, while increasing coverage does not consistently improve
the final choice. Full coverage results and sampling-variation analyses are provided in Supp.~Secs.~\qhsuppref{S1.1} and~\qhsuppref{S12.2}.

\begin{figure}[t]
    \centering
    \includegraphics[width=0.85\columnwidth]
    {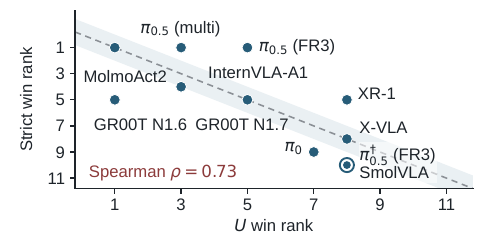}
    \caption{\textbf{Real-robot rank correspondence.}
    Spearman correlation between $U$-based and
    strict-success-based win-fraction ranks across
    11 checkpoints. Lower ranks indicate better
    performance. Two checkpoints share the
    same rank pair are represented
    by a concentric marker.}
    \label{fig:real_robot_rank}
\end{figure}

\begin{table}[!t]
\centering
\caption{\textbf{Selection methods on the unified real-robot pool.} The two rank columns give \(\rho\) / RBO against the corresponding reference in Fig~\ref{fig:real_robot_rank}. Win fraction and direct \(R\) score each setting's first choice on its full task set under strict success, averaged equally across four protocols. Regret is in pp.}\label{tab:unified-selection}
\vspace{-1.5mm}
\begingroup
\setlength{\tabcolsep}{2.8pt}
\footnotesize
\begin{tabular}{@{}lrrrr@{}}
\toprule
Method & Strict \(\uparrow\) & Task-wise \(\uparrow\) & Win \(\uparrow\) & Direct \(R\) \(\downarrow\) \\
\midrule
\textbf{Baselines} &  &  &  &  \\
Larger model & .620 / .398 & .609 / .425 & .875 & .83 \\
External rank & .248 / .374 & .411 / .485 & .750 & 6.77 \\
Fixed \(\pi_{0.5}\) & .153 / .382 & .203 / .479 & .750 & 6.77 \\
Uniform random & .000 / .184 & .000 / .186 & .500 & 6.04 \\
\textbf{Ours (\(U\))} & .732 / .328 & .731 / .163 & .792 & .67 \\
\bottomrule
\end{tabular}
\endgroup
\end{table}

\textbf{Real-robot model rankings.}
We summarize cross-embodiment evidence through a unified leaderboard
of pairwise wins within shared evaluation settings
(Fig.~\ref{fig:real_robot_rank} and Table~\ref{tab:unified-selection}).
$U$ most closely tracks the aggregate reference ranks and yields low
direct selection regret, although other heuristics can perform better
on individual top-rank or win-fraction measures. The unified ranking
is a cross-setting summary; each deployment-specific decision is
still evaluated on its own embodiment and task collection. Per-embodiment results and unified ranking construction are detailed in Supp.~Secs.~\qhsuppref{S1.2} and~\qhsuppref{S13}.

\begin{table*}[t]
\centering
\caption{\textbf{Budgeted model selection in simulation and on real robots.}
Strict-success regret $R(L,T)$ in pp.
Baselines use external evidence to guide selection:
$S^2$ uses reference motion, Ext. uses external performance
rankings, and Fixed prioritizes $\pi_{0.5}$;
Rand. selects uniformly without prior evidence.
\emph{Clean rank} uses Twin clean scores as a privileged
reference for randomized evaluation.}
\label{tab:budgeted-selection}
\vspace{-1mm}
\begingroup
\footnotesize
\setlength{\tabcolsep}{1.4pt}
\renewcommand{\arraystretch}{1.00}
\begin{minipage}[t]{0.485\textwidth}
\centering
\vspace{0pt}
{\normalsize\bfseries (a) Simulation}\par\vspace{2pt}
\begin{tabular*}{\linewidth}{@{\extracolsep{\fill}}lrrrrr@{}}
\multicolumn{6}{@{}l}{\textbf{Dojo}} \\
\cmidrule(lr){1-6}
Budget & $S^2$ & Ext. & Fixed & Rand. & $U$ \\
$R(1,0)$ & 15.085 & 7.147 & 15.412 & 17.418 & \textbf{0.0015} \\
$R(2,1)$ & 16.384 & 8.531 & 14.902 & 15.247 & \textbf{2.966} \\
$R(2,2)$ & 15.800 & 7.364 & 14.272 & 14.562 & \textbf{3.110} \\
\end{tabular*}
\par\vspace{3pt}
\begin{tabular*}{\linewidth}{@{\extracolsep{\fill}}lrrrrr@{}}
\multicolumn{6}{@{}l}{\textbf{Twin: clean}} \\
\cmidrule(lr){1-6}
Budget & $S^2$ & Ext. & Fixed & Rand. & $U$ \\
$R(1,0)$ & 36.120 & \textbf{0.000} & 22.860 & 31.777 & \textbf{0.000} \\
$R(2,1)$ & 0.737 & \textbf{0.233} & 20.070 & 21.291 & \textbf{0.233} \\
$R(2,2)$ & 0.015 & \textbf{0.000} & 19.442 & 20.553 & \textbf{0.000} \\
\end{tabular*}
\par\vspace{3pt}
\begin{tabular*}{\linewidth}{@{\extracolsep{\fill}}lrrrrrr@{}}
\multicolumn{7}{@{}l}{\textbf{Twin: randomized}} \\
\cmidrule(lr){1-6}\cmidrule(lr){7-7}
Budget & $S^2$ & Ext. & Fixed & Rand. & $U$ & \emph{Clean rank} \\
$R(1,0)$ & 62.440 & \textbf{0.000} & 46.800 & 56.105 & \textbf{0.000} & 0.000 \\
$R(2,1)$ & \textbf{0.000} & 1.911 & 39.450 & 41.163 & 1.911 & 1.911 \\
$R(2,2)$ & \textbf{0.000} & 0.040 & 37.973 & 40.582 & 0.040 & 0.040 \\
\end{tabular*}
\end{minipage}
\hfill
\begin{minipage}[t]{0.485\textwidth}
\centering
\vspace{0pt}
{\normalsize\bfseries (b) Real robot}\par\vspace{2pt}
\begin{tabular*}{\linewidth}{@{\extracolsep{\fill}}lrrrrr@{}}
\multicolumn{6}{@{}l}{\textbf{UR5e (dual)}} \\
\cmidrule(lr){1-6}
Budget & $S^2$ & Ext. & Fixed & Rand. & $U$ \\
$R(1,0)$ & 8.67 & \textbf{2.00} & \textbf{2.00} & 5.33 & \textbf{2.00} \\
$R(2,1)$ & \textbf{2.00} & 4.67 & 3.33 & 4.78 & \textbf{2.00} \\
$R(2,2)$ & \textbf{2.00} & 5.00 & 3.50 & 4.94 & \textbf{2.00} \\
\end{tabular*}
\par\vspace{3pt}
\begin{tabular*}{\linewidth}{@{\extracolsep{\fill}}lrrrrr@{}}
\multicolumn{6}{@{}l}{\textbf{Franka FR3}} \\
\cmidrule(lr){1-6}
Budget & $S^2$ & Ext. & Fixed & Rand. & $U$ \\
$R(1,0)$ & 16.57 & 36.42 & 36.42 & 21.50 & \textbf{10.96} \\
$R(2,1)$ & 16.91 & 12.39 & 21.71 & 18.46 & \textbf{11.96} \\
$R(2,2)$ & 17.10 & 12.60 & 20.16 & 17.61 & \textbf{12.53} \\
\end{tabular*}
\par\vspace{3pt}
\begin{tabular*}{\linewidth}{@{\extracolsep{\fill}}lrrrrr@{}}
\multicolumn{6}{@{}l}{\textbf{Two-group mean}} \\
\cmidrule(lr){1-6}
Budget & $S^2$ & Ext. & Fixed & Rand. & $U$ \\
$R(1,0)$ & 12.62 & 19.21 & 19.21 & 13.42 & \textbf{6.48} \\
$R(2,1)$ & 9.45 & 8.03 & 12.52 & 11.62 & \textbf{6.98} \\
$R(2,2)$ & 9.55 & 8.30 & 11.83 & 11.27 & \textbf{7.26} \\
\end{tabular*}
\end{minipage}
\endgroup
\end{table*}

\subsection{Model selection under limited verification}
\label{model-selection-under-limited-verification}

Ranking agreement alone does not establish selection value. Under a
limited verification budget, the main questions are whether the
shortlist retains strong candidates and whether a few shared tasks
can distinguish them. We therefore evaluate $R(L,T)$ on held-out
sets, separating shortlist omission from verification errors.

\textbf{Simulation selection.}
We replay shared-task verification on Dojo and Twin with fixed
candidate pools and held-out task splits (Table~\ref{tab:budgeted-selection}).
For Twin, the complete task-level comparison uses six candidates;
its transferred clean ranking is an additional within-benchmark
reference for randomized evaluation.
On Dojo, $U$ consistently preserves the best candidate in its
top-two shortlist and achieves the lowest regret across the tested
budgets. On Twin, it retains the target winner under both clean and
randomized evaluation. Strong direct selection does not always imply
the lowest regret after verification: the latter also depends on how
well the shared verification tasks distinguish shortlisted models.

\textbf{Real-robot selection.}
The same held-out verification analysis on dual-arm UR5e and
single-arm FR3 favors $U$ in mean regret across the evaluated budgets
(Table~\ref{tab:budgeted-selection}). Together, these results show
why shortlist quality and verification reliability should be
assessed separately: verification cannot recover a candidate already
excluded from the shortlist. Verification splits, baseline selection rules, and regret decomposition are detailed in Supp.~Sec.~\qhsuppref{S2} (with FR3 demonstration and compute costs in Supp.~Sec.~\qhsuppref{S8}).

\begin{table*}[t]
\centering
\caption{\textbf{Cross-environment model-selection transfer.}
LB is the transferred simulation leaderboard; $U$ is computed from
partial target observations in both panels (simulator in (a), real robot in (b)).
Direct regret $R(1,0)$ and top-two exclusion (Excl.) are in pp.}
\label{tab:environment-transfer}
\vspace{-0.7mm}
\begingroup
\setlength{\tabcolsep}{0.65pt}
\begin{minipage}[t]{0.535\textwidth}
\centering
{\footnotesize\bfseries (a) Simulation $\to$ Simulation}\par\vspace{2pt}
\small
\begin{tabular*}{\linewidth}{@{\extracolsep{\fill}}lrrrrrrrr@{}}
\toprule
 & \multicolumn{2}{c}{$\rho\uparrow$}
 & \multicolumn{2}{c}{RBO$\uparrow$}
 & \multicolumn{2}{c}{$R\downarrow$}
 & \multicolumn{2}{c}{Two-Excl.$\downarrow$} \\
\cmidrule(lr){2-3}\cmidrule(lr){4-5}\cmidrule(lr){6-7}\cmidrule(l){8-9}
Source $\to$ target & LB & $U$ & LB & $U$ & LB & $U$ & LB & $U$ \\
\midrule
Twin $\to$ Col-M & .100 & \textbf{.500} & .318 & \textbf{.818} & 26.20 & \textbf{0.00} & 5.00 & \textbf{0.00} \\
Col-M $\to$ Twin & .100 & \textbf{.700} & .318 & \textbf{.375} & \textbf{26.50} & \textbf{26.50} & 22.64 & \textbf{0.00} \\
Dojo $\to$ Casa & \textbf{1.000} & .800 & \textbf{1.000} & .958 & \textbf{0.00} & \textbf{0.00} & \textbf{0.00} & \textbf{0.00} \\
Dojo $\to$ Col-M & \textbf{.400} & .000 & \textbf{.833} & .333 & \textbf{0.00} & 21.20 & \textbf{0.00} & \textbf{0.00} \\
\bottomrule
\end{tabular*}
\end{minipage}
\hfill
\begin{minipage}[t]{0.445\textwidth}
\centering
{\footnotesize\bfseries (b) Simulation $\to$ Real Robot}\par\vspace{2pt}
\small
\begin{tabular*}{\linewidth}{@{\extracolsep{\fill}}lrrrrrr@{}}
\toprule
 & \multicolumn{3}{c}{RBO$\uparrow$}
 & \multicolumn{3}{c}{$R\downarrow$} \\
\cmidrule(lr){2-4}\cmidrule(l){5-7}
Source $\to$ target & LB & Rand. & $U$ & LB & Rand. & $U$ \\
\midrule
Dojo $\to$ ARX & .833 & .469 & \textbf{.958} & \textbf{0.00} & 8.75 & \textbf{0.00} \\
Twin $\to$ ARX & .500 & .469 & \textbf{.958} & 10.00 & 8.75 & \textbf{0.00} \\
Dojo $\to$ Piper & .861 & .469 & \textbf{.924} & \textbf{0.00} & 5.42 & \textbf{0.00} \\
Twin $\to$ Piper & .444 & .469 & \textbf{.924} & 3.33 & 5.42 & \textbf{0.00} \\
\bottomrule
\end{tabular*}
\end{minipage}
\endgroup
\end{table*}

\subsection{Complementing external model evidence}
\label{complementing-external-model-evidence}

External model records can be useful but may be drawn from different
evaluation settings or cover only part of the candidate pool.
We test whether $U$ supplies complementary
evidence for screening models in a new deployment.

\textbf{Cross-environment selection.}
We compare transferred simulation leaderboards with $U$ computed from
partial observations of the target deployment. Target closed-loop
scores are not available at screening time, for either simulated or
physical targets (Table~\ref{tab:environment-transfer}). In simulation-to-simulation comparisons, target-conditioned $U$
retains the target winner in all 20 evaluated top-two shortlists,
compared with 14 for transferred source leaderboards.
However, it is not uniformly better for direct selection,
indicating that its more consistent benefit lies in retaining
strong candidates for subsequent verification. The physical-target comparisons show
that target-observation $U$ can also support model selection against
simulation-based priors. In both cases, the transferred information
is the source leaderboard; $U$ is measured on target observations,
not transferred unchanged from the source environment. Matched candidate sets, source--target protocols, and additional transfer results are provided in Supp.~Sec.~\qhsuppref{S3}.

\textbf{Incomplete external rankings.}
A separate difficulty is missing source scores for otherwise eligible
candidates. We evaluate partial coverage and structured missingness
in the Dojo pool using the same verification splits
(Table~\ref{tab:missing-external-stress}). Filling uncovered shortlist
slots with target-conditioned $U$ nearly eliminates candidate
exclusion and often improves verified regret relative to random
filling. Combining external and target evidence does not always
outperform target-$U$ alone; its primary benefit is allowing
unlisted models to compete for limited verification slots. External-score masks, shortlist construction rules, and extended missingness results are provided in Supp.~Sec.~\qhsuppref{S4}.

\begin{table}[t]
\centering
\caption{\textbf{Selection with incomplete external scores on Dojo.}
Strict-success regret $R(2,2)$ and top-two shortlist exclusion
(Excl.) are reported in pp. All results use the same
22-candidate pool and 561 verification splits;
mask-based conditions use 16 frozen masks.}
\label{tab:missing-external-stress}
\vspace{-1mm}
\begingroup
\footnotesize
\setlength{\tabcolsep}{2pt}
\renewcommand{\arraystretch}{1.10}

\begin{tabular*}{\columnwidth}{
@{\extracolsep{\fill}}lrrrr@{}
}
\toprule
Metric
& \shortstack{Ext.\\only}
& \shortstack{Ext. +\\random}
& \shortstack{Ext. +\\uncov. $U$}
& \shortstack{Target-$U$\\only} \\
\midrule

\multicolumn{5}{@{}l}{\textbf{Six external scores (6/22)}} \\
$R(2,2)\downarrow$
& 11.010 & 10.834 & \textbf{2.811} & 3.110 \\
Excl.$\downarrow$
& 10.638 & 10.180 & 0.0015 & \textbf{0.000} \\

\midrule
\multicolumn{5}{@{}l}{\textbf{External first choice unavailable}} \\
$R(2,2)\downarrow$
& 15.623 & 17.058 & \textbf{0.458} & 3.110 \\
Excl.$\downarrow$
& 15.085 & 16.674 & 0.0015 & \textbf{0.000} \\

\midrule
\multicolumn{5}{@{}l}{\textbf{$\pi$-family external scores unavailable}} \\
$R(2,2)\downarrow$
& 7.364 & 7.403 & 4.385 & \textbf{3.110} \\
Excl.$\downarrow$
& 7.147 & 6.829 & 0.0015 & \textbf{0.000} \\

\bottomrule
\end{tabular*}
\endgroup
\end{table}

\begin{figure}[t]
\centering
\includegraphics[width=\columnwidth]{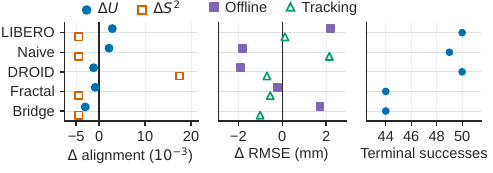}
\caption{\textbf{Within-family comparison of five GR00T N1.7 experts on FR3.}
Video-reviewed terminal success on the same five real-robot tasks.
Offline and tracking RMSE use their registered evaluation protocols.}
\label{fig:within-selection-fr3}
\end{figure}

\subsection{Characterizing the QH Align Signal}
\label{characterizing-qh-align}

\begin{figure*}[t]
    \centering
    \includegraphics[width=1\linewidth]{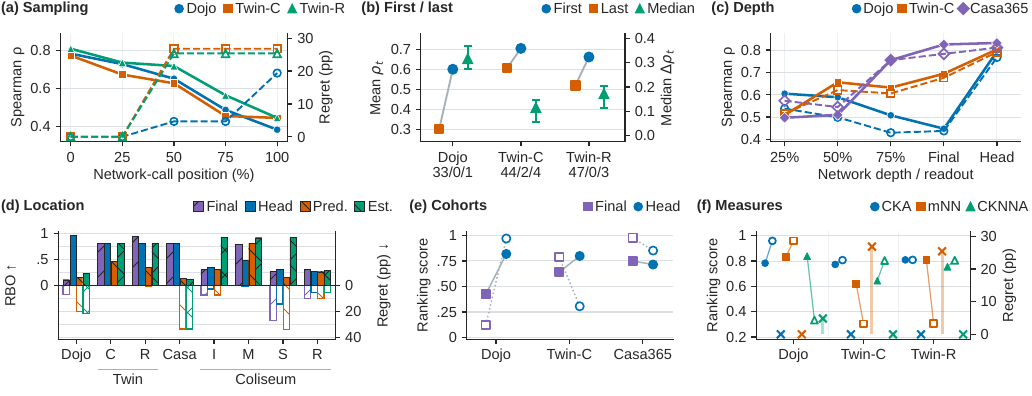}
    \caption{\textbf{Early-readout ablations.}
    \textbf{(a)} Solid/dashed lines give \(\rho\)/\(R(1,0)\).
    \textbf{(b)} Triangles give the median first-minus-last \(\Delta\rho_t\) with IQR whiskers. Counts are wins/ties/losses.
    \textbf{(c)} Solid/dashed are panels 1/2. Depths round to native blocks.
    \textbf{(d)} RBO extends up and \(R(1,0)\) down. Final/Head are final block/head input, and Pred./Est.\ are native prediction/clean estimate. Coliseum I/M/S/R are Instruction, Manipulation, Spatial, and Robustness.
    \textbf{(e,f)} Filled/open markers give \(\rho\)/RBO. Crosses give \(R(1,0)\).
    Dojo uses progress in (a,b,f) and strict success in (d). Twin C/R denote clean/randomized.}
    \label{fig:early-readout}
\end{figure*}

We examine whether QH Align distinguishes different action-pretraining recipes within a shared architecture, and how its ranking performance varies with readout and alignment configurations.
\textbf{\emph{Within-family variation.}}
We compare five GR00T N1.7 experts~\cite{nvidia2025gr00tn1} with different
action-pretraining recipes under the same FR3 protocol
(Fig.~\ref{fig:within-selection-fr3}).
Among four experts: 3B, LIBERO, Bridge, and Fractal,
the mean vision--language features and $S^2$ coincide
on identical validation inputs. Their $U$ scores
nevertheless differ, and the $U$ ordering agrees with
terminal success on all five non-tied pairs within
this subgroup. Notably, offline action fit and
execution tracking errors can favor a less successful
expert, indicating that $U$ is not simply a measure
of imitation error or tracking accuracy.
\textbf{\emph{Readout ablations.}}
We vary the sampling call, network readout and alignment measure while holding the relevant inputs and candidate pools
fixed (Fig.~\ref{fig:early-readout}).

\textbf{\emph{Sampling position.}}
Alignment at the first native network call provides more reliable
model rankings and lower direct regret than later calls on the
main Dojo and Twin pools. The advantage also holds across most
individual tasks, rather than arising solely from aggregation.
This supports using the earliest readout as a fixed, low-cost
measurement without tuning the sampling position for each task.
\textbf{\emph{Representation location.}}
Holding the first call fixed, the action-head input generally
provides a stronger ranking signal than intermediate features or
native action predictions. Other readouts can be competitive on
particular evaluation conditions, but choosing them separately
would require additional validation; our method uses one fixed
location across models.
\textbf{\emph{Alignment measure.}}
With the same $Q/H$ features and mixed-observation blocks, we
replace linear CKA with nearest-neighbor overlap (mNN) or CKNNA.
Although local measures sometimes improve full-ranking agreement,
they do not consistently preserve leading candidates or reduce
direct regret. We retain linear CKA as a common measure across the
studied pools.
Together, the ablations support first-call action-head representations and linear CKA as the fixed pre-adaptation readout. Within-family evaluation details, matched readout cohorts, and complete ablation results are provided in Supp.~Secs.~\qhsuppref{S5}--\qhsuppref{S7} and~\qhsuppref{S12.3}.

\section{Future Work}
QH Align is an empirical screening signal whose ranking agreement
is weaker on RoboCasa365 and some RoboColiseum conditions.
Its reliability may depend on the action generator, readout
location, and target-observation coverage. Moreover, high
alignment may reflect noise preservation rather than effective
observation-conditioned action generation. Our results establish
empirical relationships with downstream selection, not a
theoretical guarantee. Future work should clarify when early
alignment reflects reusable pretrained structure, how it relates
to adaptation difficulty, and whether it captures deployment-specific
information beyond global model-level effects. QH Align constructs promising shortlists rather than replacing
downstream verification, which cannot recover excluded candidates.
Further directions include broader model families, adaptive
observation sampling, uncertainty-aware scoring, and joint
allocation of screening and verification budgets, alongside
more reliable integration with incomplete external rankings
across checkpoint-matched environments.

\section{Conclusion}
We study the selection of pretrained VLA bases before costly target adaptation, when public performance records are incomplete or only partially transferable. QH Align uses native initial noise as a controlled reference to examine how frozen action generators organize early hidden representations under limited target observations. Across simulation and real-robot evaluations, this score supports model-level comparison and competitive shortlists, including for candidates missing from external rankings. The results show the practical value of evaluating early relational structure under target conditions and of judging screening methods by downstream selection regret, not ranking agreement alone.

{
    \small

\input{main.bbl}
}

\input{supplement/theory.tex}
\input{supplement/experiments.tex}

\end{document}

%% file: supplement/setup.tex
\RequirePackage[pass]{geometry}
\RequirePackage{tabularx}
\definecolor{navblue}{HTML}{235875}
\RequirePackage{amsmath,amssymb,graphicx,array,booktabs,longtable,needspace}
\RequirePackage{hyperref}

\makeatletter

\newcounter{qhsupppart}
\newcounter{qhsuppreference}
\newcounter{qhsupptocdepth}
\renewcommand{\theqhsuppreference}{S\arabic{qhsuppreference}}

\newcommand{\qhsuppstart}{%
  \if@twocolumn\onecolumn\else\clearpage\fi
}
\newcommand{\qhsupplayout}{%
  \raggedbottom
  \ifcsname nolinenumbers\endcsname\nolinenumbers\fi
  \setlength{\emergencystretch}{1em}%
  \setlength{\LTpre}{0.45em}%
  \setlength{\LTpost}{0.55em}%
  \setlength{\LTleft}{0pt}%
  \setlength{\LTright}{0pt}%
  \setlength{\tabcolsep}{3.5pt}%
  \renewcommand{\arraystretch}{1.13}%
  \let\c@equation\c@qhsuppequation
  \let\c@figure\c@qhsuppfigure
  \renewcommand{\theequation}{S\arabic{equation}}%
  \renewcommand{\thefigure}{S\arabic{figure}}%
  \renewcommand{\theHequation}{qh-supp.\arabic{equation}}%
  \renewcommand{\theHfigure}{qh-supp.\arabic{figure}}%
  \renewcommand*{\l@section}{\@dottedtocline{1}{0em}{2.75em}}%
  \renewcommand*{\l@subsection}{\@dottedtocline{2}{1.45em}{3.6em}}%
}
\newcommand{\qhsuppcontents}{%
  \pdfbookmark[1]{Contents}{qh-supp:contents}%
  \section*{Contents}%
  \setcounter{qhsupptocdepth}{\value{tocdepth}}%
  \setcounter{tocdepth}{2}%
  \@starttoc{qhs}%
  \setcounter{tocdepth}{\value{qhsupptocdepth}}%
}

\newcommand{\qhsupppart}[1]{%
  \clearpage\stepcounter{qhsupppart}%
  \pdfbookmark[1]{#1}{qh-supp:part:\arabic{qhsupppart}}%
  \section*{#1}\addcontentsline{qhs}{section}{#1}%
}
\newcommand{\qhsuppsection}[2]{%
  \Needspace{7\baselineskip}\phantomsection\hypertarget{qh-supp:sec:#1}{}%
  \pdfbookmark[2]{#1\space #2}{qh-supp:outline:#1}%
  \addcontentsline{qhs}{section}{\protect\numberline{#1}#2}%
  \section*{#1\enspace #2}%
}
\newcommand{\qhsuppsub}[2]{%
  \Needspace{6\baselineskip}\phantomsection\hypertarget{qh-supp:sec:#1}{}%
  \pdfbookmark[3]{#1\space #2}{qh-supp:outline:#1}%
  \addcontentsline{qhs}{subsection}{\protect\numberline{#1}#2}%
  \subsection*{#1\enspace #2}%
}
\newcommand{\qhsuppref}[1]{\hyperlink{qh-supp:sec:#1}{#1}}
\newcommand{\qhsuppsettings}{\par\Needspace{3\baselineskip}\smallskip\noindent\textbf{Settings}\par\nopagebreak}
\newcommand{\qhsuppresults}{\par\Needspace{5\baselineskip}\smallskip\noindent\textbf{Results}\par\nopagebreak}
\newcommand{\qhsupprecord}{\par\Needspace{4\baselineskip}\smallskip\noindent\textbf{Records}\par\nopagebreak}
\newcommand{\qhsuppconclusion}[1]{%
  \par\Needspace{3\baselineskip}\smallskip\noindent\textbf{Conclusions and analysis}\par\nopagebreak #1\par
}
\newcommand{\qhsuppdata}[1]{\csname qhsupptable#1\endcsname}
\newcommand{\qhsupptref}[1]{\hyperlink{qh-supp:tab:#1}{Table~\csname qhsupptablabel#1\endcsname}}
\newcommand{\qhsuppPiHalf}{\ensuremath{\pi_{0.5}}}
\newcommand{\qhsuppPiZero}{\ensuremath{\pi_0}}
\newcommand{\qhsuppSensorimotor}{\ensuremath{S^2}}

\DeclareRobustCommand{\qhsuppcite}[1]{%
  \begingroup
  \def\qhsuppcitesep{}%
  [\@for\qhsuppcitekey:=#1\do{%
    \qhsuppcitesep\ref{qh-supp:bib:\qhsuppcitekey}%
    \def\qhsuppcitesep{, }%
  }]%
  \endgroup
}
\newenvironment{qhsuppbibliography}{%
  \par\Needspace{6\baselineskip}%
  \pdfbookmark[1]{Supplementary References and Archival Records}{qh-supp:references}%
  \section*{Supplementary References and Archival Records}%
  \addcontentsline{qhs}{section}{Supplementary References and Archival Records}%
  \small
  \begin{list}{[\theqhsuppreference]}{%
    \usecounter{qhsuppreference}%
    \settowidth{\labelwidth}{[S99]}%
    \setlength{\leftmargin}{\dimexpr\labelwidth+\labelsep\relax}%
    \setlength{\itemsep}{0.3em}%
    \setlength{\parsep}{0pt}%
  }%
}{\end{list}}
\newcommand{\qhsuppbibitem}[1]{\item\label{qh-supp:bib:#1}\ignorespaces}
\makeatother

\input{supplement/tables.tex}

%% file: supplement/tables.tex
\newlength{\qhsuppinnerwidth}
\expandafter\def\csname qhsupptablabelS1\endcsname{S1(a)}
\expandafter\long\expandafter\def\csname qhsupptableS1\endcsname{%
\par\Needspace{9\baselineskip}
\begingroup
\noindent{\small \hypertarget{qh-supp:tab:S1}{}\textbf{Table S1(a)}\quad Twin task coverage at a fixed observation budget. Coverage levels with identical outcomes share a row. Losses are in percentage points (pp).}\par\nopagebreak
\small
\setlength{\qhsuppinnerwidth}{\dimexpr\linewidth-14\tabcolsep\relax}
\begin{longtable}{@{}>{\raggedright\arraybackslash}p{0.08\qhsuppinnerwidth}>{\raggedright\arraybackslash}p{0.12\qhsuppinnerwidth}>{\raggedright\arraybackslash}p{0.12\qhsuppinnerwidth}>{\raggedleft\arraybackslash}p{0.16\qhsuppinnerwidth}>{\raggedleft\arraybackslash}p{0.1\qhsuppinnerwidth}>{\raggedleft\arraybackslash}p{0.13\qhsuppinnerwidth}>{\raggedleft\arraybackslash}p{0.15\qhsuppinnerwidth}>{\raggedleft\arraybackslash}p{0.14\qhsuppinnerwidth}@{}}
\toprule
\textbf{Panel} & \textbf{Target condition} & \textbf{Coverage} & \textbf{Spearman \(\rho\)} & \textbf{RBO} & \textbf{Top-pick regret} & \textbf{Verified regret} & \textbf{Exclusion loss} \\
\midrule\endfirsthead
\multicolumn{8}{@{}l@{}}{\textbf{Table S1(a) (continued)}}\\
\toprule
\textbf{Panel} & \textbf{Target condition} & \textbf{Coverage} & \textbf{Spearman \(\rho\)} & \textbf{RBO} & \textbf{Top-pick regret} & \textbf{Verified regret} & \textbf{Exclusion loss} \\
\midrule\endhead
\midrule\endfoot
\bottomrule\endlastfoot
B0 & Standard & A & 0.000 & 0.333 & 3.860 & 1.393 & 0.0008 \\
B0 & Standard & B--D & 0.400 & 0.375 & 3.860 & 1.393 & 0.0008 \\
\addlinespace
B0 & Randomized & A & 1.000 & 1.000 & 0.000 & 1.749 & 0.0000 \\
B0 & Randomized & B--D & 0.800 & 0.958 & 0.000 & 1.749 & 0.0000 \\
\addlinespace
B1 & Standard & A--D & 0.400 & 0.375 & 3.860 & 1.393 & 0.0008 \\
\addlinespace
B1 & Randomized & A--D & 0.800 & 0.958 & 0.000 & 1.749 & 0.0000 \\
\end{longtable}
\endgroup}

\expandafter\def\csname qhsupptablabelS1g\endcsname{S1(b)}
\expandafter\long\expandafter\def\csname qhsupptableS1g\endcsname{%
\par\Needspace{4\baselineskip}
\begingroup
\noindent{\small \hypertarget{qh-supp:tab:S1g}{}\textbf{Table S1(b)}\quad Archived Dojo multi-grid comparison at two observation counts. Verified regret is in pp.}\par\nopagebreak
\small
\setlength{\qhsuppinnerwidth}{\dimexpr\linewidth-4\tabcolsep\relax}
\begin{longtable}{@{}>{\raggedright\arraybackslash}p{0.4\qhsuppinnerwidth}>{\raggedleft\arraybackslash}p{0.3\qhsuppinnerwidth}>{\raggedleft\arraybackslash}p{0.3\qhsuppinnerwidth}@{}}
\toprule
\textbf{Target condition} & \textbf{Small set} & \textbf{Large set} \\
\midrule\endfirsthead
\multicolumn{3}{@{}l@{}}{\textbf{Table S1(b) (continued)}}\\
\toprule
\textbf{Target condition} & \textbf{Small set} & \textbf{Large set} \\
\midrule\endhead
\midrule\endfoot
\bottomrule\endlastfoot
Dojo strict success & 1.340 & \textbf{1.206} \\
\end{longtable}
\endgroup}

\expandafter\def\csname qhsupptablabelS1sub\endcsname{S1(c)}
\expandafter\long\expandafter\def\csname qhsupptableS1sub\endcsname{%
\par\Needspace{9\baselineskip}
\begingroup
\noindent{\small \hypertarget{qh-supp:tab:S1sub}{}\textbf{Table S1(c)}\quad Observation subgrids with matched noise count and block length. Regret and exclusion loss are averages over resampled replays, in pp.}\par\nopagebreak
\small
\setlength{\qhsuppinnerwidth}{\dimexpr\linewidth-8\tabcolsep\relax}
\begin{longtable}{@{}>{\raggedright\arraybackslash}p{0.27\qhsuppinnerwidth}>{\raggedright\arraybackslash}p{0.16\qhsuppinnerwidth}>{\raggedleft\arraybackslash}p{0.19\qhsuppinnerwidth}>{\raggedleft\arraybackslash}p{0.19\qhsuppinnerwidth}>{\raggedleft\arraybackslash}p{0.19\qhsuppinnerwidth}@{}}
\toprule
\textbf{Target condition} & \textbf{Observation set} & \textbf{Verified regret} & \textbf{Exclusion loss} & \textbf{Verification loss} \\
\midrule\endfirsthead
\multicolumn{5}{@{}l@{}}{\textbf{Table S1(c) (continued)}}\\
\toprule
\textbf{Target condition} & \textbf{Observation set} & \textbf{Verified regret} & \textbf{Exclusion loss} & \textbf{Verification loss} \\
\midrule\endhead
\midrule\endfoot
\bottomrule\endlastfoot
Dojo strict success & Small set & 3.354460 & 0.127872 & 3.226588 \\
Dojo strict success & Large set & 3.109899 & 0.000000 & 3.109899 \\
\addlinespace
Twin standard & Small set & 1.393435 & 0.000833 & 1.392602 \\
Twin standard & Large set & 1.393435 & 0.000833 & 1.392602 \\
\addlinespace
Twin randomized & Small set & 1.748571 & 0.000000 & 1.748571 \\
Twin randomized & Large set & 1.748571 & 0.000000 & 1.748571 \\
\end{longtable}
\endgroup}

\expandafter\def\csname qhsupptablabelS2\endcsname{S2(a)}
\expandafter\long\expandafter\def\csname qhsupptableS2\endcsname{%
\par\Needspace{8\baselineskip}
\begingroup
\noindent{\small \hypertarget{qh-supp:tab:S2}{}\textbf{Table S2(a)}\quad Mean task-wise top-pick regret on real robots (pp). Gain is fixed-observation regret minus mixed-observation regret. A dash indicates an unrecorded endpoint.}\par\nopagebreak
\small
\setlength{\qhsuppinnerwidth}{\dimexpr\linewidth-12\tabcolsep\relax}
\begin{longtable}{@{}>{\raggedright\arraybackslash}p{0.2\qhsuppinnerwidth}>{\raggedleft\arraybackslash}p{0.13\qhsuppinnerwidth}>{\raggedleft\arraybackslash}p{0.13\qhsuppinnerwidth}>{\raggedleft\arraybackslash}p{0.12\qhsuppinnerwidth}>{\raggedleft\arraybackslash}p{0.15\qhsuppinnerwidth}>{\raggedleft\arraybackslash}p{0.15\qhsuppinnerwidth}>{\raggedleft\arraybackslash}p{0.12\qhsuppinnerwidth}@{}}
\toprule
\textbf{Robot} & \textbf{\shortstack[r]{Progress\\Fixed \(C\)}} & \textbf{\shortstack[r]{Progress\\Mixed \(U\)}} & \textbf{Progress gain} & \textbf{\shortstack[r]{Strict success\\Fixed \(C\)}} & \textbf{\shortstack[r]{Strict success\\Mixed \(U\)}} & \textbf{Success gain} \\
\midrule\endfirsthead
\multicolumn{7}{@{}l@{}}{\textbf{Table S2(a) (continued)}}\\
\toprule
\textbf{Robot} & \textbf{\shortstack[r]{Progress\\Fixed \(C\)}} & \textbf{\shortstack[r]{Progress\\Mixed \(U\)}} & \textbf{Progress gain} & \textbf{\shortstack[r]{Strict success\\Fixed \(C\)}} & \textbf{\shortstack[r]{Strict success\\Mixed \(U\)}} & \textbf{Success gain} \\
\midrule\endhead
\midrule\endfoot
\bottomrule\endlastfoot
ARX X5 & 20.883 & 14.700 & +6.18 & 13.333 & \textbf{8.333} & +5.00 \\
Piper & 23.167 & 5.500 & +17.67 & 18.333 & \textbf{5.000} & +13.33 \\
Piper X & 10.633 & 8.300 & +2.33 & 3.333 & 3.333 & 0.00 \\
Dual-arm UR5e & \textemdash{} & \textemdash{} & \textemdash{} & 6.667 & \textbf{3.333} & +3.33 \\
Dual-arm Franka & \textemdash{} & \textemdash{} & \textemdash{} & \textbf{3.333} & 21.667 & \ensuremath{-}18.33 \\
\end{longtable}
\endgroup}

\expandafter\def\csname qhsupptablabelS2rev\endcsname{S2(b)}
\expandafter\long\expandafter\def\csname qhsupptableS2rev\endcsname{%
\par\Needspace{5\baselineskip}
\begingroup
\noindent{\small \hypertarget{qh-supp:tab:S2rev}{}\textbf{Table S2(b)}\quad Candidate-order reversals across RoboMIND tasks. A hit requires correctly ordering the pair on both tasks of a reversal.}\par\nopagebreak
\small
\setlength{\qhsuppinnerwidth}{\dimexpr\linewidth-6\tabcolsep\relax}
\begin{longtable}{@{}>{\raggedright\arraybackslash}p{0.25\qhsuppinnerwidth}>{\raggedleft\arraybackslash}p{0.21\qhsuppinnerwidth}>{\raggedleft\arraybackslash}p{0.27\qhsuppinnerwidth}>{\raggedleft\arraybackslash}p{0.27\qhsuppinnerwidth}@{}}
\toprule
\textbf{Robot} & \textbf{Ground-truth reversals} & \textbf{Fixed \(C\) hits} & \textbf{Mixed \(U\) hits} \\
\midrule\endfirsthead
\multicolumn{4}{@{}l@{}}{\textbf{Table S2(b) (continued)}}\\
\toprule
\textbf{Robot} & \textbf{Ground-truth reversals} & \textbf{Fixed \(C\) hits} & \textbf{Mixed \(U\) hits} \\
\midrule\endhead
\midrule\endfoot
\bottomrule\endlastfoot
Dual-arm UR5e & 9 & 0 & 0 \\
Dual-arm Franka & 6 & 0 & 0 \\
\end{longtable}
\endgroup}

\expandafter\def\csname qhsupptablabelS3\endcsname{S3}
\expandafter\long\expandafter\def\csname qhsupptableS3\endcsname{%
\par\Needspace{6\baselineskip}
\begingroup
\noindent{\small \hypertarget{qh-supp:tab:S3}{}\textbf{Table S3}\quad Spearman correlation between ranking metrics for mixed-observation \(U\) and negative shortlist exclusion loss across subpools. Bold indicates the strongest association for each benchmark.}\par\nopagebreak
\small
\setlength{\qhsuppinnerwidth}{\dimexpr\linewidth-8\tabcolsep\relax}
\begin{longtable}{@{}>{\raggedright\arraybackslash}p{0.2\qhsuppinnerwidth}>{\raggedleft\arraybackslash}p{0.25\qhsuppinnerwidth}>{\raggedleft\arraybackslash}p{0.17\qhsuppinnerwidth}>{\raggedleft\arraybackslash}p{0.21\qhsuppinnerwidth}>{\raggedleft\arraybackslash}p{0.17\qhsuppinnerwidth}@{}}
\toprule
\textbf{Subpool source} & \textbf{Full-rank Spearman} & \textbf{\(-\mathrm{MMRV}\)} & \textbf{LCS coverage} & \textbf{RBO} \\
\midrule\endfirsthead
\multicolumn{5}{@{}l@{}}{\textbf{Table S3 (continued)}}\\
\toprule
\textbf{Subpool source} & \textbf{Full-rank Spearman} & \textbf{\(-\mathrm{MMRV}\)} & \textbf{LCS coverage} & \textbf{RBO} \\
\midrule\endhead
\midrule\endfoot
\bottomrule\endlastfoot
Dojo & 0.182 & 0.097 & 0.192 & \textbf{0.226} \\
Twin & 0.404 & 0.228 & 0.284 & \textbf{0.661} \\
Casa365 & 0.315 & 0.357 & 0.316 & \textbf{0.524} \\
\end{longtable}
\endgroup}

\expandafter\def\csname qhsupptablabelS6\endcsname{S4(a)}
\expandafter\long\expandafter\def\csname qhsupptableS6\endcsname{%
\par\Needspace{6\baselineskip}
\begingroup
\noindent{\small \hypertarget{qh-supp:tab:S6}{}\textbf{Table S4(a)}\quad Verified regret with target task groups held out (pp).}\par\nopagebreak
\small
\setlength{\qhsuppinnerwidth}{\dimexpr\linewidth-10\tabcolsep\relax}
\begin{longtable}{@{}>{\raggedright\arraybackslash}p{0.23\qhsuppinnerwidth}>{\raggedleft\arraybackslash}p{0.15\qhsuppinnerwidth}>{\raggedleft\arraybackslash}p{0.15\qhsuppinnerwidth}>{\raggedleft\arraybackslash}p{0.13\qhsuppinnerwidth}>{\raggedleft\arraybackslash}p{0.18\qhsuppinnerwidth}>{\raggedleft\arraybackslash}p{0.16\qhsuppinnerwidth}@{}}
\toprule
\textbf{Target condition} & \textbf{Other-group \(U\)} & \textbf{Target-group \(U\)} & \textbf{All-group \(U\)} & \textbf{Other-group history} & \textbf{Uniform random} \\
\midrule\endfirsthead
\multicolumn{6}{@{}l@{}}{\textbf{Table S4(a) (continued)}}\\
\toprule
\textbf{Target condition} & \textbf{Other-group \(U\)} & \textbf{Target-group \(U\)} & \textbf{All-group \(U\)} & \textbf{Other-group history} & \textbf{Uniform random} \\
\midrule\endhead
\midrule\endfoot
\bottomrule\endlastfoot
Dojo strict success & 6.283 & 12.427 & 3.393 & 15.119 & 20.381 \\
Twin standard & 3.901 & 3.901 & \textemdash{} & 8.355 & 7.104 \\
Twin randomized & 1.174 & 1.174 & \textemdash{} & 1.174 & 15.066 \\
\end{longtable}
\endgroup}

\expandafter\def\csname qhsupptablabelS6traj\endcsname{S4(b)}
\expandafter\long\expandafter\def\csname qhsupptableS6traj\endcsname{%
\par\Needspace{7\baselineskip}
\begingroup
\noindent{\small \hypertarget{qh-supp:tab:S6traj}{}\textbf{Table S4(b)}\quad Twin trajectory allocation comparison. Columns report verified regret (pp).}\par\nopagebreak
\small
\setlength{\qhsuppinnerwidth}{\dimexpr\linewidth-8\tabcolsep\relax}
\begin{longtable}{@{}>{\raggedright\arraybackslash}p{0.24\qhsuppinnerwidth}>{\raggedleft\arraybackslash}p{0.18\qhsuppinnerwidth}>{\raggedleft\arraybackslash}p{0.18\qhsuppinnerwidth}>{\raggedleft\arraybackslash}p{0.19\qhsuppinnerwidth}>{\raggedleft\arraybackslash}p{0.21\qhsuppinnerwidth}@{}}
\toprule
\textbf{Score and observation source} & \textbf{Standard, original} & \textbf{Standard, independent} & \textbf{Randomized, original} & \textbf{Randomized, independent} \\
\midrule\endfirsthead
\multicolumn{5}{@{}l@{}}{\textbf{Table S4(b) (continued)}}\\
\toprule
\textbf{Score and observation source} & \textbf{Standard, original} & \textbf{Standard, independent} & \textbf{Randomized, original} & \textbf{Randomized, independent} \\
\midrule\endhead
\midrule\endfoot
\bottomrule\endlastfoot
Other-group \(U\) & 3.901 & 3.901 & 1.174 & 1.174 \\
Target-group \(U\) & 3.901 & 3.901 & 1.174 & 1.174 \\
Other-group \qhsuppSensorimotor{} & 5.585 & 7.534 & 7.868 & 20.002 \\
Target-group \qhsuppSensorimotor{} & 9.919 & 7.585 & 9.230 & 22.510 \\
\end{longtable}
\endgroup}

\expandafter\def\csname qhsupptablabelS7\endcsname{S5}
\expandafter\long\expandafter\def\csname qhsupptableS7\endcsname{%
\par\Needspace{8\baselineskip}
\begingroup
\noindent{\small \hypertarget{qh-supp:tab:S7}{}\textbf{Table S5}\quad Dojo replay with a fixed budget of model-task scores. Losses are in pp.}\par\nopagebreak
\small
\setlength{\qhsuppinnerwidth}{\dimexpr\linewidth-8\tabcolsep\relax}
\begin{longtable}{@{}>{\raggedright\arraybackslash}p{0.39\qhsuppinnerwidth}>{\centering\arraybackslash}p{0.15\qhsuppinnerwidth}>{\raggedleft\arraybackslash}p{0.15\qhsuppinnerwidth}>{\raggedleft\arraybackslash}p{0.15\qhsuppinnerwidth}>{\raggedleft\arraybackslash}p{0.16\qhsuppinnerwidth}@{}}
\toprule
\textbf{Shortlist rule} & \textbf{Verification setup} & \textbf{Exclusion loss} & \textbf{Verification loss} & \textbf{Final regret} \\
\midrule\endfirsthead
\multicolumn{5}{@{}l@{}}{\textbf{Table S5 (continued)}}\\
\toprule
\textbf{Shortlist rule} & \textbf{Verification setup} & \textbf{Exclusion loss} & \textbf{Verification loss} & \textbf{Final regret} \\
\midrule\endhead
\midrule\endfoot
\bottomrule\endlastfoot
U & A & 3.3382 & 1.4146 & 4.7528 \\
\(U\) or \(C\) & B & 0.3132 & 3.8575 & 4.1707 \\
U & C & 0.0061 & 6.5614 & 6.5675 \\
Uniform random & B & 11.7257 & 1.3046 & 13.0303 \\
Random distinct families & B & 12.0418 & 1.3826 & 13.4244 \\
\end{longtable}
\endgroup}

\expandafter\def\csname qhsupptablabelS8\endcsname{S6}
\expandafter\long\expandafter\def\csname qhsupptableS8\endcsname{%
\par\Needspace{5\baselineskip}
\begingroup
\noindent{\small \hypertarget{qh-supp:tab:S8}{}\textbf{Table S6}\quad Minimum number of model-task scores needed to reach each regret target.}\par\nopagebreak
\small
\setlength{\qhsuppinnerwidth}{\dimexpr\linewidth-4\tabcolsep\relax}
\begin{longtable}{@{}>{\raggedright\arraybackslash}p{0.38\qhsuppinnerwidth}>{\raggedleft\arraybackslash}p{0.31\qhsuppinnerwidth}>{\raggedleft\arraybackslash}p{0.31\qhsuppinnerwidth}@{}}
\toprule
\textbf{Regret target} & \textbf{Mixed \(U\)} & \textbf{Uniform random} \\
\midrule\endfirsthead
\multicolumn{3}{@{}l@{}}{\textbf{Table S6 (continued)}}\\
\toprule
\textbf{Regret target} & \textbf{Mixed \(U\)} & \textbf{Uniform random} \\
\midrule\endhead
\midrule\endfoot
\bottomrule\endlastfoot
A & 30 & 285 \\
B & 15 & 170 \\
\end{longtable}
\endgroup}

\expandafter\def\csname qhsupptablabelS9\endcsname{S7}
\expandafter\long\expandafter\def\csname qhsupptableS9\endcsname{%
\par\Needspace{7\baselineskip}
\begingroup
\noindent{\small \hypertarget{qh-supp:tab:S9}{}\textbf{Table S7}\quad Shortlist coverage of task specialists. Losses are in pp.}\par\nopagebreak
\small
\setlength{\qhsuppinnerwidth}{\dimexpr\linewidth-10\tabcolsep\relax}
\begin{longtable}{@{}>{\raggedright\arraybackslash}p{0.1\qhsuppinnerwidth}>{\raggedleft\arraybackslash}p{0.18\qhsuppinnerwidth}>{\raggedleft\arraybackslash}p{0.18\qhsuppinnerwidth}>{\raggedleft\arraybackslash}p{0.17\qhsuppinnerwidth}>{\raggedleft\arraybackslash}p{0.17\qhsuppinnerwidth}>{\raggedleft\arraybackslash}p{0.2\qhsuppinnerwidth}@{}}
\toprule
\textbf{Size level} & \textbf{Max category gap, \(U\)} & \textbf{Max category gap, \(C\)} & \textbf{Task exclusion, \(U\)} & \textbf{Task exclusion, \(C\)} & \textbf{Task exclusion, random} \\
\midrule\endfirsthead
\multicolumn{6}{@{}l@{}}{\textbf{Table S7 (continued)}}\\
\toprule
\textbf{Size level} & \textbf{Max category gap, \(U\)} & \textbf{Max category gap, \(C\)} & \textbf{Task exclusion, \(U\)} & \textbf{Task exclusion, \(C\)} & \textbf{Task exclusion, random} \\
\midrule\endhead
\midrule\endfoot
\bottomrule\endlastfoot
A & 12.7500 & 40.1117 & 10.2383 & 11.9205 & 22.3624 \\
B & 6.5542 & 6.5542 & 4.7619 & 4.7619 & 18.3486 \\
C & 0.8325 & 0.8325 & 1.3807 & 1.3807 & 15.6693 \\
D & 0.8325 & 0.0000 & 1.3331 & 1.2062 & 13.6678 \\
\end{longtable}
\endgroup}

\expandafter\def\csname qhsupptablabelS10\endcsname{S8}
\expandafter\long\expandafter\def\csname qhsupptableS10\endcsname{%
\par\Needspace{8\baselineskip}
\begingroup
\noindent{\small \hypertarget{qh-supp:tab:S10}{}\textbf{Table S8}\quad Mean category-level performance gap with a shortlist (pp).}\par\nopagebreak
\small
\setlength{\qhsuppinnerwidth}{\dimexpr\linewidth-6\tabcolsep\relax}
\begin{longtable}{@{}>{\raggedright\arraybackslash}p{0.25\qhsuppinnerwidth}>{\raggedleft\arraybackslash}p{0.27\qhsuppinnerwidth}>{\raggedleft\arraybackslash}p{0.24\qhsuppinnerwidth}>{\raggedleft\arraybackslash}p{0.24\qhsuppinnerwidth}@{}}
\toprule
\textbf{Target category} & \textbf{Other-category history} & \textbf{Mixed \(U\)} & \textbf{Fixed \(C\)} \\
\midrule\endfirsthead
\multicolumn{4}{@{}l@{}}{\textbf{Table S8 (continued)}}\\
\toprule
\textbf{Target category} & \textbf{Other-category history} & \textbf{Mixed \(U\)} & \textbf{Fixed \(C\)} \\
\midrule\endhead
\midrule\endfoot
\bottomrule\endlastfoot
Generalization & 0.0000 & 0.0000 & 0.0000 \\
Fine control & 1.5863 & 0.0000 & 0.0000 \\
Long horizon & 0.0000 & 0.0000 & 0.0000 \\
Memory & 38.3317 & 0.0000 & 0.0000 \\
Open-ended & 0.8325 & 0.8325 & 0.8325 \\
\end{longtable}
\endgroup}

\expandafter\def\csname qhsupptablabelS11b\endcsname{S9}
\expandafter\long\expandafter\def\csname qhsupptableS11b\endcsname{%
\par\Needspace{5\baselineskip}
\begingroup
\noindent{\small \hypertarget{qh-supp:tab:S11b}{}\textbf{Table S9}\quad Shortlist exclusion loss by simulation transfer direction (pp). The last row counts directions in which the target winner is shortlisted.}\par\nopagebreak
\small
\setlength{\qhsuppinnerwidth}{\dimexpr\linewidth-4\tabcolsep\relax}
\begin{longtable}{@{}>{\raggedright\arraybackslash}p{0.53\qhsuppinnerwidth}>{\raggedleft\arraybackslash}p{0.23\qhsuppinnerwidth}>{\raggedleft\arraybackslash}p{0.24\qhsuppinnerwidth}@{}}
\toprule
\textbf{Transfer direction} & \textbf{Source leaderboard} & \textbf{Target-observation \(U\)} \\
\midrule\endfirsthead
\multicolumn{3}{@{}l@{}}{\textbf{Table S9 (continued)}}\\
\toprule
\textbf{Transfer direction} & \textbf{Source leaderboard} & \textbf{Target-observation \(U\)} \\
\midrule\endhead
\midrule\endfoot
\bottomrule\endlastfoot
Dojo \(\rightarrow\) Twin & 0.00 & 0.00 \\
Dojo \(\rightarrow\) Casa365 & 0.00 & 0.00 \\
Dojo \(\rightarrow\) Coliseum-I & 0.00 & 0.00 \\
Dojo \(\rightarrow\) Coliseum-M & 0.00 & 0.00 \\
Dojo \(\rightarrow\) Coliseum-S & 0.00 & 0.00 \\
Twin \(\rightarrow\) Dojo & 0.00 & 0.00 \\
Twin \(\rightarrow\) Casa365 & 0.00 & 0.00 \\
Twin \(\rightarrow\) Coliseum-I & 7.06 & 0.00 \\
Twin \(\rightarrow\) Coliseum-M & 5.00 & 0.00 \\
Twin \(\rightarrow\) Coliseum-S & 11.69 & 0.00 \\
Casa365 \(\rightarrow\) Dojo & 0.00 & 0.00 \\
Casa365 \(\rightarrow\) Twin & 0.00 & 0.00 \\
Casa365 \(\rightarrow\) Coliseum-I & 0.00 & 0.00 \\
Coliseum-I \(\rightarrow\) Dojo & 0.00 & 0.00 \\
Coliseum-I \(\rightarrow\) Twin & 22.64 & 0.00 \\
Coliseum-I \(\rightarrow\) Casa365 & 0.00 & 0.00 \\
Coliseum-M \(\rightarrow\) Dojo & 0.00 & 0.00 \\
Coliseum-M \(\rightarrow\) Twin & 22.64 & 0.00 \\
Coliseum-S \(\rightarrow\) Dojo & 0.00 & 0.00 \\
Coliseum-S \(\rightarrow\) Twin & 22.64 & 0.00 \\
\textbf{Directions retaining target winner} & 14/20 & 20/20 \\
\end{longtable}
\endgroup}

\expandafter\def\csname qhsupptablabelS14\endcsname{S10(a)}
\expandafter\long\expandafter\def\csname qhsupptableS14\endcsname{%
\par\Needspace{5\baselineskip}
\begingroup
\noindent{\small \hypertarget{qh-supp:tab:S14}{}\textbf{Table S10(a)}\quad Frozen external coverage masks and random fills. Numbers are registered candidate IDs.}\par\nopagebreak
\small
\setlength{\qhsuppinnerwidth}{\dimexpr\linewidth-4\tabcolsep\relax}
\begin{longtable}{@{}>{\raggedright\arraybackslash}p{0.17\qhsuppinnerwidth}>{\raggedright\arraybackslash}p{0.58\qhsuppinnerwidth}>{\raggedleft\arraybackslash}p{0.25\qhsuppinnerwidth}@{}}
\toprule
\textbf{Mask ID} & \textbf{Covered candidate IDs} & \textbf{Random-fill ID} \\
\midrule\endfirsthead
\multicolumn{3}{@{}l@{}}{\textbf{Table S10(a) (continued)}}\\
\toprule
\textbf{Mask ID} & \textbf{Covered candidate IDs} & \textbf{Random-fill ID} \\
\midrule\endhead
\midrule\endfoot
\bottomrule\endlastfoot
0 & 1, 5, 8, 10, 16, 22 & 47 \\
1 & 1, 4, 5, 10, 16, 22 & 34 \\
2 & 1, 4, 5, 10, 22, 34 & 15 \\
3 & 1, 4, 5, 8, 10, 34 & 22 \\
4 & 1, 4, 5, 8, 22, 34 & 16 \\
5 & 1, 4, 5, 8, 10, 22 & 3 \\
6 & 1, 4, 5, 10, 16, 22 & 17 \\
7 & 1, 4, 5, 8, 10, 34 & 16 \\
8 & 1, 5, 8, 16, 22, 34 & 56 \\
9 & 1, 4, 5, 8, 10, 22 & 19 \\
10 & 1, 4, 8, 10, 16, 22 & 9 \\
11 & 5, 8, 10, 16, 22, 34 & 9 \\
12 & 1, 4, 8, 10, 16, 22 & 13 \\
13 & 4, 5, 8, 16, 22, 34 & 56 \\
14 & 1, 5, 10, 16, 22, 34 & 4 \\
15 & 1, 4, 5, 8, 10, 34 & 3 \\
\end{longtable}
\endgroup}

\expandafter\def\csname qhsupptablabelS13\endcsname{S10(b)}
\expandafter\long\expandafter\def\csname qhsupptableS13\endcsname{%
\par\Needspace{5\baselineskip}
\begingroup
\noindent{\small \hypertarget{qh-supp:tab:S13}{}\textbf{Table S10(b)}\quad Incomplete external score experiment. Regret, exclusion loss, and verification loss are in pp.}\par\nopagebreak
\footnotesize
\setlength{\qhsuppinnerwidth}{\dimexpr\linewidth-12\tabcolsep\relax}
\begin{longtable}{@{}>{\raggedright\arraybackslash}p{0.17\qhsuppinnerwidth}>{\raggedright\arraybackslash}p{0.23\qhsuppinnerwidth}>{\raggedleft\arraybackslash}p{0.11\qhsuppinnerwidth}>{\raggedleft\arraybackslash}p{0.13\qhsuppinnerwidth}>{\raggedleft\arraybackslash}p{0.12\qhsuppinnerwidth}>{\raggedleft\arraybackslash}p{0.11\qhsuppinnerwidth}>{\raggedleft\arraybackslash}p{0.13\qhsuppinnerwidth}@{}}
\toprule
\textbf{Coverage} & \textbf{Screening method} & \textbf{Top-pick regret} & \textbf{Verified regret} & \textbf{Exclusion loss} & \textbf{Verification loss} & \textbf{Verified range} \\
\midrule\endfirsthead
\multicolumn{7}{@{}l@{}}{\textbf{Table S10(b) (continued)}}\\
\toprule
\textbf{Coverage} & \textbf{Screening method} & \textbf{Top-pick regret} & \textbf{Verified regret} & \textbf{Exclusion loss} & \textbf{Verification loss} & \textbf{Verified range} \\
\midrule\endhead
\midrule\endfoot
\bottomrule\endlastfoot
Random masking & External only & 13.343 & 11.010 & 10.6384 & 0.3715 & 7.364--15.849 \\
Random masking & External + random fill & 13.343 & 10.834 & 10.1804 & 0.6536 & 4.385--22.704 \\
Random masking & External + uncovered \(U\) & 13.343 & 2.811 & 0.0015 & 2.8095 & 0.458--4.385 \\
Random masking & External + all-pool \(U\) & 13.343 & 2.811 & 0.0015 & 2.8095 & 0.458--4.385 \\
Random masking & Target \(U\) only & 0.000 & 3.110 & 0.0000 & 3.1099 & 3.110--3.110 \\
\addlinespace
External top pick hidden & External only & 22.348 & 15.623 & 15.0848 & 0.5386 & 15.623--15.623 \\
External top pick hidden & External + random fill & 22.348 & 17.058 & 16.6737 & 0.3840 & 0.458--22.706 \\
External top pick hidden & External + uncovered \(U\) & 22.348 & 0.458 & 0.0015 & 0.4564 & 0.458--0.458 \\
External top pick hidden & External + all-pool \(U\) & 22.348 & 0.458 & 0.0015 & 0.4564 & 0.458--0.458 \\
External top pick hidden & Target \(U\) only & 0.000 & 3.110 & 0.0000 & 3.1099 & 3.110--3.110 \\
\addlinespace
OpenPI family hidden & External only & 7.146 & 7.364 & 7.1474 & 0.2165 & 7.364--7.364 \\
OpenPI family hidden & External + random fill & 7.146 & 7.403 & 6.8288 & 0.5742 & 6.745--8.097 \\
OpenPI family hidden & External + uncovered \(U\) & 7.146 & 4.385 & 0.0015 & 4.3833 & 4.385--4.385 \\
OpenPI family hidden & External + all-pool \(U\) & 7.146 & 4.385 & 0.0015 & 4.3833 & 4.385--4.385 \\
OpenPI family hidden & Target \(U\) only & 0.000 & 3.110 & 0.0000 & 3.1099 & 3.110--3.110 \\
\end{longtable}
\endgroup}

\expandafter\def\csname qhsupptablabelS15\endcsname{S11}
\expandafter\long\expandafter\def\csname qhsupptableS15\endcsname{%
\par\Needspace{10\baselineskip}
\begingroup
\noindent{\small \hypertarget{qh-supp:tab:S15}{}\textbf{Table S11}\quad Target verification replay for retaining the external top pick and fusing rankings. Losses are in pp.}\par\nopagebreak
\small
\setlength{\qhsuppinnerwidth}{\dimexpr\linewidth-8\tabcolsep\relax}
\begin{longtable}{@{}>{\raggedright\arraybackslash}p{0.23\qhsuppinnerwidth}>{\raggedright\arraybackslash}p{0.34\qhsuppinnerwidth}>{\raggedleft\arraybackslash}p{0.16\qhsuppinnerwidth}>{\raggedleft\arraybackslash}p{0.13\qhsuppinnerwidth}>{\raggedleft\arraybackslash}p{0.14\qhsuppinnerwidth}@{}}
\toprule
\textbf{Candidate pool} & \textbf{Screening rule} & \textbf{Verified regret} & \textbf{Exclusion loss} & \textbf{Verification loss} \\
\midrule\endfirsthead
\multicolumn{5}{@{}l@{}}{\textbf{Table S11 (continued)}}\\
\toprule
\textbf{Candidate pool} & \textbf{Screening rule} & \textbf{Verified regret} & \textbf{Exclusion loss} & \textbf{Verification loss} \\
\midrule\endhead
\midrule\endfoot
\bottomrule\endlastfoot
Dojo & External top two & 7.364 & 7.147 & 0.217 \\
Dojo & External top pick + target \(U\) & 4.385 & 0.001 & 4.383 \\
Dojo & Target \(U\) top two & 3.110 & 0.000 & 3.110 \\
\addlinespace
Coliseum-M \(\rightarrow\) Dojo (5) & Source top two & 0.652 & 0.000 & 0.652 \\
 & Source top pick + target \(U\) & 0.412 & 0.000 & 0.412 \\
 & Target \(U\) top two & 0.412 & 0.000 & 0.412 \\
 & Equal-weight fusion of source and target \(U\) ranks & 0.412 & 0.000 & 0.412 \\
\end{longtable}
\endgroup}

\expandafter\def\csname qhsupptablabelS16\endcsname{S12}
\expandafter\long\expandafter\def\csname qhsupptableS16\endcsname{%
\par\Needspace{8\baselineskip}
\begingroup
\noindent{\small \hypertarget{qh-supp:tab:S16}{}\textbf{Table S12}\quad Within-family FR3 comparison. Offline and tracking errors are position RMSE (mm). Terminal success is successes / trials.}\par\nopagebreak
\small
\setlength{\qhsuppinnerwidth}{\dimexpr\linewidth-10\tabcolsep\relax}
\begin{longtable}{@{}>{\raggedright\arraybackslash}p{0.24\qhsuppinnerwidth}>{\raggedleft\arraybackslash}p{0.17\qhsuppinnerwidth}>{\raggedleft\arraybackslash}p{0.14\qhsuppinnerwidth}>{\raggedleft\arraybackslash}p{0.15\qhsuppinnerwidth}>{\raggedleft\arraybackslash}p{0.15\qhsuppinnerwidth}>{\raggedleft\arraybackslash}p{0.15\qhsuppinnerwidth}@{}}
\toprule
\textbf{Initialization} & \textbf{Mixed \(U\)} & \textbf{\qhsuppSensorimotor{}} & \textbf{Offline error} & \textbf{Tracking error} & \textbf{Terminal success} \\
\midrule\endfirsthead
\multicolumn{6}{@{}l@{}}{\textbf{Table S12 (continued)}}\\
\toprule
\textbf{Initialization} & \textbf{Mixed \(U\)} & \textbf{\qhsuppSensorimotor{}} & \textbf{Offline error} & \textbf{Tracking error} & \textbf{Terminal success} \\
\midrule\endhead
\midrule\endfoot
\bottomrule\endlastfoot
3B (Naive) & 0.977315 & 0.766620 & 37.998 & 28.127 & 49/50 \\
DROID & 0.973969 & 0.788521 & 37.913 & 25.277 & 50/50 \\
LIBERO & 0.978024 & 0.766620 & 42.032 & 26.095 & 50/50 \\
Bridge & 0.972149 & 0.766620 & 41.529 & 24.969 & 44/50 \\
Fractal & 0.974329 & 0.766620 & 39.579 & 25.430 & 44/50 \\
\end{longtable}
\endgroup}

\expandafter\def\csname qhsupptablabelS17\endcsname{S13}
\expandafter\long\expandafter\def\csname qhsupptableS17\endcsname{%
\par\Needspace{8\baselineskip}
\begingroup
\noindent{\small \hypertarget{qh-supp:tab:S17}{}\textbf{Table S13}\quad Strict terminal success by task. Each cell reports successes / trials.}\par\nopagebreak
\small
\setlength{\qhsuppinnerwidth}{\dimexpr\linewidth-12\tabcolsep\relax}
\begin{longtable}{@{}>{\raggedright\arraybackslash}p{0.21\qhsuppinnerwidth}>{\raggedleft\arraybackslash}p{0.1\qhsuppinnerwidth}>{\raggedleft\arraybackslash}p{0.11\qhsuppinnerwidth}>{\raggedleft\arraybackslash}p{0.11\qhsuppinnerwidth}>{\raggedleft\arraybackslash}p{0.12\qhsuppinnerwidth}>{\raggedleft\arraybackslash}p{0.23\qhsuppinnerwidth}>{\raggedleft\arraybackslash}p{0.12\qhsuppinnerwidth}@{}}
\toprule
\textbf{Initialization} & \textbf{Nest cups} & \textbf{Place orange} & \textbf{Place banana} & \textbf{Close drawer} & \textbf{Place block, close drawer} & \textbf{Total} \\
\midrule\endfirsthead
\multicolumn{7}{@{}l@{}}{\textbf{Table S13 (continued)}}\\
\toprule
\textbf{Initialization} & \textbf{Nest cups} & \textbf{Place orange} & \textbf{Place banana} & \textbf{Close drawer} & \textbf{Place block, close drawer} & \textbf{Total} \\
\midrule\endhead
\midrule\endfoot
\bottomrule\endlastfoot
3B (Naive) & 10/10 & 10/10 & 9/10 & 10/10 & 10/10 & 49/50 \\
DROID & 10/10 & 10/10 & 10/10 & 10/10 & 10/10 & 50/50 \\
LIBERO & 10/10 & 10/10 & 10/10 & 10/10 & 10/10 & 50/50 \\
Bridge & 10/10 & 8/10 & 6/10 & 10/10 & 10/10 & 44/50 \\
Fractal & 10/10 & 9/10 & 5/10 & 10/10 & 10/10 & 44/50 \\
\end{longtable}
\endgroup}

\expandafter\def\csname qhsupptablabelS19\endcsname{S14}
\expandafter\long\expandafter\def\csname qhsupptableS19\endcsname{%
\par\Needspace{11\baselineskip}
\begingroup
\noindent{\small \hypertarget{qh-supp:tab:S19}{}\textbf{Table S14}\quad Native call position comparison. Each cell reports Spearman \(\rho\) / RBO / top-pick regret (pp).}\par\nopagebreak
\footnotesize
\setlength{\qhsuppinnerwidth}{\dimexpr\linewidth-10\tabcolsep\relax}
\begin{longtable}{@{}>{\raggedright\arraybackslash}p{0.15\qhsuppinnerwidth}>{\raggedleft\arraybackslash}p{0.17\qhsuppinnerwidth}>{\raggedleft\arraybackslash}p{0.17\qhsuppinnerwidth}>{\raggedleft\arraybackslash}p{0.17\qhsuppinnerwidth}>{\raggedleft\arraybackslash}p{0.17\qhsuppinnerwidth}>{\raggedleft\arraybackslash}p{0.17\qhsuppinnerwidth}@{}}
\toprule
\textbf{Target condition} & \textbf{A (first)} & \textbf{B} & \textbf{C} & \textbf{D} & \textbf{E (last)} \\
\midrule\endfirsthead
\multicolumn{6}{@{}l@{}}{\textbf{Table S14 (continued)}}\\
\toprule
\textbf{Target condition} & \textbf{A (first)} & \textbf{B} & \textbf{C} & \textbf{D} & \textbf{E (last)} \\
\midrule\endhead
\midrule\endfoot
\bottomrule\endlastfoot
Dojo & 0.783/0.959/0.00 & 0.728/0.895/0.00 & 0.651/0.395/4.67 & 0.487/0.202/4.67 & 0.383/0.206/19.40 \\
Twin standard & 0.773/0.807/0.00 & 0.673/0.798/0.00 & 0.627/0.298/26.80 & 0.455/0.240/26.80 & 0.445/0.273/26.80 \\
Twin randomized & 0.809/0.809/0.00 & 0.736/0.806/0.00 & 0.718/0.306/25.38 & 0.564/0.248/25.38 & 0.445/0.281/25.38 \\
Casa365 & 0.464/0.803/0.00 & 0.464/0.309/21.40 & 0.821/0.866/0.00 & 0.750/0.366/21.40 & 0.821/0.866/0.00 \\
Coliseum I & 0.821/0.357/2.77 & 0.821/0.440/2.77 & 0.821/0.440/2.77 & 0.893/0.482/2.77 & 0.786/0.476/2.77 \\
Coliseum M & 0.786/0.476/0.50 & 0.643/0.434/0.50 & 0.679/0.434/0.50 & 0.571/0.428/0.50 & 0.643/0.469/0.50 \\
Coliseum S & 0.714/0.315/14.17 & 0.821/0.440/14.17 & 0.786/0.440/14.17 & 0.679/0.434/14.17 & 0.607/0.434/14.17 \\
Coliseum R & 0.405/0.266/5.44 & 0.500/0.308/5.44 & 0.524/0.411/5.44 & 0.667/0.417/5.44 & 0.810/0.490/5.44 \\
\end{longtable}
\endgroup}

\expandafter\def\csname qhsupptablabelS20\endcsname{S15}
\expandafter\long\expandafter\def\csname qhsupptableS20\endcsname{%
\par\Needspace{6\baselineskip}
\begingroup
\noindent{\small \hypertarget{qh-supp:tab:S20}{}\textbf{Table S15}\quad Task-wise paired comparison of the first and last calls. Win / tie / loss indicates higher, equal, or lower rank correlation for the first call.}\par\nopagebreak
\small
\setlength{\qhsuppinnerwidth}{\dimexpr\linewidth-10\tabcolsep\relax}
\begin{longtable}{@{}>{\raggedright\arraybackslash}p{0.19\qhsuppinnerwidth}>{\raggedleft\arraybackslash}p{0.15\qhsuppinnerwidth}>{\raggedleft\arraybackslash}p{0.15\qhsuppinnerwidth}>{\raggedleft\arraybackslash}p{0.15\qhsuppinnerwidth}>{\raggedleft\arraybackslash}p{0.23\qhsuppinnerwidth}>{\raggedleft\arraybackslash}p{0.13\qhsuppinnerwidth}@{}}
\toprule
\textbf{Target condition} & \textbf{First-call mean} & \textbf{Last-call mean} & \textbf{Median difference} & \textbf{Difference IQR} & \textbf{Win / tie / loss} \\
\midrule\endfirsthead
\multicolumn{6}{@{}l@{}}{\textbf{Table S15 (continued)}}\\
\toprule
\textbf{Target condition} & \textbf{First-call mean} & \textbf{Last-call mean} & \textbf{Median difference} & \textbf{Difference IQR} & \textbf{Win / tie / loss} \\
\midrule\endhead
\midrule\endfoot
\bottomrule\endlastfoot
Dojo & 0.601 & 0.303 & 0.315 & [0.273, 0.368] & 33/0/1 \\
Twin standard & 0.705 & 0.608 & 0.114 & [0.057, 0.145] & 44/2/4 \\
Twin randomized & 0.662 & 0.521 & 0.171 & [0.114, 0.203] & 47/0/3 \\
\end{longtable}
\endgroup}

\expandafter\def\csname qhsupptablabelS21\endcsname{S16}
\expandafter\long\expandafter\def\csname qhsupptableS21\endcsname{%
\par\Needspace{6\baselineskip}
\begingroup
\noindent{\small \hypertarget{qh-supp:tab:S21}{}\textbf{Table S16}\quad First-call action-block depth comparison. Each cell reports Spearman \(\rho\) for observation panels B0 / B1.}\par\nopagebreak
\small
\setlength{\qhsuppinnerwidth}{\dimexpr\linewidth-10\tabcolsep\relax}
\begin{longtable}{@{}>{\raggedright\arraybackslash}p{0.17\qhsuppinnerwidth}>{\raggedleft\arraybackslash}p{0.16\qhsuppinnerwidth}>{\raggedleft\arraybackslash}p{0.16\qhsuppinnerwidth}>{\raggedleft\arraybackslash}p{0.16\qhsuppinnerwidth}>{\raggedleft\arraybackslash}p{0.17\qhsuppinnerwidth}>{\raggedleft\arraybackslash}p{0.18\qhsuppinnerwidth}@{}}
\toprule
\textbf{Target condition} & \textbf{Depth A} & \textbf{Depth B} & \textbf{Depth C} & \textbf{Last action block} & \textbf{Action-head input} \\
\midrule\endfirsthead
\multicolumn{6}{@{}l@{}}{\textbf{Table S16 (continued)}}\\
\toprule
\textbf{Target condition} & \textbf{Depth A} & \textbf{Depth B} & \textbf{Depth C} & \textbf{Last action block} & \textbf{Action-head input} \\
\midrule\endhead
\midrule\endfoot
\bottomrule\endlastfoot
Dojo & 0.605 / 0.538 & 0.589 / 0.499 & 0.508 / 0.430 & 0.448 / 0.438 & 0.794 / 0.767 \\
Twin standard & 0.509 / 0.515 & 0.656 / 0.621 & 0.632 / 0.606 & 0.694 / 0.676 & 0.803 / 0.791 \\
Casa365 & 0.497 / 0.573 & 0.510 / 0.545 & 0.755 / 0.755 & 0.825 / 0.783 & 0.832 / 0.811 \\
\end{longtable}
\endgroup}

\expandafter\def\csname qhsupptablabelS22\endcsname{S17}
\expandafter\long\expandafter\def\csname qhsupptableS22\endcsname{%
\par\Needspace{5\baselineskip}
\begingroup
\noindent{\small \hypertarget{qh-supp:tab:S22}{}\textbf{Table S17}\quad Tensor readout comparison within the same first call. Regret and exclusion loss are in pp.}\par\nopagebreak
\small
\setlength{\qhsuppinnerwidth}{\dimexpr\linewidth-10\tabcolsep\relax}
\begin{longtable}{@{}>{\raggedright\arraybackslash}p{0.19\qhsuppinnerwidth}>{\raggedright\arraybackslash}p{0.24\qhsuppinnerwidth}>{\raggedleft\arraybackslash}p{0.17\qhsuppinnerwidth}>{\raggedleft\arraybackslash}p{0.11\qhsuppinnerwidth}>{\raggedleft\arraybackslash}p{0.15\qhsuppinnerwidth}>{\raggedleft\arraybackslash}p{0.14\qhsuppinnerwidth}@{}}
\toprule
\textbf{Target condition} & \textbf{Readout} & \textbf{Spearman \(\rho\)} & \textbf{RBO} & \textbf{Top-pick regret} & \textbf{Exclusion loss} \\
\midrule\endfirsthead
\multicolumn{6}{@{}l@{}}{\textbf{Table S17 (continued)}}\\
\toprule
\textbf{Target condition} & \textbf{Readout} & \textbf{Spearman \(\rho\)} & \textbf{RBO} & \textbf{Top-pick regret} & \textbf{Exclusion loss} \\
\midrule\endhead
\midrule\endfoot
\bottomrule\endlastfoot
Dojo progress & Last action block & 0.287 & 0.107 & 4.830 & 4.830 \\
Dojo progress & Action-head input & 0.756 & 0.959 & 0.000 & 0.000 \\
Dojo progress & Native prediction & 0.696 & 0.155 & 19.400 & 4.830 \\
Dojo progress & Clean-action estimate & 0.271 & 0.224 & 21.230 & 0.000 \\
\addlinespace
Dojo strict success & Last action block & 0.331 & 0.108 & 7.146 & 7.146 \\
Dojo strict success & Action-head input & 0.756 & 0.958 & 0.000 & 0.000 \\
Dojo strict success & Native prediction & 0.719 & 0.155 & 20.125 & 7.146 \\
Dojo strict success & Clean-action estimate & 0.253 & 0.225 & 21.667 & 0.000 \\
\addlinespace
Twin standard & Last action block & 0.691 & 0.803 & 0.000 & 0.000 \\
Twin standard & Action-head input & 0.773 & 0.807 & 0.000 & 0.000 \\
Twin standard & Native prediction & 0.727 & 0.465 & 0.080 & 0.000 \\
Twin standard & Clean-action estimate & 0.555 & 0.803 & 0.000 & 0.000 \\
\addlinespace
Twin randomized & Last action block & 0.736 & 0.937 & 0.000 & 0.000 \\
Twin randomized & Action-head input & 0.809 & 0.809 & 0.000 & 0.000 \\
Twin randomized & Native prediction & 0.745 & 0.348 & 0.500 & 0.000 \\
Twin randomized & Clean-action estimate & 0.800 & 0.812 & 0.000 & 0.000 \\
\addlinespace
Casa365 & Last action block & 0.536 & 0.809 & 0.000 & 0.000 \\
Casa365 & Action-head input & 0.464 & 0.803 & 0.000 & 0.000 \\
Casa365 & Native prediction & -0.143 & 0.136 & 33.500 & 33.500 \\
Casa365 & Clean-action estimate & -0.321 & 0.120 & 33.500 & 33.500 \\
\addlinespace
Coliseum I & Last action block & 0.536 & 0.309 & 7.464 & 2.774 \\
Coliseum I & Action-head input & 0.821 & 0.357 & 2.774 & 2.774 \\
Coliseum I & Native prediction & 0.607 & 0.309 & 7.464 & 0.000 \\
Coliseum I & Clean-action estimate & 0.571 & 0.918 & 0.000 & 0.000 \\
\addlinespace
Coliseum M & Last action block & 0.357 & 0.787 & 0.000 & 0.000 \\
Coliseum M & Action-head input & 0.786 & 0.476 & 0.500 & 0.000 \\
Coliseum M & Native prediction & 0.571 & 0.809 & 0.000 & 0.000 \\
Coliseum M & Clean-action estimate & 0.429 & 0.912 & 0.000 & 0.000 \\
\addlinespace
Coliseum S & Last action block & 0.357 & 0.267 & 26.876 & 14.167 \\
Coliseum S & Action-head input & 0.714 & 0.315 & 14.167 & 14.167 \\
Coliseum S & Native prediction & 0.393 & 0.148 & 34.056 & 26.876 \\
Coliseum S & Clean-action estimate & 0.607 & 0.918 & 0.000 & 0.000 \\
\addlinespace
Coliseum R & Last action block & 0.452 & 0.308 & 10.135 & 5.439 \\
Coliseum R & Action-head input & 0.405 & 0.266 & 5.439 & 5.439 \\
Coliseum R & Native prediction & 0.310 & 0.260 & 10.135 & 0.000 \\
Coliseum R & Clean-action estimate & 0.333 & 0.286 & 5.439 & 5.439 \\
\end{longtable}
\endgroup}

\expandafter\def\csname qhsupptablabelS23\endcsname{S18}
\expandafter\long\expandafter\def\csname qhsupptableS23\endcsname{%
\par\Needspace{11\baselineskip}
\begingroup
\noindent{\small \hypertarget{qh-supp:tab:S23}{}\textbf{Table S18}\quad Alignment metric ablation. Each cell reports Spearman \(\rho\) / RBO / top-pick regret / exclusion loss. Both losses are in pp.}\par\nopagebreak
\footnotesize
\setlength{\qhsuppinnerwidth}{\dimexpr\linewidth-8\tabcolsep\relax}
\begin{longtable}{@{}>{\raggedright\arraybackslash}p{0.14\qhsuppinnerwidth}>{\raggedleft\arraybackslash}p{0.215\qhsuppinnerwidth}>{\raggedleft\arraybackslash}p{0.215\qhsuppinnerwidth}>{\raggedleft\arraybackslash}p{0.215\qhsuppinnerwidth}>{\raggedleft\arraybackslash}p{0.215\qhsuppinnerwidth}@{}}
\toprule
\textbf{Target condition} & \textbf{Linear CKA} & \textbf{mNN} & \textbf{Code-based CKNNA} & \textbf{Paper-form CKNNA} \\
\midrule\endfirsthead
\multicolumn{5}{@{}l@{}}{\textbf{Table S18 (continued)}}\\
\toprule
\textbf{Target condition} & \textbf{Linear CKA} & \textbf{mNN} & \textbf{Code-based CKNNA} & \textbf{Paper-form CKNNA} \\
\midrule\endhead
\midrule\endfoot
\bottomrule\endlastfoot
Dojo & 0.783/0.959/0.00/0.00 & 0.836/0.959/0.00/0.00 & 0.839/0.334/4.83/0.00 & 0.860/0.959/0.00/0.00 \\
Twin standard & 0.773/0.807/0.00/0.00 & 0.618/0.304/26.80/0.00 & 0.645/0.804/0.00/0.00 & 0.555/0.304/26.80/0.00 \\
Twin randomized & 0.809/0.809/0.00/0.00 & 0.809/0.307/25.38/0.00 & 0.755/0.806/0.00/0.00 & 0.764/0.307/25.38/0.00 \\
Casa365 & 0.464/0.803/0.00/0.00 & 0.464/0.803/0.00/0.00 & 0.464/0.803/0.00/0.00 & 0.250/0.787/0.00/0.00 \\
Coliseum I & 0.821/0.357/2.77/2.77 & 0.857/0.372/2.77/2.77 & 0.821/0.357/2.77/2.77 & 0.821/0.357/2.77/2.77 \\
Coliseum M & 0.786/0.476/0.50/0.00 & 0.786/0.476/0.50/0.00 & 0.679/0.434/0.50/0.00 & 0.679/0.434/0.50/0.00 \\
Coliseum S & 0.714/0.315/14.17/14.17 & 0.893/0.456/14.17/0.00 & 0.821/0.440/14.17/0.00 & 0.821/0.440/14.17/0.00 \\
Coliseum R & 0.405/0.266/5.44/5.44 & 0.881/0.455/5.44/0.00 & 0.714/0.323/5.44/5.44 & 0.595/0.308/5.44/5.44 \\
\end{longtable}
\endgroup}

\expandafter\def\csname qhsupptablabelS24\endcsname{S19}
\expandafter\long\expandafter\def\csname qhsupptableS24\endcsname{%
\par\Needspace{8\baselineskip}
\begingroup
\noindent{\small \hypertarget{qh-supp:tab:S24}{}\textbf{Table S19}\quad Reduction in top-pick regret (pp) and gain in RBO for true versus shuffled pairing. Positive values favor true pairing.}\par\nopagebreak
\small
\setlength{\qhsuppinnerwidth}{\dimexpr\linewidth-6\tabcolsep\relax}
\begin{longtable}{@{}>{\raggedright\arraybackslash}p{0.24\qhsuppinnerwidth}>{\raggedleft\arraybackslash}p{0.25\qhsuppinnerwidth}>{\raggedleft\arraybackslash}p{0.25\qhsuppinnerwidth}>{\raggedleft\arraybackslash}p{0.26\qhsuppinnerwidth}@{}}
\toprule
\textbf{Benchmark} & \textbf{Regret gain, original \(H\)} & \textbf{Regret gain, equalized \(H\)} & \textbf{RBO gain, original \(H\)} \\
\midrule\endfirsthead
\multicolumn{4}{@{}l@{}}{\textbf{Table S19 (continued)}}\\
\toprule
\textbf{Benchmark} & \textbf{Regret gain, original \(H\)} & \textbf{Regret gain, equalized \(H\)} & \textbf{RBO gain, original \(H\)} \\
\midrule\endhead
\midrule\endfoot
\bottomrule\endlastfoot
Dojo & 18.22 & 0.00 & +0.922 \\
Twin & 0.30 & 0.00 & +0.628 \\
Casa365 & 17.80 & 17.80 & +0.516 \\
Coliseum & 7.61 & 0.00 & +0.219 \\
Equal benchmark mean & 10.98 & 4.45 & +0.571 \\
\end{longtable}
\endgroup}

\expandafter\def\csname qhsupptablabelS25\endcsname{S20}
\expandafter\long\expandafter\def\csname qhsupptableS25\endcsname{%
\par\Needspace{7\baselineskip}
\begingroup
\noindent{\small \hypertarget{qh-supp:tab:S25}{}\textbf{Table S20}\quad Native first-call responses under identical RoboDojo inputs.}\par\nopagebreak
\small
\setlength{\qhsuppinnerwidth}{\dimexpr\linewidth-4\tabcolsep\relax}
\begin{longtable}{@{}>{\raggedright\arraybackslash}p{0.54\qhsuppinnerwidth}>{\raggedleft\arraybackslash}p{0.23\qhsuppinnerwidth}>{\raggedleft\arraybackslash}p{0.23\qhsuppinnerwidth}@{}}
\toprule
\textbf{Measurement} & \textbf{Base weights} & \textbf{Specialized weights} \\
\midrule\endfirsthead
\multicolumn{3}{@{}l@{}}{\textbf{Table S20 (continued)}}\\
\toprule
\textbf{Measurement} & \textbf{Base weights} & \textbf{Specialized weights} \\
\midrule\endhead
\midrule\endfoot
\bottomrule\endlastfoot
Velocity response slope for scored-coordinate swaps & \(6.87\times10^{-7}\) & \ensuremath{-}1.006430 \\
Normalized \(H\) response for complement-only swaps & 0.873044 & 0.000046 \\
Mixed-observation QH Align (\(U\)) & 0.475520 & 0.998837 \\
Relative squared deviation of velocity change & 1.000002 & 0.000156 \\
\end{longtable}
\endgroup}

\expandafter\def\csname qhsupptablabelS26\endcsname{S21(a)}
\expandafter\long\expandafter\def\csname qhsupptableS26\endcsname{%
\par\Needspace{9\baselineskip}
\begingroup
\noindent{\small \hypertarget{qh-supp:tab:S26}{}\textbf{Table S21(a)}\quad Measured FR3 screening and training costs. Recipes are ordered by pre-adaptation \(U\). Terminal success is successes / trials.}\par\nopagebreak
\small
\setlength{\qhsuppinnerwidth}{\dimexpr\linewidth-8\tabcolsep\relax}
\begin{longtable}{@{}>{\raggedright\arraybackslash}p{0.21\qhsuppinnerwidth}>{\raggedleft\arraybackslash}p{0.16\qhsuppinnerwidth}>{\raggedleft\arraybackslash}p{0.21\qhsuppinnerwidth}>{\raggedleft\arraybackslash}p{0.22\qhsuppinnerwidth}>{\raggedleft\arraybackslash}p{0.2\qhsuppinnerwidth}@{}}
\toprule
\textbf{Initialization} & \textbf{Initial \(U\)} & \textbf{Screening time (s)} & \textbf{Training (GPU-h)} & \textbf{Post-training success} \\
\midrule\endfirsthead
\multicolumn{5}{@{}l@{}}{\textbf{Table S21(a) (continued)}}\\
\toprule
\textbf{Initialization} & \textbf{Initial \(U\)} & \textbf{Screening time (s)} & \textbf{Training (GPU-h)} & \textbf{Post-training success} \\
\midrule\endhead
\midrule\endfoot
\bottomrule\endlastfoot
LIBERO & 0.97955 & 92.3 & 99.78 & 50/50 \\
3B & 0.97863 & 105.8 & 126.93 & 49/50 \\
Fractal & 0.97744 & 109.0 & 93.53 & 44/50 \\
DROID & 0.97229 & 92.9 & 126.94 & 50/50 \\
Bridge & 0.96472 & 113.0 & 98.50 & 44/50 \\
Total over five & \textemdash{} & 513.0 & 545.68 & 237/250 \\
\end{longtable}
\endgroup}

\expandafter\def\csname qhsupptablabelS26r\endcsname{S21(b)}
\expandafter\long\expandafter\def\csname qhsupptableS26r\endcsname{%
\par\Needspace{7\baselineskip}
\begingroup
\noindent{\small \hypertarget{qh-supp:tab:S26r}{}\textbf{Table S21(b)}\quad Shared demonstrations and measured resources for screening and full adaptation.}\par\nopagebreak
\small
\setlength{\qhsuppinnerwidth}{\dimexpr\linewidth-6\tabcolsep\relax}
\begin{longtable}{@{}>{\raggedright\arraybackslash}p{0.35\qhsuppinnerwidth}>{\raggedleft\arraybackslash}p{0.22\qhsuppinnerwidth}>{\raggedleft\arraybackslash}p{0.22\qhsuppinnerwidth}>{\raggedleft\arraybackslash}p{0.21\qhsuppinnerwidth}@{}}
\toprule
\textbf{Resource} & \textbf{Frozen screening} & \textbf{Full adaptation} & \textbf{Adaptation / screening} \\
\midrule\endfirsthead
\multicolumn{4}{@{}l@{}}{\textbf{Table S21(b) (continued)}}\\
\toprule
\textbf{Resource} & \textbf{Frozen screening} & \textbf{Full adaptation} & \textbf{Adaptation / screening} \\
\midrule\endhead
\midrule\endfoot
\bottomrule\endlastfoot
Demonstration trajectories & 32 & 247 & 7.7\ensuremath{\times} \\
Recorded frames & 16,705 & 134,324 & \textemdash{} \\
Video (min) & 9.28 & 74.62 & 8.0\ensuremath{\times} \\
Allocated GPU-hours & 0.143 & 545.68 & 3,829\ensuremath{\times} \\
\end{longtable}
\endgroup}

\expandafter\def\csname qhsupptablabelS26t\endcsname{S21(c)}
\expandafter\long\expandafter\def\csname qhsupptableS26t\endcsname{%
\par\Needspace{10\baselineskip}
\begingroup
\noindent{\small \hypertarget{qh-supp:tab:S26t}{}\textbf{Table S21(c)}\quad Retrospective costs of frozen-model screening and actual adaptation jobs.}\par\nopagebreak
\small
\setlength{\qhsuppinnerwidth}{\dimexpr\linewidth-4\tabcolsep\relax}
\begin{longtable}{@{}>{\raggedright\arraybackslash}p{0.29\qhsuppinnerwidth}>{\raggedright\arraybackslash}p{0.48\qhsuppinnerwidth}>{\raggedleft\arraybackslash}p{0.23\qhsuppinnerwidth}@{}}
\toprule
\textbf{Measurement} & \textbf{Scope} & \textbf{Value} \\
\midrule\endfirsthead
\multicolumn{3}{@{}l@{}}{\textbf{Table S21(c) (continued)}}\\
\toprule
\textbf{Measurement} & \textbf{Scope} & \textbf{Value} \\
\midrule\endhead
\midrule\endfoot
\bottomrule\endlastfoot
Frozen screening time & Scoring all initializations (min) & 8.55 \\
CPU preparation time & Including retry (job-min) & 18.70 \\
Completed training updates & All adaptation jobs & 11,110 \\
Sampled training examples & Includes repeated samples & 21.33 million \\
Training compute & Cumulative to the selected checkpoints (GPU-h) & 430.44 \\
Compute with prior screening & Screening and adaptation of shortlisted models (GPU-h) & 226.85 \\
Compute savings & Relative to full adaptation & 58.4\% \\
\end{longtable}
\endgroup}

\expandafter\def\csname qhsupptablabelS27\endcsname{S22}
\expandafter\long\expandafter\def\csname qhsupptableS27\endcsname{%
\par\Needspace{5\baselineskip}
\begingroup
\noindent{\small \hypertarget{qh-supp:tab:S27}{}\textbf{Table S22}\quad Native simulation interfaces and registered readouts. NFE counts the native action-network function evaluations on the full sampling path.}\par\nopagebreak
\footnotesize
\setlength{\qhsuppinnerwidth}{\dimexpr\linewidth-14\tabcolsep\relax}
\begin{longtable}{@{}>{\raggedright\arraybackslash}p{0.05\qhsuppinnerwidth}>{\raggedright\arraybackslash}p{0.24\qhsuppinnerwidth}>{\raggedright\arraybackslash}p{0.14\qhsuppinnerwidth}>{\raggedleft\arraybackslash}p{0.11\qhsuppinnerwidth}>{\raggedleft\arraybackslash}p{0.08\qhsuppinnerwidth}>{\raggedleft\arraybackslash}p{0.08\qhsuppinnerwidth}>{\raggedleft\arraybackslash}p{0.06\qhsuppinnerwidth}>{\raggedright\arraybackslash}p{0.24\qhsuppinnerwidth}@{}}
\toprule
\textbf{ID} & \textbf{Checkpoint / revision} & \textbf{Benchmark} & \textbf{Noise shape} & \textbf{Scored channels} & \textbf{Hidden width} & \textbf{NFE} & \textbf{Readout module} \\
\midrule\endfirsthead
\multicolumn{8}{@{}l@{}}{\textbf{Table S22 (continued)}}\\
\toprule
\textbf{ID} & \textbf{Checkpoint / revision} & \textbf{Benchmark} & \textbf{Noise shape} & \textbf{Scored channels} & \textbf{Hidden width} & \textbf{NFE} & \textbf{Readout module} \\
\midrule\endhead
\midrule\endfoot
\bottomrule\endlastfoot
1 & \qhsuppPiHalf{} & Dojo, Twin & \(50\times32\) & 14 & 1024 & 10 & \nolinkurl{action_out_proj} \\
1 & \qhsuppPiHalf{} & Casa365 & \(50\times32\) & 12 & 1024 & 10 & \nolinkurl{action_out_proj} \\
1 & \qhsuppPiHalf{} & Col. I/S/R & \(50\times32\) & 16 & 1024 & 10 & \nolinkurl{action_out_proj} \\
1 & \qhsuppPiHalf{} & Col. M & \(30\times32\) & 17 & 1024 & 10 & \nolinkurl{action_out_proj} \\
\addlinespace
2 & X-VLA & Twin & \(30\times20\) & 20 & 1024 & 10 & \nolinkurl{transformer.action_decoder} \\
\addlinespace
3 & MolmoAct2 & Dojo & \(25\times32\) & 14 & 768 & 10 & \nolinkurl{action_expert.final_layer.linear} \\
\addlinespace
4 & \qhsuppPiZero{} & Dojo, Twin & \(50\times32\) & 14 & 1024 & 10 & \nolinkurl{action_out_proj} \\
4 & \qhsuppPiZero{} & Casa365 & \(50\times32\) & 12 & 1024 & 10 & \nolinkurl{action_out_proj} \\
4 & \qhsuppPiZero{} & Col. I/S/R & \(50\times32\) & 16 & 1024 & 10 & \nolinkurl{action_out_proj} \\
4 & \qhsuppPiZero{} & Col. M & \(30\times32\) & 17 & 1024 & 10 & \nolinkurl{action_out_proj} \\
\addlinespace
5 & GR00T N1.7 / 2fc962b973 & Dojo & \(40\times132\) & 14 & 1536 & 4 & \nolinkurl{action_head.model.proj_out_2} \\
5 & GR00T N1.7 / 2fc962b973 & Col. I/S/R & \(40\times132\) & 16 & 1536 & 4 & \nolinkurl{action_head.model.proj_out_2} \\
5 & GR00T N1.7 / 2fc962b973 & Col. M & \(40\times132\) & 17 & 1536 & 4 & \nolinkurl{action_head.model.proj_out_2} \\
\addlinespace
6 & SmolVLA (single-task) / 5e8d12a6e2 & Dojo & \(50\times32\) & 14 & 720 & 10 & \nolinkurl{model.action_out_proj} \\
\addlinespace
8 & InternVLA-A1 & Dojo & \(50\times32\) & 14 & 1024 & 10 & \nolinkurl{action_out_proj} \\
8 & InternVLA-A1 / 08cf716d41 & Twin & \(50\times32\) & 14 & 1024 & 10 & \nolinkurl{action_out_proj} \\
\addlinespace
9 & Galaxea G0 & Dojo & \(32\times14\) & 14 & 1024 & 10 & \nolinkurl{action_decoder} \\
\addlinespace
10 & InternVLA-A1.5 & Dojo & \(50\times32\) & 14 & 1024 & 10 & \nolinkurl{action_out_proj} \\
10 & InternVLA-A1.5 / 325331b52f & Twin & \(50\times32\) & 14 & 1024 & 10 & \nolinkurl{action_out_proj} \\
10 & InternVLA-A1.5 & Col. I/S/R & \(50\times32\) & 16 & 1024 & 10 & \nolinkurl{action_out_proj} \\
10 & InternVLA-A1.5 & Col. M & \(50\times32\) & 17 & 1024 & 10 & \nolinkurl{action_out_proj} \\
\addlinespace
11 & Galaxea G0.5 & Dojo & \(32\times20\) & 14 & 1024 & 10 & \nolinkurl{action_expert.output_proj} \\
\addlinespace
12 & GO-1 & Dojo & \(30\times14\) & 14 & 1024 & 5 & \nolinkurl{final_layer} \\
\addlinespace
13 & DM0 & Dojo & \(50\times32\) & 26 & 1024 & 10 & \nolinkurl{model.action_out_proj} \\
\addlinespace
14 & Spatial Forcing & Dojo & \(50\times32\) & 14 & 1024 & 10 & Native \nolinkurl{action_out_proj} \\
\addlinespace
15 & KinRT & Dojo & \(50\times32\) & 14 & 1024 & 10 & Native \nolinkurl{action_out_proj} \\
\addlinespace
16 & Xiaomi-Robotics-1 / ee21d524b5 & Dojo & \(30\times60\) & 14 & 1024 & 5 & \nolinkurl{action_output_layer} \\
16 & Xiaomi-Robotics-1 / ee21d524b5 & Casa365 & \(16\times60\) & 12 & 1024 & 5 & \nolinkurl{action_output_layer} \\
16 & Xiaomi-Robotics-1 / ee21d524b5 & Col. I/M/S/R & \(30\times60\) & 18 & 1024 & 5 & \nolinkurl{action_output_layer} \\
\addlinespace
17 & DM0.5-MEM & Dojo & \(50\times32\) & 14 & 1024 & 10 & \nolinkurl{_action_output_proj} \\
\addlinespace
18 & DM0.5 & Twin & \(50\times32\) & 14 & 1024 & 10 & \nolinkurl{_action_output_proj} \\
18 & DM0.5 / 5cd1873481 & Col. I/S/R & \(50\times32\) & 16 & 1024 & 10 & \nolinkurl{_action_output_proj} \\
18 & DM0.5 / 5cd1873481 & Col. M & \(30\times32\) & 17 & 1024 & 10 & \nolinkurl{_action_output_proj} \\
\addlinespace
19 & Xiaomi-Robotics-0 / 50276c277f & Dojo & \(30\times32\) & 26 & 1024 & 5 & \nolinkurl{action_output_layer} \\
\addlinespace
21 & Evo-1 / randomly initialized action head & Twin & \(50\times24\) & 14 & 896 & 50 & \nolinkurl{action_head.norm_out} \\
\addlinespace
22 & RDT & Dojo & \(64\times128\) & 14 & 2048 & 5 & \nolinkurl{model.final_layer.ffn_final} \\
22 & RDT / eb09036cc6 & Twin & \(64\times128\) & 14 & 2048 & 5 & \nolinkurl{model.final_layer.ffn_final} \\
\addlinespace
24 & H-RDT / freshly initialized action I/O modules & Dojo & \(16\times14\) & 14 & 8704 & 5 & \nolinkurl{model.action_decoder.ffn.fc2} \\
\addlinespace
25 & GR00T N1.6 & Casa365 & \(50\times128\) & 12 & 1536 & 4 & \nolinkurl{action_head.model.proj_out_2} \\
\addlinespace
27 & GR00T N1.5 / 869830fc74 & Casa365 & \(16\times32\) & 12 & 1536 & 4 & \nolinkurl{action_head.model.proj_out_2} \\
\addlinespace
28 & GigaBrain-0.7 / 2936d6f263 & Twin & \(50\times32\) & 14 & 1024 & 10 & \nolinkurl{action_out_proj} \\
28 & GigaBrain-0.7 / 2936d6f263 & Col. I/S/R & \(50\times32\) & 16 & 1024 & 10 & \nolinkurl{action_out_proj} \\
28 & GigaBrain-0.7 / 2936d6f263 & Col. M & \(50\times32\) & 17 & 1024 & 10 & \nolinkurl{action_out_proj} \\
\addlinespace
30 & RLDX-1 / 38fb9498af & Casa365 & \(16\times64\) & 12 & 1536 & 4 & \nolinkurl{action_model.model.proj_out_2} \\
\addlinespace
31 & LingBot-VLA-v2 / 11c703bf6a & Twin & \(50\times55\) & 14 & 768 & 10 & \nolinkurl{model.action_out_proj} \\
31 & LingBot-VLA-v2 / 11c703bf6a & Col. R & \(50\times55\) & 16 & 768 & 10 & \nolinkurl{model.action_out_proj} \\
\addlinespace
32 & PRTS / c9b60a0b22 new action head & Casa365 & \(32\times32\) & 12 & 1024 & 5 & \nolinkurl{dit_action_head.action_out_proj} \\
\addlinespace
34 & ABot-M0 / c94a76bd1d & Dojo, Twin & \(16\times14\) & 14 & 768 & 4 & \nolinkurl{action_model.model.proj_out_2} \\
\addlinespace
47 & StarVLA-GR00T / ebb281ec70 new action head & Dojo & \(50\times14\) & 14 & 1024 & 4 & \nolinkurl{action_model.action_decoder.layer2} \\
\addlinespace
50 & Hy-Embodied-0.5-VLA / 3f53d1f8d2 & Dojo & \(25\times32\) & 20 & 1024 & 10 & \nolinkurl{model.action_out_proj} \\
\addlinespace
56 & LingBot-VLA / 87712223fb & Dojo & \(50\times75\) & 14 & 768 & 10 & \nolinkurl{model.action_out_proj} \\
\end{longtable}
\endgroup}

\expandafter\def\csname qhsupptablabelS28\endcsname{S23}
\expandafter\long\expandafter\def\csname qhsupptableS28\endcsname{%
\par\Needspace{10\baselineskip}
\begingroup
\noindent{\small \hypertarget{qh-supp:tab:S28}{}\textbf{Table S23}\quad Common Dojo and Twin base models and their downstream scores.}\par\nopagebreak
\small
\setlength{\qhsuppinnerwidth}{\dimexpr\linewidth-8\tabcolsep\relax}
\begin{longtable}{@{}>{\raggedright\arraybackslash}p{0.07\qhsuppinnerwidth}>{\raggedright\arraybackslash}p{0.34\qhsuppinnerwidth}>{\raggedleft\arraybackslash}p{0.19\qhsuppinnerwidth}>{\raggedleft\arraybackslash}p{0.19\qhsuppinnerwidth}>{\raggedleft\arraybackslash}p{0.21\qhsuppinnerwidth}@{}}
\toprule
\textbf{ID} & \textbf{Candidate} & \textbf{Dojo progress} & \textbf{Twin standard} & \textbf{Twin randomized} \\
\midrule\endfirsthead
\multicolumn{5}{@{}l@{}}{\textbf{Table S23 (continued)}}\\
\toprule
\textbf{ID} & \textbf{Candidate} & \textbf{Dojo progress} & \textbf{Twin standard} & \textbf{Twin randomized} \\
\midrule\endhead
\midrule\endfoot
\bottomrule\endlastfoot
1 & \qhsuppPiHalf{} & 11.44 & 70.66 & 46.00 \\
2 & X-VLA & 10.13 & 67.96 & 20.95 \\
4 & \qhsuppPiZero{} & 3.48 & 46.42 & 16.34 \\
8 & InternVLA-A1 & 2.48 & 89.40 & 89.64 \\
10 & InternVLA-A1.5 & 11.15 & 93.30 & 93.00 \\
22 & RDT & 0.51 & 34.50 & 13.72 \\
34 & ABot-M0 & 3.67 & 57.40 & 30.36 \\
\end{longtable}
\endgroup}

\expandafter\def\csname qhsupptablabelS29\endcsname{S24}
\expandafter\long\expandafter\def\csname qhsupptableS29\endcsname{%
\par\Needspace{7\baselineskip}
\begingroup
\noindent{\small \hypertarget{qh-supp:tab:S29}{}\textbf{Table S24}\quad Cross-benchmark disagreement for shared base models. Top-pick regret is in pp.}\par\nopagebreak
\small
\setlength{\qhsuppinnerwidth}{\dimexpr\linewidth-10\tabcolsep\relax}
\begin{longtable}{@{}>{\raggedright\arraybackslash}p{0.18\qhsuppinnerwidth}>{\raggedright\arraybackslash}p{0.18\qhsuppinnerwidth}>{\raggedleft\arraybackslash}p{0.18\qhsuppinnerwidth}>{\raggedleft\arraybackslash}p{0.13\qhsuppinnerwidth}>{\raggedleft\arraybackslash}p{0.15\qhsuppinnerwidth}>{\raggedleft\arraybackslash}p{0.18\qhsuppinnerwidth}@{}}
\toprule
\textbf{Source} & \textbf{Target} & \textbf{Spearman \(\rho\)} & \textbf{RBO} & \textbf{Reversed pairs} & \textbf{Top-pick regret} \\
\midrule\endfirsthead
\multicolumn{6}{@{}l@{}}{\textbf{Table S24 (continued)}}\\
\toprule
\textbf{Source} & \textbf{Target} & \textbf{Spearman \(\rho\)} & \textbf{RBO} & \textbf{Reversed pairs} & \textbf{Top-pick regret} \\
\midrule\endhead
\midrule\endfoot
\bottomrule\endlastfoot
Dojo & Twin standard & 0.571 & 0.311 & 5/21 & 22.64 \\
Twin standard & Dojo & 0.571 & 0.311 & 5/21 & 0.29 \\
Dojo & Twin randomized & 0.536 & 0.311 & 6/21 & 47.00 \\
Twin randomized & Dojo & 0.536 & 0.311 & 6/21 & 0.29 \\
\end{longtable}
\endgroup}

\expandafter\def\csname qhsupptablabelS30\endcsname{S25}
\expandafter\long\expandafter\def\csname qhsupptableS30\endcsname{%
\par\Needspace{5\baselineskip}
\begingroup
\noindent{\small \hypertarget{qh-supp:tab:S30}{}\textbf{Table S25}\quad Per-candidate simulation scores. Candidates are listed by decreasing mixed-observation \(U\) within each setting.}\par\nopagebreak
\footnotesize
\setlength{\qhsuppinnerwidth}{\dimexpr\linewidth-12\tabcolsep\relax}
\begin{longtable}{@{}>{\raggedright\arraybackslash}p{0.17\qhsuppinnerwidth}>{\raggedright\arraybackslash}p{0.06\qhsuppinnerwidth}>{\raggedright\arraybackslash}p{0.27\qhsuppinnerwidth}>{\raggedleft\arraybackslash}p{0.14\qhsuppinnerwidth}>{\raggedleft\arraybackslash}p{0.12\qhsuppinnerwidth}>{\raggedleft\arraybackslash}p{0.11\qhsuppinnerwidth}>{\raggedleft\arraybackslash}p{0.13\qhsuppinnerwidth}@{}}
\toprule
\textbf{Target condition} & \textbf{ID} & \textbf{Candidate} & \textbf{Mixed \(U\)} & \textbf{\qhsuppSensorimotor{}} & \textbf{Downstream score} & \textbf{Twin randomized} \\
\midrule\endfirsthead
\multicolumn{7}{@{}l@{}}{\textbf{Table S25 (continued)}}\\
\toprule
\textbf{Target condition} & \textbf{ID} & \textbf{Candidate} & \textbf{Mixed \(U\)} & \textbf{\qhsuppSensorimotor{}} & \textbf{Downstream score} & \textbf{Twin randomized} \\
\midrule\endhead
\midrule\endfoot
\bottomrule\endlastfoot
Dojo & 17 & DM0.5-MEM & 0.993999 & 0.305810 & 24.900 & -- \\
Dojo & 11 & Galaxea G0.5 & 0.993115 & 0.320689 & 20.230 & -- \\
Dojo & 16 & Xiaomi-Robotics-1 & 0.992407 & 0.267612 & 20.070 & -- \\
Dojo & 56 & LingBot-VLA & 0.975577 & 0.568681 & 5.500 & -- \\
Dojo & 19 & Xiaomi-Robotics-0 & 0.964345 & 0.398266 & 6.930 & -- \\
Dojo & 3 & MolmoAct2 & 0.958146 & 0.248280 & 8.990 & -- \\
Dojo & 50 & Hy-Embodied-0.5-VLA & 0.937002 & 0.492105 & 13.070 & -- \\
Dojo & 15 & KinRT & 0.927482 & 0.340985 & 13.020 & -- \\
Dojo & 14 & Spatial Forcing & 0.927471 & 0.348889 & 12.380 & -- \\
Dojo & 10 & InternVLA-A1.5 & 0.926797 & 0.613841 & 11.150 & -- \\
Dojo & 1 & \qhsuppPiHalf{} & 0.924366 & 0.341257 & 11.440 & -- \\
Dojo & 8 & InternVLA-A1 & 0.905190 & 0.346585 & 2.480 & -- \\
Dojo & 9 & Galaxea G0 & 0.890424 & 0.495954 & 5.820 & -- \\
Dojo & 4 & \qhsuppPiZero{} & 0.887842 & 0.544371 & 3.480 & -- \\
Dojo & 13 & DM0 & 0.884494 & 0.276392 & 0.450 & -- \\
Dojo & 6 & SmolVLA (single-task) & 0.850328 & 0.283294 & 1.820 & -- \\
Dojo & 47 & StarVLA-GR00T & 0.840821 & 0.285409 & 8.250 & -- \\
Dojo & 24 & H-RDT & 0.763800 & 0.345194 & 0.670 & -- \\
Dojo & 22 & RDT & 0.604345 & 0.264086 & 0.510 & -- \\
Dojo & 5 & GR00T N1.7 & 0.454360 & 0.322275 & 2.850 & -- \\
Dojo & 34 & ABot-M0 & 0.387022 & 0.559540 & 3.670 & -- \\
Dojo & 12 & GO-1 & 0.361428 & 0.316809 & 0.990 & -- \\
\addlinespace
Twin & 18 & DM0.5 & 0.992347 & 0.211938 & 93.600 & 93.300 \\
Twin & 28 & GigaBrain-0.7 & 0.988516 & 0.520071 & 66.800 & 67.920 \\
Twin & 31 & LingBot-VLA-v2 & 0.948679 & 0.369034 & 93.520 & 92.800 \\
Twin & 10 & InternVLA-A1.5 & 0.931648 & 0.431882 & 93.300 & 93.000 \\
Twin & 1 & \qhsuppPiHalf{} & 0.913263 & 0.335314 & 70.660 & 46.000 \\
Twin & 8 & InternVLA-A1 & 0.895761 & 0.362436 & 89.400 & 89.640 \\
Twin & 4 & \qhsuppPiZero{} & 0.875078 & 0.305496 & 46.420 & 16.340 \\
Twin & 21 & Evo-1 & 0.841660 & 0.309601 & 63.840 & 12.600 \\
Twin & 2 & X-VLA & 0.699363 & 0.361161 & 67.960 & 20.950 \\
Twin & 34 & ABot-M0 & 0.593330 & 0.472504 & 57.400 & 30.360 \\
Twin & 22 & RDT & 0.543849 & 0.260147 & 34.500 & 13.720 \\
\addlinespace
Casa365 & 16 & Xiaomi-Robotics-1 & 0.978311 & 0.977546 & 57.400 & -- \\
Casa365 & 30 & RLDX-1 & 0.943563 & 0.997027 & 36.000 & -- \\
Casa365 & 4 & \qhsuppPiZero{} & 0.914325 & 0.963879 & 14.800 & -- \\
Casa365 & 32 & PRTS & 0.907750 & 1.034470 & 39.600 & -- \\
Casa365 & 1 & \qhsuppPiHalf{} & 0.897945 & 1.078056 & 16.900 & -- \\
Casa365 & 27 & GR00T N1.5 & 0.897852 & 0.960520 & 23.900 & -- \\
Casa365 & 25 & GR00T N1.6 & 0.728491 & 1.116601 & 21.900 & -- \\
\addlinespace
Coliseum I & 28 & GigaBrain-0.7 & 0.995591 & 1.034748 & 81.661 & -- \\
Coliseum I & 16 & Xiaomi-Robotics-1 & 0.975934 & 1.165473 & 76.971 & -- \\
Coliseum I & 18 & DM0.5 & 0.961607 & 1.171997 & 84.435 & -- \\
Coliseum I & 10 & InternVLA-A1.5 & 0.949647 & 1.212116 & 65.000 & -- \\
Coliseum I & 1 & \qhsuppPiHalf{} & 0.944331 & 1.127924 & 74.600 & -- \\
Coliseum I & 4 & \qhsuppPiZero{} & 0.854339 & 1.106776 & 36.800 & -- \\
Coliseum I & 5 & GR00T N1.7 & 0.373811 & 1.100074 & 64.600 & -- \\
\addlinespace
Coliseum M & 28 & GigaBrain-0.7 & 0.994414 & 1.377201 & 63.199 & -- \\
Coliseum M & 18 & DM0.5 & 0.969478 & 1.043737 & 63.699 & -- \\
Coliseum M & 16 & Xiaomi-Robotics-1 & 0.956809 & 0.917488 & 60.133 & -- \\
Coliseum M & 10 & InternVLA-A1.5 & 0.956259 & 1.030481 & 37.000 & -- \\
Coliseum M & 1 & \qhsuppPiHalf{} & 0.950747 & 1.130674 & 58.200 & -- \\
Coliseum M & 4 & \qhsuppPiZero{} & 0.904676 & 1.238894 & 34.700 & -- \\
Coliseum M & 5 & GR00T N1.7 & 0.452952 & 1.092316 & 43.800 & -- \\
\addlinespace
Coliseum S & 28 & GigaBrain-0.7 & 0.992723 & 0.963276 & 47.289 & -- \\
Coliseum S & 16 & Xiaomi-Robotics-1 & 0.963362 & 1.045150 & 34.580 & -- \\
Coliseum S & 18 & DM0.5 & 0.961404 & 0.892024 & 61.456 & -- \\
Coliseum S & 10 & InternVLA-A1.5 & 0.949811 & 1.620345 & 27.400 & -- \\
Coliseum S & 1 & \qhsuppPiHalf{} & 0.945203 & 1.254619 & 35.600 & -- \\
Coliseum S & 4 & \qhsuppPiZero{} & 0.874770 & 1.493176 & 13.000 & -- \\
Coliseum S & 5 & GR00T N1.7 & 0.406344 & 1.036481 & 24.900 & -- \\
\addlinespace
Coliseum R & 28 & GigaBrain-0.7 & 0.997422 & 1.034748 & 67.996 & -- \\
Coliseum R & 31 & LingBot-VLA-v2 & 0.979485 & 1.017561 & 63.300 & -- \\
Coliseum R & 4 & \qhsuppPiZero{} & 0.965084 & 1.106776 & 31.300 & -- \\
Coliseum R & 16 & Xiaomi-Robotics-1 & 0.964754 & 1.165473 & 65.816 & -- \\
Coliseum R & 18 & DM0.5 & 0.961594 & 1.171997 & 73.435 & -- \\
Coliseum R & 1 & \qhsuppPiHalf{} & 0.952532 & 1.127924 & 61.300 & -- \\
Coliseum R & 10 & InternVLA-A1.5 & 0.952256 & 1.184128 & 57.500 & -- \\
Coliseum R & 5 & GR00T N1.7 & 0.404049 & 1.100074 & 53.800 & -- \\
\end{longtable}
\endgroup}

\expandafter\def\csname qhsupptablabelS31\endcsname{S26}
\expandafter\long\expandafter\def\csname qhsupptableS31\endcsname{%
\par\Needspace{11\baselineskip}
\begingroup
\noindent{\small \hypertarget{qh-supp:tab:S31}{}\textbf{Table S26}\quad Panel-level mixed-observation \(U\) at each task-coverage level.}\par\nopagebreak
\small
\setlength{\qhsuppinnerwidth}{\dimexpr\linewidth-10\tabcolsep\relax}
\begin{longtable}{@{}>{\raggedright\arraybackslash}p{0.1\qhsuppinnerwidth}>{\raggedright\arraybackslash}p{0.18\qhsuppinnerwidth}>{\raggedleft\arraybackslash}p{0.16\qhsuppinnerwidth}>{\raggedleft\arraybackslash}p{0.16\qhsuppinnerwidth}>{\raggedleft\arraybackslash}p{0.21\qhsuppinnerwidth}>{\raggedleft\arraybackslash}p{0.19\qhsuppinnerwidth}@{}}
\toprule
\textbf{Panel} & \textbf{Task coverage} & \textbf{\qhsuppPiHalf{}} & \textbf{X-VLA} & \textbf{GigaBrain-0.7} & \textbf{ABot-M0} \\
\midrule\endfirsthead
\multicolumn{6}{@{}l@{}}{\textbf{Table S26 (continued)}}\\
\toprule
\textbf{Panel} & \textbf{Task coverage} & \textbf{\qhsuppPiHalf{}} & \textbf{X-VLA} & \textbf{GigaBrain-0.7} & \textbf{ABot-M0} \\
\midrule\endhead
\midrule\endfoot
\bottomrule\endlastfoot
B0 & A & 0.924568 & 0.380344 & 0.998824 & 0.383977 \\
B0 & B & 0.927093 & 0.503767 & 0.995079 & 0.458417 \\
B0 & C & 0.921597 & 0.614264 & 0.992317 & 0.543343 \\
B0 & D & 0.926781 & 0.669603 & 0.990891 & 0.603694 \\
B1 & A & 0.925739 & 0.418368 & 0.998806 & 0.384853 \\
B1 & B & 0.936167 & 0.538066 & 0.994801 & 0.404463 \\
B1 & C & 0.937500 & 0.645181 & 0.991791 & 0.496155 \\
B1 & D & 0.929846 & 0.677428 & 0.985709 & 0.653743 \\
\end{longtable}
\endgroup}

\expandafter\def\csname qhsupptablabelS32\endcsname{S27}
\expandafter\long\expandafter\def\csname qhsupptableS32\endcsname{%
\par\Needspace{6\baselineskip}
\begingroup
\noindent{\small \hypertarget{qh-supp:tab:S32}{}\textbf{Table S27}\quad Archived candidate IDs for the readout-depth comparison.}\par\nopagebreak
\small
\setlength{\qhsuppinnerwidth}{\dimexpr\linewidth-2\tabcolsep\relax}
\begin{longtable}{@{}>{\raggedright\arraybackslash}p{0.22\qhsuppinnerwidth}>{\raggedright\arraybackslash}p{0.78\qhsuppinnerwidth}@{}}
\toprule
\textbf{Setting} & \textbf{Candidate IDs} \\
\midrule\endfirsthead
\multicolumn{2}{@{}l@{}}{\textbf{Table S27 (continued)}}\\
\toprule
\textbf{Setting} & \textbf{Candidate IDs} \\
\midrule\endhead
\midrule\endfoot
\bottomrule\endlastfoot
Dojo & 1, 2, 3, 4, 5, 8, 9, 10, 11, 12, 13, 14, 15, 16, 17, 19, 22, 24, 29, 34 \\
Twin standard & 1, 2, 4, 5, 8, 9, 10, 11, 14, 18, 21, 28, 29, 31, 34, 35 \\
Casa365 & 1, 4, 16, 25, 27, 29, 30, 32, 33, 35, 36, 37 \\
\end{longtable}
\endgroup}

\expandafter\def\csname qhsupptablabelS33\endcsname{S28}
\expandafter\long\expandafter\def\csname qhsupptableS33\endcsname{%
\par\Needspace{10\baselineskip}
\begingroup
\noindent{\small \hypertarget{qh-supp:tab:S33}{}\textbf{Table S28}\quad Public real-robot tasks and object conditions.}\par\nopagebreak
\small
\setlength{\qhsuppinnerwidth}{\dimexpr\linewidth-2\tabcolsep\relax}
\begin{longtable}{@{}>{\raggedright\arraybackslash}p{0.27\qhsuppinnerwidth}>{\raggedright\arraybackslash}p{0.73\qhsuppinnerwidth}@{}}
\toprule
\textbf{Setting} & \textbf{Tasks or object conditions} \\
\midrule\endfirsthead
\multicolumn{2}{@{}l@{}}{\textbf{Table S28 (continued)}}\\
\toprule
\textbf{Setting} & \textbf{Tasks or object conditions} \\
\midrule\endhead
\midrule\endfoot
\bottomrule\endlastfoot
RoboDojo ARX X5 & cover\_blocks, make\_bread, make\_food, pack\_and\_pour\_fruit, store\_in\_safe, insert\_tubes \\
RoboDojo Piper & stack\_and\_cover\_blocks, fill\_pen\_holder, put\_objects\_into\_basket, insert\_charger, stack\_bowls, stand\_up\_bottles \\
RoboDojo Piper X & classify\_objects, disassemble\_LEGO, hang\_mugs, pack\_objects\_into\_backpack, sweep\_blocks, cap\_pen \\
RoboMIND dual-arm UR5e & UR1 nest bowls, UR2 put blocks in a box, UR3 open the lid and move blocks onto a tray, UR4 fold clothes, UR5 stack three colored blocks, UR6 assemble PPR valve fittings \\
PhAIL FR3 specialized & Box-to-box transfer of batteries, scissors, towels, and wooden spoons. \\
DROID FR3 everyday & See \qhsupptref{S35} for the frozen task records. \\
RoboMIND dual-arm Franka (auxiliary) & FR1 pass and hang a cup, FR2 pass and hang a towel, FR3 operate a load switch, FR4 retrieve a button from a cabinet, FR5 sort letters by group, FR6 sort letters by color \\
\end{longtable}
\endgroup}

\expandafter\def\csname qhsupptablabelS34\endcsname{S29}
\expandafter\long\expandafter\def\csname qhsupptableS34\endcsname{%
\par\Needspace{5\baselineskip}
\begingroup
\noindent{\small \hypertarget{qh-supp:tab:S34}{}\textbf{Table S29}\quad Frozen scoring weights and corresponding public closed-loop entries.}\par\nopagebreak
\footnotesize
\setlength{\qhsuppinnerwidth}{\dimexpr\linewidth-4\tabcolsep\relax}
\begin{longtable}{@{}>{\raggedright\arraybackslash}p{0.2\qhsuppinnerwidth}>{\raggedright\arraybackslash}p{0.43\qhsuppinnerwidth}>{\raggedright\arraybackslash}p{0.37\qhsuppinnerwidth}@{}}
\toprule
\textbf{Protocol} & \textbf{Frozen weights / public mirror} & \textbf{Score entry and weight stage} \\
\midrule\endfirsthead
\multicolumn{3}{@{}l@{}}{\textbf{Table S29 (continued)}}\\
\toprule
\textbf{Protocol} & \textbf{Frozen weights / public mirror} & \textbf{Score entry and weight stage} \\
\midrule\endhead
\midrule\endfoot
\bottomrule\endlastfoot
RoboDojo, RoboMIND & OpenPI \qhsuppPiZero{}, \texttt{pi0\_base} & \qhsuppPiZero{} entry in both benchmark papers. Base release. \\
RoboDojo, RoboMIND & OpenPI \qhsuppPiHalf{}, \texttt{pi05\_base} & \qhsuppPiHalf{} entry in both benchmark papers. Base release. \\
RoboDojo & 2toINF/X-VLA-Pt, c1c4a64a7e~\qhsuppcite{xvla} & X-VLA row in the benchmark. Pretrained release. \\
RoboDojo & InternRobotics/InternVLA-A1-3B, 08cf716d41~\qhsuppcite{internvlaa1} & InternVLA-A1 row in the benchmark. Base release. \\
RoboMIND dual-arm & X-Humanoid/XR-1-Stage2, 72803ac7d9~\qhsuppcite{xr1} & XR-1 row in the benchmark. Stage~2 release weights. \\
PhAIL FR3 specialized & GR00T N1.6, 150000 steps & GR00T pick-and-place trials. Task-specific release. \\
PhAIL FR3 specialized & OpenPI \qhsuppPiHalf{} LoRA, 199999 steps & \qhsuppPiHalf{} pick-and-place trials. Task-specific release. \\
PhAIL FR3 specialized & SmolVLA, 200000 steps~\qhsuppcite{smolvla} & SmolVLA pick-and-place trials. Task-specific release. \\
DROID FR3 everyday & nvidia/GR00T-N1.7-DROID, 05e7cc97e4~\qhsuppcite{grootn17} & NVIDIA everyday trials. DROID deployment release. \\
DROID FR3 everyday & allenai/MolmoAct2-DROID, d8c1abd8a2~\qhsuppcite{molmoact2} & Ai2 everyday trials. DROID deployment release. \\
DROID FR3 everyday & OpenPI \qhsuppPiHalf{} (DROID), archived joint-velocity version, \nolinkurl{Gnepua/pi05_droid} & Physical Intelligence everyday trials. Mirror independently reproduced. \\
\end{longtable}
\endgroup}

\expandafter\def\csname qhsupptablabelS35\endcsname{S30}
\expandafter\long\expandafter\def\csname qhsupptableS35\endcsname{%
\par\Needspace{5\baselineskip}
\begingroup
\noindent{\small \hypertarget{qh-supp:tab:S35}{}\textbf{Table S30}\quad Frozen task names and lookup IDs for everyday DROID.}\par\nopagebreak
\footnotesize
\setlength{\qhsuppinnerwidth}{\dimexpr\linewidth-6\tabcolsep\relax}
\begin{longtable}{@{}>{\raggedleft\arraybackslash}p{0.07\qhsuppinnerwidth}>{\raggedright\arraybackslash}p{0.43\qhsuppinnerwidth}>{\raggedleft\arraybackslash}p{0.07\qhsuppinnerwidth}>{\raggedright\arraybackslash}p{0.43\qhsuppinnerwidth}@{}}
\toprule
\textbf{No.} & \textbf{Task ID} & \textbf{No.} & \textbf{Task ID} \\
\midrule\endfirsthead
\multicolumn{4}{@{}l@{}}{\textbf{Table S30 (continued)}}\\
\toprule
\textbf{No.} & \textbf{Task ID} & \textbf{No.} & \textbf{Task ID} \\
\midrule\endhead
\midrule\endfoot
\bottomrule\endlastfoot
1 & \nolinkurl{blocks-in-the-cup} & 33 & \nolinkurl{move-glass-right} \\
2 & \nolinkurl{bottle-from-bowl-to-table} & 34 & \nolinkurl{move-paper-bag-left} \\
3 & \nolinkurl{bottle-from-box-to-table} & 35 & \nolinkurl{move-spoon-left} \\
4 & \nolinkurl{bottle-from-tray-to-table} & 36 & \nolinkurl{move-towel-left} \\
5 & \nolinkurl{bottle-into-the-box} & 37 & \nolinkurl{move-wooden-block-left} \\
6 & \nolinkurl{bottle-into-the-drawer} & 38 & \nolinkurl{open-drawer-cup-in-close} \\
7 & \nolinkurl{bottle-on-the-tray} & 39 & \nolinkurl{open-the-book} \\
8 & \nolinkurl{bottle-onto-table} & 40 & \nolinkurl{open-the-bottom-drawer} \\
9 & \nolinkurl{close-the-bottom-drawer} & 41 & \nolinkurl{open-the-drawer} \\
10 & \nolinkurl{close-the-middle-drawer} & 42 & \nolinkurl{open-the-middle-drawer} \\
11 & \nolinkurl{close-the-top-drawer} & 43 & \nolinkurl{open-the-top-drawer} \\
12 & \nolinkurl{cloth-from-bag-to-table} & 44 & \nolinkurl{pen-out-then-move-cup} \\
13 & \nolinkurl{cloth-in-the-bag} & 45 & \nolinkurl{plush-in-the-box} \\
14 & \nolinkurl{cup-on-the-notebook} & 46 & \nolinkurl{plush-in-the-drawer} \\
15 & \nolinkurl{fold-the-cloth} & 47 & \nolinkurl{press-on-the-lid} \\
16 & \nolinkurl{green-block-in-the-pan} & 48 & \nolinkurl{red-cup-into-the-box} \\
17 & \nolinkurl{keys-into-the-bowl} & 49 & \nolinkurl{screwdriver-from-cup-to-table} \\
18 & \nolinkurl{keys-onto-the-tray} & 50 & \nolinkurl{screwdriver-on-the-tray} \\
19 & \nolinkurl{knife-in-the-drawer} & 51 & \nolinkurl{spoon-from-bowl-to-cup} \\
20 & \nolinkurl{marker-beside-the-mug} & 52 & \nolinkurl{spoon-into-the-cup} \\
21 & \nolinkurl{marker-cloth-fold-into-box} & 53 & \nolinkurl{spoon-on-the-towel} \\
22 & \nolinkurl{marker-from-bowl-to-table} & 54 & \nolinkurl{spoon-onto-the-plate} \\
23 & \nolinkurl{marker-from-cup-to-book} & 55 & \nolinkurl{stir-in-bowl-with-spatula} \\
24 & \nolinkurl{marker-from-glass-to-table} & 56 & \nolinkurl{stuffed-toy-in-the-bag} \\
25 & \nolinkurl{marker-from-tray-to-table} & 57 & \nolinkurl{towel-into-the-carrier-bag} \\
26 & \nolinkurl{marker-in-the-glass} & 58 & \nolinkurl{unfold-the-cloth} \\
27 & \nolinkurl{marker-on-the-book} & 59 & \nolinkurl{unfold-the-shirt} \\
28 & \nolinkurl{marker-out-of-the-mug} & 60 & \nolinkurl{unfold-the-towel} \\
29 & \nolinkurl{marker-to-right-of-table} & 61 & \nolinkurl{wipe-pan-with-cloth} \\
30 & \nolinkurl{move-blue-cup-forward} & 62 & \nolinkurl{wipe-pan-with-towel} \\
31 & \nolinkurl{move-bottle-forward} & 63 & \nolinkurl{wipe-plate-with-cloth} \\
32 & \nolinkurl{move-bowl-forward} & 64 & \nolinkurl{wipe-surface-with-sponge} \\
\end{longtable}
\endgroup}

\expandafter\def\csname qhsupptablabelS36\endcsname{S31}
\expandafter\long\expandafter\def\csname qhsupptableS36\endcsname{%
\par\Needspace{5\baselineskip}
\begingroup
\noindent{\small \hypertarget{qh-supp:tab:S36}{}\textbf{Table S31}\quad Within-setting candidate scores and win rates on real robots. Strict success is a percentage.}\par\nopagebreak
\footnotesize
\setlength{\qhsuppinnerwidth}{\dimexpr\linewidth-10\tabcolsep\relax}
\begin{longtable}{@{}>{\raggedright\arraybackslash}p{0.16\qhsuppinnerwidth}>{\raggedright\arraybackslash}p{0.3\qhsuppinnerwidth}>{\raggedleft\arraybackslash}p{0.13\qhsuppinnerwidth}>{\raggedleft\arraybackslash}p{0.12\qhsuppinnerwidth}>{\raggedleft\arraybackslash}p{0.16\qhsuppinnerwidth}>{\raggedleft\arraybackslash}p{0.13\qhsuppinnerwidth}@{}}
\toprule
\textbf{Setting} & \textbf{Checkpoint} & \textbf{Mixed \(U\)} & \textbf{Strict success} & \textbf{Strict-success win rate} & \textbf{Task-wise win rate} \\
\midrule\endfirsthead
\multicolumn{6}{@{}l@{}}{\textbf{Table S31 (continued)}}\\
\toprule
\textbf{Setting} & \textbf{Checkpoint} & \textbf{Mixed \(U\)} & \textbf{Strict success} & \textbf{Strict-success win rate} & \textbf{Task-wise win rate} \\
\midrule\endhead
\midrule\endfoot
\bottomrule\endlastfoot
ARX X5 & \qhsuppPiHalf{} (multitask) & 0.90237 & 13.333 & 1.000 & 0.889 \\
ARX X5 & InternVLA-A1 & 0.89862 & 3.333 & 0.667 & 0.444 \\
ARX X5 & \qhsuppPiZero{} & 0.87758 & 0.000 & 0.000 & 0.306 \\
ARX X5 & X-VLA & 0.51553 & 1.667 & 0.333 & 0.361 \\
\addlinespace
Piper & InternVLA-A1 & 0.91564 & 18.333 & 0.667 & 0.556 \\
Piper & \qhsuppPiHalf{} (multitask) & 0.90303 & 21.667 & 1.000 & 0.778 \\
Piper & \qhsuppPiZero{} & 0.83750 & 5.000 & 0.000 & 0.306 \\
Piper & X-VLA & 0.60682 & 8.333 & 0.333 & 0.361 \\
\addlinespace
Piper X & InternVLA-A1 & 0.92020 & 0.000 & 0.333 & 0.444 \\
Piper X & \qhsuppPiHalf{} (multitask) & 0.91494 & 3.333 & 1.000 & 0.667 \\
Piper X & \qhsuppPiZero{} & 0.86646 & 0.000 & 0.333 & 0.444 \\
Piper X & X-VLA & 0.59428 & 0.000 & 0.333 & 0.444 \\
\addlinespace
Dual-arm UR5e & \qhsuppPiHalf{} (multitask) & 0.93723 & 53.333 & 1.000 & 0.708 \\
Dual-arm UR5e & \qhsuppPiZero{} & 0.86997 & 46.667 & 0.000 & 0.333 \\
Dual-arm UR5e & XR-1 & 0.71875 & 50.000 & 0.500 & 0.458 \\
\addlinespace
FR3 specialized & GR00T N1.6 (PhAIL) & 0.98146 & 8.873 & 0.500 & 0.562 \\
FR3 specialized & \qhsuppPiHalf{} (PhAIL) & 0.88021 & 9.330 & 1.000 & 0.750 \\
FR3 specialized & SmolVLA (PhAIL) & 0.74412 & 0.000 & 0.000 & 0.188 \\
\end{longtable}
\endgroup}

\expandafter\def\csname qhsupptablabelS37\endcsname{S32}
\expandafter\long\expandafter\def\csname qhsupptableS37\endcsname{%
\par\Needspace{8\baselineskip}
\begingroup
\noindent{\small \hypertarget{qh-supp:tab:S37}{}\textbf{Table S32}\quad Direct top picks by real-robot setting. Top-pick regret is in pp.}\par\nopagebreak
\footnotesize
\setlength{\qhsuppinnerwidth}{\dimexpr\linewidth-10\tabcolsep\relax}
\begin{longtable}{@{}>{\raggedright\arraybackslash}p{0.18\qhsuppinnerwidth}>{\raggedright\arraybackslash}p{0.29\qhsuppinnerwidth}>{\raggedleft\arraybackslash}p{0.16\qhsuppinnerwidth}>{\raggedleft\arraybackslash}p{0.1\qhsuppinnerwidth}>{\raggedleft\arraybackslash}p{0.13\qhsuppinnerwidth}>{\raggedleft\arraybackslash}p{0.14\qhsuppinnerwidth}@{}}
\toprule
\textbf{Setting} & \textbf{Top checkpoint} & \textbf{Spearman \(\rho\)} & \textbf{RBO} & \textbf{Top-pick win rate} & \textbf{Top-pick regret} \\
\midrule\endfirsthead
\multicolumn{6}{@{}l@{}}{\textbf{Table S32 (continued)}}\\
\toprule
\textbf{Setting} & \textbf{Top checkpoint} & \textbf{Spearman \(\rho\)} & \textbf{RBO} & \textbf{Top-pick win rate} & \textbf{Top-pick regret} \\
\midrule\endhead
\midrule\endfoot
\bottomrule\endlastfoot
ARX X5 & \qhsuppPiHalf{} (multitask) & 0.800 & 0.958 & 1.000 & 0.00 \\
Piper & InternVLA-A1 & 0.600 & 0.458 & 0.667 & 3.33 \\
Piper X & InternVLA-A1 & 0.258 & 0.389 & 0.333 & 3.33 \\
Dual-arm UR5e & \qhsuppPiHalf{} (multitask) & 0.500 & 0.875 & 1.000 & 0.00 \\
FR3 specialized & GR00T N1.6 (PhAIL) & 0.500 & 0.500 & 0.500 & 0.46 \\
\end{longtable}
\endgroup}

\expandafter\def\csname qhsupptablabelS38\endcsname{S33}
\expandafter\long\expandafter\def\csname qhsupptableS38\endcsname{%
\par\Needspace{6\baselineskip}
\begingroup
\noindent{\small \hypertarget{qh-supp:tab:S38}{}\textbf{Table S33}\quad Candidate scores and win rates on everyday DROID tasks. Strict success is a percentage.}\par\nopagebreak
\footnotesize
\setlength{\qhsuppinnerwidth}{\dimexpr\linewidth-8\tabcolsep\relax}
\begin{longtable}{@{}>{\raggedright\arraybackslash}p{0.33\qhsuppinnerwidth}>{\raggedleft\arraybackslash}p{0.16\qhsuppinnerwidth}>{\raggedleft\arraybackslash}p{0.17\qhsuppinnerwidth}>{\raggedleft\arraybackslash}p{0.18\qhsuppinnerwidth}>{\raggedleft\arraybackslash}p{0.16\qhsuppinnerwidth}@{}}
\toprule
\textbf{Checkpoint} & \textbf{Mixed \(U\)} & \textbf{Strict success rate} & \textbf{Strict-success win rate} & \textbf{Task-wise win rate} \\
\midrule\endfirsthead
\multicolumn{5}{@{}l@{}}{\textbf{Table S33 (continued)}}\\
\toprule
\textbf{Checkpoint} & \textbf{Mixed \(U\)} & \textbf{Strict success rate} & \textbf{Strict-success win rate} & \textbf{Task-wise win rate} \\
\midrule\endhead
\midrule\endfoot
\bottomrule\endlastfoot
GR00T N1.7 (DROID) & 0.92130 & 24.219 & 0.500 & 0.539 \\
MolmoAct2 (DROID) & 0.99530 & 30.208 & 1.000 & 0.586 \\
OpenPI \qhsuppPiHalf{} (DROID) & 0.86612 & 3.125 & 0.000 & 0.375 \\
\end{longtable}
\endgroup}

%% file: supplement/theory.tex
\qhsuppstart
  \begingroup
  \raggedbottom
  \ifcsname nolinenumbers\endcsname\nolinenumbers\fi
  \setlength{\emergencystretch}{1em}%
  \setlength{\tabcolsep}{3.5pt}%
  \renewcommand{\arraystretch}{1.13}%
  \setcounter{section}{0}\setcounter{equation}{0}%
  \setcounter{table}{0}\setcounter{figure}{0}%
  \renewcommand{\theHsection}{qh-theory.\arabic{section}}%
  \renewcommand{\theHsubsection}{qh-theory.\arabic{section}.\arabic{subsection}}%
  \renewcommand{\theHequation}{qh-theory.\arabic{equation}}%
  \renewcommand{\theHtable}{qh-theory.\arabic{table}}%
  \renewcommand{\theHfigure}{qh-theory.\arabic{figure}}%
  \pdfbookmark[0]{Theoretical Mechanism}{qh-theory:root}

\pagestyle{plain}

\renewcommand{\thesection}{T\arabic{section}}
\renewcommand{\thetable}{T\arabic{table}}
\renewcommand{\thefigure}{T\arabic{figure}}
\renewcommand{\theequation}{T\arabic{equation}}
\renewcommand{\contentsname}{Contents}
\setcounter{tocdepth}{2}

\newcommand{\frontref}[2]{\hyperref[#2]{#1~\ref*{#2}}}
\newcommand{\compactparagraph}[1]{\par\addvspace{.42\baselineskip}\noindent\textbf{#1}\enspace}
\makeatletter
\renewcommand*{\l@section}{\@dottedtocline{1}{0em}{2.75em}}
\renewcommand*{\l@subsection}{\@dottedtocline{2}{1.45em}{3.6em}}
  \let\qhTheoryOriginalAddcontentsline\addcontentsline
  \def\addcontentsline#1#2#3{%
    \def\qhTheoryStream{#1}\def\qhTheoryTOC{toc}%
    \ifx\qhTheoryStream\qhTheoryTOC
      \qhTheoryOriginalAddcontentsline{qht}{#2}{#3}%
    \else
      \qhTheoryOriginalAddcontentsline{#1}{#2}{#3}%
    \fi}
  \def\qhtheorycontents{\section*{\contentsname}\@starttoc{qht}}
\makeatother

\def\maketitlesupplementary{%
  \begin{center}
    \vspace*{0.1in}
    {\Large\bfseries QH Align: Pre-Adaptation Selection of Vision--Language--Action Models\\
    via First-Step Noise--Representation Alignment\par}
    \vspace{0.55em}
    {\large\bfseries Supplementary Material I: Theoretical Mechanism\par}
    \vspace{0.45em}
  \end{center}
  \thispagestyle{plain}%
}

\maketitlesupplementary

\pdfbookmark[1]{Abstract}{supp-abstract}
\section*{Abstract}

\begingroup
\setlength{\parindent}{0pt}
\setlength{\parskip}{5.5pt}
Deploying a pretrained vision--language--action (VLA) base model to a new environment typically requires collecting target demonstrations, post-training each candidate separately, and running costly closed-loop evaluations. QH Align addresses an earlier decision problem: before any post-training, and given only a small set of target-scene observations, can we extract a reliable model-selection signal directly from the internal responses of frozen pretrained bases?

QH Align draws a fixed bank of native initial noise samples for each frozen candidate, pairs them with multiple target observations, and records the action generator's hidden representation during its first forward call. Across variations in object identity, target placement, or workspace layout, do pairs of initial noise samples that are close in noise space still tend to induce nearby first-call hidden representations? If pretraining has organized reusable motion-variation modes in a manner that remains consistent across observations at generation onset, this internal structure leaves a measurable geometric signature after observations are mixed.

Our analysis is driven by a single geometric intuition: if a target task family shares reusable behavioral adjustment modes across scenes, and a pretrained base organizes these behaviors along a common cross-observation coordinate system internally, then repeatedly probing different observations with the same native initial noise causes early generation responses to be modulated by that internal organization. Whenever this modulation is already approximately readable in the first-call hidden representation and remains directionally compatible across observations, both the organizational scale and the relational structure of the model's internal action representation leave Euclidean distance-alignment traces on the initial-noise side---turning pairwise distances in native noise space into a label-free external ruler. QH Align captures this cue through mixed-observation geometric alignment, which decomposes orthogonally into effective representational spread (\(\mathrm{Rank}\)) and pairing-specific structural agreement (\(\mathrm{Rel}\)).

Sections~\ref{sec:formulation}--\ref{sec:decomposition} develop the theoretical framework from problem setup to score decomposition (\frontref{Sec.}{sec:formulation}--\frontref{Sec.}{sec:decomposition}), Section~\ref{sec:adaptation} states the downstream adaptation hypothesis (\frontref{Sec.}{sec:adaptation}), and Sections~\ref{sec:app-a}--\ref{sec:app-c} provide complete mathematical derivations and verifications (\frontref{Sec.}{sec:app-a}--\frontref{Sec.}{sec:app-c}). Throughout, a tabletop placement task and simplified numerical values serve as running illustrations.
\endgroup

\vspace{0.8em}
\pdfbookmark[1]{Contents}{supp-contents}
{\small\qhtheorycontents}

\clearpage

\section{Problem formulation and basic setup}
\label{sec:formulation}

\subsection{Forward queries and dual timescales}
\label{sec:queries-timescales}

At a given moment in a manipulation task, the model receives a multimodal input consisting of camera images, proprioceptive state, and a language instruction. We call this bundle an \emph{observation}, denote a concrete instance by \(o\), and denote a random observation drawn from the target evaluation distribution \(\nu\) by \(O \sim \nu\) (for example, weighting target tasks equally).

Conditioned on \(o\), a stochastic action generator starts from native initial noise and produces a continuous sequence of action commands, called an \emph{action chunk}. For instance, a 10-step chunk with 6 degrees of freedom per step flattens into a 60-dimensional vector. Two distinct notions of time appear here: the index within an action chunk is the robot's physical \emph{execution time}, whereas the progression from pure noise to a completed action chunk is the \emph{generation time} \(t \in [0,1]\). Throughout this note, \(t=0\) denotes generation onset (the pure-noise endpoint) and \(t=1\) denotes generation completion (the action endpoint).

Let \(\theta\) denote a frozen pretrained base, \(Q\) the random native initial noise, and \(q\) a realized noise draw. Holding all other sampling randomness fixed, a single query \((o,q)\) produces two objects:
\begin{equation}\label{eq:query-outputs}
 H_0(o,q)\in\mathbb R^{d_h}, \qquad A_\theta(o,q)\in\mathbb R^{d_a}.
\end{equation}
Here \(H_0(o,q)\) is a designated intermediate hidden representation extracted during the first action-network call at \(t=0\) (specifically, the action-head input in QH Align), \(A_\theta(o,q)\) is the completed action chunk after generation finishes, and \(d_h, d_a\) are their respective dimensions. Computing QH Align stops at \(H_0\), requiring no target action labels, parameter updates, or closed-loop rollouts; the completed action chunk \(A_\theta(o,q)\) enters only in the theoretical analysis to anchor the motion semantics corresponding to the first-call representation.

Reading out at \(t=0\) carries a clear geometric advantage: every query starts directly from native initial noise under a shared reference coordinate frame and identical generation progress. At intermediate or late generation steps, the state already reflects accumulated multi-step predictions and numerical solver updates, entangling the initial noise reference with iterative refinement.

\subsection{Setting S1: Shared local feasible action subspace across observations}
\label{sec:setting-s1}

Consider a tabletop placement task in which a robot arm has grasped an object and must clear the rim of a shallow tray before setting it down. For each observation \(o\), fix one feasible trajectory under that condition as the \emph{reference (nominal) action}, denoted \(a_o^\circ \in \mathbb R^{d_a}\). Around this nominal trajectory, a task family typically admits shared local adjustment modes---for example, raising several consecutive steps near rim clearance while preserving the landing point, or shifting the terminal approach laterally while keeping the height profile intact. Each such adjustment corresponds to an \emph{action direction}. When the tray moves or the grasped object changes pose, \(a_o^\circ\) changes accordingly, yet the same local adjustment directions often remain feasible.

Let \(\mathcal T_o\) denote the set of locally feasible variation directions around \(a_o^\circ\). Collecting \(k\) shared orthonormal action directions as the columns of \(V\), Setting~S1 states:
\begin{equation}\label{eq:setting-s1}
\begin{aligned}
 V\in\mathbb R^{d_a\times k},\qquad V^\top V=I_k,\\
 \operatorname{col}(V)\subseteq\mathcal T_o \quad\text{for }\nu\text{-almost every }o,
\end{aligned}
\end{equation}
where \(I_k\) is the \(k\times k\) identity matrix and \(\operatorname{col}(V)\) is the column space of \(V\). In the placement illustration with \(k=2\) (rim clearance and terminal lateral shift), a locally adjusted trajectory takes the linear form \(a_o^\circ + Vs\) for \(s \in \mathbb R^k\), remaining feasible within an observation-dependent neighborhood \(\lVert s\rVert_2 \le \rho_o\) (\(\rho_o > 0\)). For curved feasible action manifolds, \(\mathcal T_o\) denotes the first-order tangent space at \(a_o^\circ\).

We distinguish the \emph{reference action} \(a_o^\circ\) from the \emph{conditional mean action} \(\bar A_\theta(o) = \mathbb E_Q[A_\theta(o,Q)]\) introduced below. The former is a single feasible trajectory that anchors the local directions of interest, whereas the latter is the statistical mean of the model's outputs over repeated initial-noise draws at fixed \(o\), used to measure output fluctuations. In multimodal settings (e.g., passing left or right around an obstacle), the pointwise average \(\bar A_\theta(o)\) need not itself be feasible, yet it remains the natural baseline for measuring variation.

\subsection{Setting S2: Observation-independent shared initial noise prior}
\label{sec:setting-s2}

The native initial noise \(Q \in \mathbb R^{d_q}\) is sampled independently of the target observation, written \(Q \perp O\). Reusing the same noise bank across observations exposes different task conditions to identical starting-point differences. In the theoretical analysis, we take the native initial noise to be isotropic standard Gaussian, \(Q \sim \mathcal N(0, I_{d_q})\), so that coordinates are independent with zero mean, unit variance, and no preferred direction.

QH Align applies row-wise unit normalization to each noise sample and first-call hidden vector, mapping them to the unit sphere:
\begin{equation}\label{eq:unit-norm}
 X(q)=\frac{q}{\lVert q\rVert_2},\qquad Y(o,q)=\frac{H_0(o,q)}{\lVert H_0(o,q)\rVert_2},
\end{equation}
and we write \(X = X(Q)\) and \(Y = Y(O,Q)\) for the corresponding random unit vectors. Throughout, \(d_q, d_h, d_a\) denote the dimensions of the noise, hidden, and action spaces, which need not match. In practice, each model still receives its complete native noise tensor, while \(X(q)\) in Eq.~\eqref{eq:unit-norm} is constructed over the model's registered active action-noise coordinates.

\section{Velocity field and action structure near generation onset}
\label{sec:flow-matching}

\subsection{Isometric velocity geometry at the pure-noise endpoint (\(t=0\))}
\label{sec:pure-noise}

Consider a straight-line Flow Matching action generator trained with independent coupling. To accommodate differing noise and action-chunk dimensions (\(d_q\) vs.\ \(d_a\)), let an encoder \(\mathcal E_o\) map demonstration actions \(A \in \mathbb R^{d_a}\) into a latent action space \(L = \mathcal E_o(A) \in \mathbb R^{d_q}\) matching the noise dimension, and let a decoder \(\mathcal D_o\) reconstruct the action chunk upon generation completion (for example, decoding a 16-dimensional latent action into a 60-dimensional chunk). We assume that variations along the shared directions \(V\) are faithfully represented in latent space, i.e., \(\lVert V^\top[\mathcal D_o(\mathcal E_o(A)) - A]\rVert_2\) is small; when Flow Matching operates directly in action coordinates, \(\mathcal E_o\) and \(\mathcal D_o\) reduce to the identity map.

During training, an initial noise sample \(Q\) is paired independently with a demonstration latent action \(L\) to form the linear interpolant \(S_t = (1-t)Q + tL\), with constant velocity supervision \(L - Q\). Under mean squared error loss, the Bayes-optimal velocity field \(v^\star\) at fixed \((o, t, S_t)\) is the conditional expectation \(\mathbb E[L - Q \mid S_t, O=o]\) (derived in vector form in Section~\ref{sec:app-a}).

At \(t=0\), the state seen by the network is simply the initial noise \(S_0 = q\). Because \(Q\) is independent of \((O, A)\) during training, conditioning on \(q\) leaves the conditional mean of \(L\) equal to its prior mean \(\mu_o^L = \mathbb E[L \mid O=o]\), yielding
\begin{equation}\label{eq:t0-velocity}
\begin{aligned}
 v^\star(q,0,o) &= \mu_o^L-q,\\
 \bigl\lVert v^\star(q,0,o)-v^\star(q',0,o)\bigr\rVert_2 &= \lVert q-q'\rVert_2.
\end{aligned}
\end{equation}
Equation~\eqref{eq:t0-velocity} establishes the first geometric role of initial noise as a reference: \emph{at fixed observation \(o\), the Euclidean distance between two initial noise samples exactly equals the difference in the optimal starting velocity.} Changing the observation (e.g., object or tray position) shifts only the mean action \(\mu_o^L\), leaving the velocity difference induced by a given noise pair unchanged. Note that Eq.~\eqref{eq:t0-velocity} uses unnormalized distances in \(q\), whereas QH Align operates on the unit-sphere geometry of Eq.~\eqref{eq:unit-norm}: for noise samples of similar norm, unit normalization acts as a uniform rescaling, and when norms differ, QH Align focuses on angular proximity on the unit sphere.

\subsection{First-order expansion near \(t=0\) and action-covariance modulation}
\label{sec:first-order}

Exactly at \(t=0\), the optimal velocity \(v^\star(q,0,o)\) depends only on the conditional mean \(\mu_o^L\) and cannot distinguish two conditions that share the same mean action but allow different feasible variation directions (e.g., one varying primarily in rim clearance and the other in terminal lateral shift).

To expose how the learned action distribution acts immediately after onset, move an infinitesimal step \(t > 0\) along the reference path \(s_t = (1-t)q + t\mu_o^L\). Let \(\Sigma_o^L = \operatorname{Cov}(L \mid O=o)\) denote the conditional latent-action covariance. When \(L\) is bounded, the optimal velocity admits the first-order asymptotic expansion (derived in Section~\ref{sec:app-a}):
\begin{equation}\label{eq:t-small-expansion}
\begin{aligned}
 v^\star(s_t,t,o) &= \mu_o^L-q+t\,\Sigma_o^L q+e_t,\\
 \frac{\lVert e_t\rVert_2}{t} &\longrightarrow 0 \quad (t\downarrow 0),
\end{aligned}
\end{equation}
where \(e_t\) is a higher-order remainder. Once generation leaves the pure-noise endpoint, the leading correction to the optimal velocity is governed directly by the linear action of the conditional covariance \(\Sigma_o^L\) on the initial noise \(q\).

For illustration, suppose two latent coordinates align with rim clearance and lateral shift and vary independently. If their variances are \((4,1)\), then \(q=(1,1)\) produces a first-order correction \(t(4,1)\); if another condition has variances \((1,4)\), the same noise sample yields \(t(1,4)\). Thus, \emph{for the same initial noise input, the way a generative model modulates that noise is directly shaped by the action covariance structure learned during pretraining.} While Eq.~\eqref{eq:t-small-expansion} characterizes the ideal velocity field near \(t=0\), linking this behavior to the first-call hidden state \(H_0\) of a frozen base requires two mechanistic assumptions on representation readability and cross-observation consistency.

\section{Mechanistic assumptions linking action variation to first-call representations}
\label{sec:assumptions}

\subsection{Assumption H1: First-step linear readability of shared action variations}
\label{sec:h1}

Even though the velocity output at \(t=0\) exposes only the conditional mean, the action network jointly processes observation conditioning and initial noise during its very first forward call; its hidden state \(H_0\) may already organize motion coordinates that guide subsequent refinement (such as an internal rim-clearance variable). Assumption~H1 formalizes this early readability as a local linear readout condition.

First center both representations by their conditional means at fixed \(o\). Let \(b_o = \mathbb E_Q[Y(o,Q)]\) be the conditional mean of the unit-normalized hidden representation and \(\bar A_\theta(o) = \mathbb E_Q[A_\theta(o,Q)]\) the conditional mean action chunk. Suppose there exists a shared set of \(k\) orthonormal hidden directions \(W \in \mathbb R^{d_h \times k}\) (\(W^\top W = I_k\)), and define the projected first-call hidden coordinates and final action variation coordinates:
\begin{equation}\label{eq:centered-coords}
\begin{aligned}
 z_o(q)&=W^\top\bigl[Y(o,q)-b_o\bigr]\in\mathbb R^k,\\
 a_o(q)&=V^\top\bigl[A_\theta(o,q)-\bar A_\theta(o)\bigr]\in\mathbb R^k.
\end{aligned}
\end{equation}
Conditional centering removes only the observation-specific offset and preserves all relative differences between noise samples under the same observation (for instance, if two noise draws yield rim clearances of 22\,mm and 26\,mm, their 4\,mm separation is unchanged whether measured relative to a 20\,mm reference trajectory as \(+2,+6\) or relative to their mean as \(-2,+2\)).

\compactparagraph{Assumption H1 (First-step linear readability).}
There exist observation-dependent linear maps \(C_o \in \mathbb R^{k \times k}\) and constants \(0 < c_- \le c_+ < \infty\), \(0 \le \delta_{\mathrm{act}} < 1\) (with \(\mathbb E_{O,Q}\lVert a_O(Q)\rVert_2^2 > 0\)) such that
\begin{equation}\label{eq:h1}
\begin{aligned}
 a_o(q) &= C_o z_o(q)+\varepsilon_o(q),\\
 c_-\lVert u\rVert_2 &\le \lVert C_o u\rVert_2 \le c_+\lVert u\rVert_2 \quad\forall u\in\mathbb R^k,\\
 \mathbb E_{O,Q}\lVert\varepsilon_O(Q)\rVert_2^2 &\le \delta_{\mathrm{act}}^2\,\mathbb E_{O,Q}\lVert a_O(Q)\rVert_2^2.
\end{aligned}
\end{equation}
Here \(C_o\) allows observation-specific scaling and coordinate calibration, its singular-value bounds \(c_-, c_+\) ensure non-degenerate and bounded readout gain along the shared directions, and \(\varepsilon_o\) is a bounded readout residual. Intuitively, \emph{variations of the final action chunk along the shared physical directions \(V\) are approximately linearly readable from a common first-call hidden subspace \(W\).} Note that \(W\) and \(C_o\) state only the existence of readable action-variation information at the first call, without restricting subsequent network nonlinearities or internal causal pathways.

\subsection{Assumption H2: Cross-observation compatible noise sensitivity}
\label{sec:h2}

Readability alone is not sufficient for mixed-observation geometric comparison: responses to the same initial-noise perturbation must also remain \emph{directionally compatible across observations}. For example, if a noise perturbation shifts the rim-clearance hidden coordinate by \(+0.8\) in one scene and \(+0.4\) in another, equal mixing preserves a net trend of \(+0.6\); by contrast, if the second scene responds with \(-0.8\), averaging across observations cancels the trend to zero.

To quantify this cross-observation trend, fix \(o\) and define the optimal linear prediction matrix \(B_o\) from unit-normalized noise \(X(Q)\) to hidden coordinates \(z_o(Q)\), together with its cross-observation expectation \(B\) (derived in Section~\ref{sec:app-b}):
\begin{equation}\label{eq:bo-b}
 B_o=d_q\,\mathbb E_Q\bigl[z_o(Q)X(Q)^\top\bigr]\in\mathbb R^{k\times d_q}, \quad B=\mathbb E_O[B_O].
\end{equation}
The factor \(d_q\) arises from the isotropy of a unit-normalized standard Gaussian vector, each coordinate of which has variance \(1/d_q\). This linear projection extracts the dominant response trend without restricting the model itself to be linear.

\compactparagraph{Assumption H2 (Cross-observation compatible noise sensitivity).}
There exist \(k\) shared orthonormal noise directions \(V_Q \in \mathbb R^{d_q \times k}\) (\(V_Q^\top V_Q = I_k\)) and a constant \(\beta > 0\) such that
\begin{equation}\label{eq:h2}
 \lVert B V_Q u\rVert_2 \ge \beta\lVert u\rVert_2 \qquad\text{for all }u\in\mathbb R^k.
\end{equation}
Equation~\eqref{eq:h2} states that even after averaging over observations, noise perturbations along \(V_Q\) retain a non-degenerate net response in the shared hidden coordinates. A simple concrete case occurs when \(B_o V_Q\) is positive diagonal for each \(o\): magnitudes may vary across scenes while the shared directions survive mixing (for a single shared variation mode, taking \(k=1\) suffices).

Across all three spaces, \(V_Q\), \(W\), and \(V\) reside in their respective native spaces and only require the shared dimension to satisfy \(k \le \min(d_q, d_h, d_a)\) (e.g., 16-dimensional noise, 128-dimensional hidden states, and 60-dimensional action chunks can all accommodate \(k=2\) shared motion coordinates). Crucially, computing QH Align never requires explicitly estimating \(V_Q\), \(W\), or \(V\).

\section{Connecting cross-observation responses to initial-noise geometry}
\label{sec:geometry}

\subsection{Preservation of cross-observation cross-covariance}
\label{sec:cross-cov}

Let \(Z = z_O(Q)\) denote the random first-call hidden projection. Because all observations share an observation-independent noise prior, \(\mathbb E[X \mid O] = 0\), so the observation-specific mean shift \(b_O\) in Eq.~\eqref{eq:centered-coords} is uncorrelated with \(X\) and contributes zero to the cross-covariance \(\operatorname{Cov}(Y,X) \in \mathbb R^{d_h \times d_q}\). Taking expectations over \(O\) in Eq.~\eqref{eq:bo-b} gives
\begin{equation}\label{eq:cross-cov}
 W^\top\operatorname{Cov}(Y,X) = \operatorname{Cov}(Z,X) = \frac{B}{d_q}.
\end{equation}
Equation~\eqref{eq:cross-cov} directly links Assumption~H2 to linear CKA. At the population level, the numerator of linear CKA is the squared Frobenius norm \(\lVert\operatorname{Cov}(Y,X)\rVert_F^2\) (Section~\ref{sec:app-b}). Since \(W\) has orthonormal columns, Eq.~\eqref{eq:cross-cov} implies that the action-related cross-observation response contributes an exact nonnegative component \(\lVert B\rVert_F^2 / d_q^2\) to the population CKA numerator. Finite-block random-pairing baseline effects are analyzed in Section~\ref{sec:decomposition}.

\subsection{Statistical relationship between Euclidean noise distance and shared response magnitude}
\label{sec:euclidean-ruler}

View \(BX\) as the shared linear response that survives observation mixing. For two independent unit noise draws \(X, X'\), the difference in their shared responses is \(B(X - X')\). Even if the model is sensitive only to a \(k\)-dimensional subspace while noise is drawn across all \(d_q\) dimensions, the isotropy of unit-normalized standard Gaussian vectors implies that, conditioned on the Euclidean distance \(\lVert X - X'\rVert_2 = \ell\), the difference vector allocates an expected squared length of \(\ell^2 / d_q\) to every orthogonal direction. Consequently (Section~\ref{sec:app-b}),
\begin{equation}\label{eq:expected-distance}
 \mathbb E\!\left[ \lVert B(X-X')\rVert_2^2 \,\middle|\, \lVert X-X'\rVert_2=\ell \right]
 = \frac{\lVert B\rVert_F^2}{d_q}\,\ell^2.
\end{equation}
Equation~\eqref{eq:expected-distance} explains why ambient noise geometry remains informative: although an individual pair of noise samples may differ mainly in directions ignored by the model, across isotropic high-dimensional draws, pairs separated by a larger Euclidean distance in noise space also exhibit proportionally larger expected separation along the model's shared sensitive directions. Hence, \emph{even when a policy reuses only a low-dimensional family of motion directions, overall Euclidean distance in initial noise space provides an effective geometric ruler.}

Equation~\eqref{eq:expected-distance} describes an expectation over shared cross-observation responses; for any single pair, full hidden-state distances are also affected by observation differences and other internal features. This reflects the specific facet of representation structure targeted by QH Align: while specific poses and amplitudes adapt to each scene, does the same bank of initial noise preserve a consistent relative organization across observations?

\section{Constructing the QH Align score via linear CKA}
\label{sec:score-construction}

\subsection{Mixed-observation cyclic query blocks}
\label{sec:cyclic-blocks}

In practice, we sample \(n\) target observations \(o_0,\ldots,o_{n-1}\) and \(n\) native initial noise draws \(q_0,\ldots,q_{n-1}\), evaluate the full \(n\times n\) observation--noise query grid, and partition it into \(n\) balanced mixed-observation blocks. Block \(b\) consists of the \(n\) queries \(\bigl(o_i, q_{(i+b)\bmod n}\bigr)\) for \(i = 0,\ldots,n-1\). Table~\ref{tab:cyclic-blocks} illustrates this layout for \(n=3\).

\begin{table}[!htbp]\centering
\caption{Mixed-observation cyclic query blocks for \(n=3\). Each block contains every observation and every initial noise draw once, while all \(n\) blocks partition the full \(n\times n\) grid.}
\label{tab:cyclic-blocks}
\small
\begin{tabular}{@{}llll@{}}
\toprule
Block & Query 1 & Query 2 & Query 3 \\
\midrule
Block 0 & \((o_0,q_0)\) & \((o_1,q_1)\) & \((o_2,q_2)\) \\
Block 1 & \((o_0,q_1)\) & \((o_1,q_2)\) & \((o_2,q_0)\) \\
Block 2 & \((o_0,q_2)\) & \((o_1,q_0)\) & \((o_2,q_1)\) \\
\bottomrule
\end{tabular}\end{table}
Because any two hidden vectors within the same block originate from different observations, this cyclic pairing forces the alignment metric to evaluate \emph{noise--representation relationships that remain consistent across observations}. The standard evaluation configuration uses \(n=16\) (16 queries per block, 16 blocks per panel), averages block scores equally within each panel, and averages over two independently sampled observation--noise panels to reduce sampling variance.

\subsection{Centered Gram matrices and linear CKA scoring}
\label{sec:gram-cka}

For a single query block, stack the unit-normalized noise and hidden vectors row-wise into matrices \(\mathbf X \in \mathbb R^{n\times d_q}\) and \(\mathbf Y \in \mathbb R^{n\times d_h}\). Their Gram matrices \(\mathbf X\mathbf X^\top\) and \(\mathbf Y\mathbf Y^\top\) are both \(n\times n\), mapping spaces of arbitrary native dimensions onto a common query-indexed relational matrix.

Let \(P = I_n - \mathbf 1\mathbf 1^\top / n\) denote the block centering matrix (\(\mathbf 1 \in \mathbb R^n\) is the all-ones column vector), and form the centered Gram matrices:
\begin{equation}\label{eq:centered-gram}
 K_Q = P\mathbf X\mathbf X^\top P,\qquad K_H = P\mathbf Y\mathbf Y^\top P.
\end{equation}
Centering is equivalent to translating the point cloud centroid to the origin before computing pairwise inner products. Because every row of \(\mathbf X\) and \(\mathbf Y\) has unit norm, squared Euclidean distances satisfy \(\lVert x_i - x_j\rVert_2^2 = 2 - 2\langle x_i, x_j\rangle\); writing \(D_M^{(2)}\) for the pairwise squared distance matrix (\(M \in \{Q, H\}\)), we have \(K_M = -\tfrac{1}{2} P D_M^{(2)} P\). Thus, \emph{comparing \(K_Q\) and \(K_H\) is mathematically equivalent to comparing two identically centered pairwise Euclidean distance geometries.}

In the non-degenerate case (\(\lVert K_Q\rVert_F, \lVert K_H\rVert_F > 0\)), the block-level linear CKA score is the cosine similarity between the two centered Gram matrices:
\begin{equation}\label{eq:linear-cka}
 U = \operatorname{CKA}(K_Q,K_H) = \frac{\langle K_Q,K_H\rangle_F}{\lVert K_Q\rVert_F\,\lVert K_H\rVert_F}.
\end{equation}
We have \(U=1\) when \(K_Q\) and \(K_H\) are positively proportional; if either side collapses to a constant vector within a block, its centered Gram matrix vanishes and no relational geometry is present to compare.

\section{Orthogonal decomposition of QH Align: effective rank (\texorpdfstring{\(\mathrm{Rank}\)}{Rank}) and pairing (\texorpdfstring{\(\mathrm{Rel}\)}{Rel})}
\label{sec:decomposition}

\subsection{Random-permutation baseline and the effective-rank term (\texorpdfstring{\(\mathrm{Rank}\)}{Rank})}
\label{sec:rank-term}

On a finite query block (such as \(n=16\)), linear CKA attains a strictly positive baseline value even when noise samples and hidden representations are completely unrelated. Hold the observations and hidden vectors fixed and uniformly permute the noise indices within the block: both point-cloud shapes and eigenspectra remain unchanged, while the true one-to-one sample pairing is destroyed. \emph{The expected linear CKA under uniform random permutation is precisely the \(\mathrm{Rank}\) term defined below.}

Let \(\{\lambda_j\}\) denote the eigenvalues of a centered Gram matrix \(K\). Its \emph{effective rank} is defined as
\begin{equation}\label{eq:eff-rank}
 r(K) = \frac{\bigl(\sum_j \lambda_j\bigr)^2}{\sum_j \lambda_j^2} = \frac{(\operatorname{tr} K)^2}{\lVert K\rVert_F^2}.
\end{equation}
The effective rank measures across how many principal directions variance is evenly distributed: four equal eigenvalues of \(1\) yield \(r(K)=4\), whereas variance concentrated along one axis (e.g., eigenvalues \(9\) and \(1\)) yields \(r(K)\approx 1.22\). Because centering \(n\) queries leaves at most \(n-1\) degrees of freedom, \(r(K) \le n-1\) always holds.

\subsection{True-pairing gain (\texorpdfstring{\(\mathrm{Rel}\)}{Rel}) and exact orthogonal decomposition}
\label{sec:rel-term}

Define the residual relational matrix \(E_M = K_M - \frac{\operatorname{tr}(K_M)}{n-1} P\) for \(M \in \{Q, H\}\), obtained by subtracting the random-permutation expectation from \(K_M\). The residual \(E_M\) isolates the geometry that distinguishes specific sample pairs. The block-level QH Align score then decomposes orthogonally into two exact terms (proved in Section~\ref{sec:app-c}):
\begin{equation}\label{eq:rank-rel}
 U = \underbrace{\frac{\sqrt{r(K_Q)\,r(K_H)}}{n-1}}_{\mathrm{Rank}}
   + \underbrace{\frac{\langle E_Q,E_H\rangle_F}{\lVert K_Q\rVert_F\,\lVert K_H\rVert_F}}_{\mathrm{Rel}}.
\end{equation}
Equation~\eqref{eq:rank-rel} separates two distinct statistical effects:
\begin{itemize}
 \setlength{\itemsep}{2pt}\setlength{\parskip}{0pt}
 \item \textbf{\(\mathrm{Rank}\)} depends solely on the eigenspectra of \(K_Q\) and \(K_H\), capturing the balance of representational spread. For a fixed noise block, a hidden representation that spreads evenly across more directions achieves a higher \(\mathrm{Rank}\).
 \item \textbf{\(\mathrm{Rel}\)} measures the additional pairwise relational agreement preserved by the true sample pairing beyond the random-permutation baseline. It is positive when pairs that are unusually close in noise space also tend to be unusually close in hidden space, and can be negative when the pairing structure is mismatched.
\end{itemize}

A four-point planar example makes this separation transparent. Let the noise side consist of the four unit vectors \((1,0), (0,1), (-1,0), (0,-1)\) (East, North, West, South). Let the hidden side use the exact same four points, differing only in how rows are paired with the noise draws (Table~\ref{tab:four-point}).

\begin{table}[!htbp]
\centering
\caption{Four-point planar example separating \(\mathrm{Rank}\) and \(\mathrm{Rel}\). Both hidden orderings have identical eigenspectra and therefore identical \(\mathrm{Rank}=2/3\), whereas permuting the pairing reverses \(\mathrm{Rel}\) from positive to negative.}
\label{tab:four-point}
\small
\begin{tabular}{@{}llrrr@{}}
\toprule
Hidden row ordering & Pairing geometry & \(\mathrm{Rank}\) & Total \(U\) & \(\mathrm{Rel}\) \\
\midrule
East, North, West, South & Antipodal pairs match original indices & \(2/3\) & \(1\) & \(1/3\) \\
East, West, North, South & Swaps which noise pairs map to antipodal hidden points & \(2/3\) & \(1/2\) & \(-1/6\) \\
\bottomrule
\end{tabular}
\end{table}

Both orderings share identical point-cloud geometry and eigenspectra, giving \(\mathrm{Rank}=2/3\). Swapping the second and third rows alters only the pairing between noise and hidden points, turning \(\mathrm{Rel}\) from \(+1/3\) to \(-1/6\) and lowering \(U\) accordingly. Thus, \emph{\(\mathrm{Rank}\) measures overall representational spread, whereas \(\mathrm{Rel}\) measures pairing-specific structural consistency with native initial noise.}

\subsection{Spectral representativeness and interpretive boundaries}
\label{sec:boundaries}

Interpreting \(\mathrm{Rank}\) and \(\mathrm{Rel}\) as proxies for pretrained action structure requires keeping two statistical and geometric boundaries in mind:

\compactparagraph{1. Spectral representativeness for \(\mathrm{Rank}\).}
\(\mathrm{Rank}\) directly measures the effective spread of the full first-call hidden representation \(Y\), which also reflects observation identity, visual semantics, and other non-action variation. For \(r(K_H)\) to track the coverage of shared motion responses, the action-relevant subspace must account for a substantial share of total hidden variance. Writing \(\Gamma_Z = \operatorname{Cov}(Z)\) and \(\Gamma_Y = \operatorname{Cov}(Y)\), we may supplement Assumption~H1 with a spectral representativeness condition: there exists \(0 < \eta \le 1\) such that
\begin{equation}\label{eq:spectral-rep}
 \min\left\{ \frac{\operatorname{tr}\Gamma_Z}{\operatorname{tr}\Gamma_Y},\; \frac{\lVert\Gamma_Z\rVert_F}{\lVert\Gamma_Y\rVert_F} \right\} \ge \eta.
\end{equation}
The two ratios bound the fraction of total variance and dominant-direction energy captured by the action readout. By Eq.~\eqref{eq:eff-rank}, the population effective-rank ratio satisfies \(\eta^2 \le r(\Gamma_Y)/r(\Gamma_Z) \le \eta^{-2}\) (verified in Section~\ref{sec:app-c}), so \(r(\Gamma_Y)\) closely tracks \(r(\Gamma_Z)\) only when \(\eta\) is sufficiently close to \(1\). Moreover, effective rank measures relative spread rather than absolute physical amplitude (small-amplitude jitter can still exhibit high effective rank), and the desirable dimensionality also depends on the degrees of freedom required by the target task.

\compactparagraph{2. Non-uniqueness of \(\mathrm{Rel}\) and nearly equidistant noise.}
Assumptions~H1 and~H2 provide a constructive mechanism by which pretrained action structure generates positive \(\mathrm{Rel}\) (Section~\ref{sec:app-b} quantifies the finite-block expected contribution of shared linear responses). However, high \(\mathrm{Rel}\) is not uniquely caused by task-relevant action organization: a network that passes initial noise through nearly identically can also obtain a high pairing score. Conversely, if the noise samples in a block are nearly equidistant from one another, then \(E_Q \approx 0\) and few pairwise distance contrasts exist, so total \(U\) can be high while \(\mathrm{Rel}\) remains near zero. Examining \(\mathrm{Rank}\) and \(\mathrm{Rel}\) jointly therefore clarifies whether a high QH Align score stems from broad spectral spread or from genuine noise--representation pairing agreement.

\section{From pre-adaptation representation scores to downstream base selection}
\label{sec:adaptation}

Sections~\ref{sec:formulation}--\ref{sec:decomposition} establish the mechanistic chain from generative pretraining to first-call alignment: shared native initial noise supplies a repeatable input reference; Flow Matching training induces action-covariance modulation near generation onset; and under first-step readability (H1) and cross-observation compatibility (H2), part of this shared organization enters the centered Gram matrices of linear CKA, where \(\mathrm{Rank}\) and \(\mathrm{Rel}\) separate representational spread from pairing-specific agreement.

Connecting these pre-adaptation measurements to post-training selection advantage requires a \emph{downstream adaptation hypothesis}. Suppose the target task family reuses previously learned motion-adjustment modes (such as rim clearance and terminal lateral shift in placement), requiring post-training mainly to calibrate new rim heights, grasp poses, or landing tolerances. Under a limited adaptation budget, pretrained bases that already exhibit broader effective spread and stronger cross-observation pairing consistency at the first call are expected to adapt more efficiently.

Let \(J_m(\theta)\) denote the mean target-task performance of base \(\theta\) after post-training under budget \(m\). For comparable candidate pairs \((\theta_1, \theta_2)\) evaluated on the same target task family and adaptation budget, whenever their score differences are driven by reusable target motion responses, this motivates the testable statistical hypothesis
\begin{equation}\label{eq:adapt-hyp}
\begin{aligned}
 \Pr\bigl(J_m(\theta_1) > J_m(\theta_2) \mid\;& \mathrm{Rank}_1 > \mathrm{Rank}_2,\\
 & \mathrm{Rel}_1 > \mathrm{Rel}_2\bigr) > \tfrac{1}{2},
\end{aligned}
\end{equation}
where subscripts \(1,2\) index the two candidate bases and the probability is over comparable pairs satisfying the premise. Equation~\eqref{eq:adapt-hyp} states that candidates scoring higher on both \(\mathrm{Rank}\) and \(\mathrm{Rel}\) more frequently achieve superior post-adaptation performance under equal budget; bridging pre-adaptation representation alignment to post-training gain remains an empirical hypothesis to be verified by adaptation experiments.

\section{Derivation of the Flow Matching velocity field near generation onset}
\label{sec:app-a}

This section derives Eqs.~\eqref{eq:t0-velocity} and~\eqref{eq:t-small-expansion}. Fix an observation \(O=o\); where unambiguous, conditioning on \(O=o\) is kept implicit in intermediate expressions.

\compactparagraph{Step 1: Optimal velocity under mean squared error.}
Conditioned on \(S_t = s\), the velocity supervision target is the random vector \(T = L - Q\). Let \(m_T = \mathbb E[T \mid S_t=s, O=o]\). For any candidate prediction \(v\), expanding \(T - v = (T - m_T) + (m_T - v)\) and taking conditional expectations causes the cross term to vanish because \(\mathbb E[T - m_T \mid S_t=s, O=o] = 0\), giving
\begin{align*}
 \mathbb E\!\left[\lVert T - v\rVert_2^2 \,\middle|\, S_t=s, O=o\right]
 &= \mathbb E\!\left[\lVert T - m_T\rVert_2^2 \,\middle|\, S_t=s, O=o\right]\\
 &\quad + \lVert m_T - v\rVert_2^2.
\end{align*}
Hence the unique minimizer is \(v^\star(s,t,o) = m_T\). Since \(S_t = (1-t)Q + tL\) implies \(L - Q = (L - S_t)/(1-t)\), for all \(t < 1\) we obtain
\begin{equation}\label{eq:app-a1}
 v^\star(s,t,o) = \frac{\mathbb E[L \mid S_t=s, O=o] - s}{1-t}.
\end{equation}
Setting \(t=0\) (where \(S_0 = Q\) is independent of \(L\)) immediately yields Eq.~\eqref{eq:t0-velocity}.

\compactparagraph{Step 2: Posterior weights along the reference path.}
Let \(\xi = L - \mu_o^L\) be the centered latent action, so \(\mathbb E[\xi \mid O=o] = 0\) and \(\mathbb E[\xi\xi^\top \mid O=o] = \Sigma_o^L\). Along the reference path \(s_t = (1-t)q + t\mu_o^L\), realizing \(S_t = s_t\) for a candidate \(\xi\) requires initial noise \(Q = q - \kappa\xi\), where \(\kappa = t/(1-t)\). Dropping the common factor \(\exp(-\lVert q\rVert_2^2 / 2)\) from the standard Gaussian density \(\exp(-\lVert q - \kappa\xi\rVert_2^2 / 2)\), the relative posterior weight of candidate \(\xi\) is
\[
 w_\kappa(\xi) = \exp\!\left(\kappa q^\top \xi - \tfrac{1}{2}\kappa^2\lVert\xi\rVert_2^2\right).
\]
As \(t \downarrow 0\) (so \(\kappa \to 0\)), the first-order expansion is \(w_\kappa(\xi) = 1 + \kappa q^\top \xi + o(\kappa)\): all prior actions still contribute to the conditional average, but candidates aligned with \(q\) receive slightly higher weight.

\compactparagraph{Step 3: First-order expansion of the conditional expectation.}
Normalizing the posterior weights gives
\[
 \mathbb E[\xi \mid S_t=s_t, O=o] = \frac{\mathbb E[\xi\, w_\kappa(\xi) \mid O=o]}{\mathbb E[w_\kappa(\xi) \mid O=o]}.
\]
Because \(\mathbb E[\xi \mid O=o] = 0\), the first-order term in the denominator vanishes (\(\mathbb E[w_\kappa(\xi) \mid O=o] = 1 + O(\kappa^2)\)), while the first-order term in the numerator is
\[
 \kappa\,\mathbb E[\xi(q^\top\xi) \mid O=o] = \kappa\,\Sigma_o^L q.
\]
When \(L\) is bounded, the exponential remainder is \(o(\kappa)\). Substituting \(\mathbb E[L \mid S_t=s_t, O=o] = \mu_o^L + \kappa\,\Sigma_o^L q + o(\kappa)\) into Eq.~\eqref{eq:app-a1} and simplifying \(\kappa/(1-t) = t + O(t^2)\) yields \(v^\star(s_t,t,o) = \mu_o^L - q + t\,\Sigma_o^L q + e_t\) with \(\lVert e_t\rVert_2 / t \to 0\), proving Eq.~\eqref{eq:t-small-expansion}. Thus, the common starting geometry stems from independent coupling, whereas selective first-order modulation arises directly from the latent-action covariance.

\section{Cross-observation shared responses and the linear CKA numerator}
\label{sec:app-b}

\compactparagraph{Optimal linear prediction coefficients.}
For a unit-normalized standard Gaussian vector \(X\), \(\mathbb E[X] = 0\). By single-coordinate sign-flip symmetry, \(\mathbb E[X_a X_b] = 0\) for \(a \ne b\); by isotropy and \(\lVert X\rVert_2^2 = 1\), every coordinate has identical second moment \(1/d_q\), giving \(\mathbb E[XX^\top] = I_{d_q} / d_q\). At fixed \(o\), minimizing \(\mathbb E_Q\lVert z_o(Q) - B_o X\rVert_2^2\) over \(B_o\) yields the normal equation \(\mathbb E_Q[(z_o(Q) - B_o X)X^\top] = 0\), which directly gives Eq.~\eqref{eq:bo-b}. Taking expectations over \(O\) then yields Eq.~\eqref{eq:cross-cov}.

\compactparagraph{Gram inner product and cross-covariance.}
For a query block, let \(\widetilde{\mathbf X} = P\mathbf X\) and \(\widetilde{\mathbf Y} = P\mathbf Y\) be the row-centered feature matrices. Expanding the Frobenius inner product of the centered Gram matrices in Eq.~\eqref{eq:centered-gram} and exchanging summation order gives
\begin{align*}
 \langle K_Q,K_H\rangle_F
 &= \sum_{i,j} \left(\sum_a \widetilde{\mathbf X}_{ia}\widetilde{\mathbf X}_{ja}\right)\!\left(\sum_b \widetilde{\mathbf Y}_{ib}\widetilde{\mathbf Y}_{jb}\right) \\
 &= \sum_{a,b} \left(\sum_i \widetilde{\mathbf X}_{ia}\widetilde{\mathbf Y}_{ib}\right)^2
 = \bigl\lVert\widetilde{\mathbf Y}^\top \widetilde{\mathbf X}\bigr\rVert_F^2.
\end{align*}
Applying the same identity to the denominator cancels the common sample-size factor \(n^2\). Replacing sample covariances by population covariances yields the population linear CKA formula used in Section~\ref{sec:cross-cov}:
\[
 \mathrm{CKA}_{\mathrm{pop}} = \frac{\lVert\operatorname{Cov}(Y,X)\rVert_F^2}{\lVert\operatorname{Cov}(X)\rVert_F\,\lVert\operatorname{Cov}(Y)\rVert_F}.
\]
Because the columns of \(W\) are orthonormal, decomposing \(\operatorname{Cov}(Y,X)\) along \(\operatorname{col}(W)\) and its orthogonal complement splits \(\lVert\operatorname{Cov}(Y,X)\rVert_F^2\) into the sum of their squared Frobenius norms. Hence \(B/d_q\) from Eq.~\eqref{eq:cross-cov} provides an exact nonnegative contribution \(\lVert B\rVert_F^2 / d_q^2\) to the population numerator.

\compactparagraph{Conditional expected response distance.}
Set \(D = X - X'\). Conditioned on \(\lVert D\rVert_2 = \ell\), the distribution of \(D\) remains invariant under arbitrary coordinate sign flips and coordinate permutations; hence \(\mathbb E[D_a D_b \mid \lVert D\rVert_2 = \ell] = 0\) for \(a \ne b\) and \(\mathbb E[D_a^2 \mid \lVert D\rVert_2 = \ell] = \ell^2 / d_q\). Expanding \(\lVert BD\rVert_2^2 = D^\top B^\top B D\) and taking conditional expectations retains only the diagonal terms of \(B^\top B\), yielding Eq.~\eqref{eq:expected-distance}.

\compactparagraph{Finite-block expected contribution to \(\mathrm{Rel}\).}
Fix \(B\) and draw a query block independently from the isotropic noise distribution. The centered Gram matrix of the shared linear response is
\[
 K_{\mathrm{resp}} = P\mathbf X B^\top B \mathbf X^\top P.
\]
Simultaneously flipping the sign of any coordinate across all rows of \(\mathbf X\), or permuting coordinates across all rows, leaves both \(K_Q\) and the noise distribution invariant. Averaging over these symmetries annihilates the off-diagonal entries of \(B^\top B\) and replaces every diagonal entry by \(\alpha = \lVert B\rVert_F^2 / d_q\). Using \(\langle E_Q, P\rangle_F = 0\) from Section~\ref{sec:app-c}, we obtain
\begin{equation}\label{eq:app-b1}
\begin{aligned}
 \mathbb E[K_{\mathrm{resp}} \mid K_Q] &= \alpha K_Q,\\
 \mathbb E\!\left[\langle E_Q, K_{\mathrm{resp}}\rangle_F \,\middle|\, K_Q\right] &= \alpha\lVert E_Q\rVert_F^2.
\end{aligned}
\end{equation}
Equation~\eqref{eq:app-b1} quantifies the expected finite-block contribution of the shared linear response to the \(\mathrm{Rel}\) numerator. For any realized block, writing \(\Delta = K_H - \alpha K_Q\) gives
\[
 \langle E_Q, E_H\rangle_F = \alpha\lVert E_Q\rVert_F^2 + \langle E_Q, \Delta\rangle_F.
\]
Thus, on any non-degenerate block with \(E_Q \ne 0\), \(\mathrm{Rel}\) is strictly positive whenever \(\langle E_Q, \Delta\rangle_F > -\alpha\lVert E_Q\rVert_F^2\), a condition that simultaneously accounts for finite-sample fluctuations and all other variations present in \(K_H\).

\section{Random-permutation decomposition of linear CKA and property verifications}
\label{sec:app-c}

\compactparagraph{Random-permutation expectation and orthogonal decomposition.}
Let \(\Pi\) be a uniformly random \(n\times n\) permutation matrix, so permuting noise indices maps \(K_Q\) to \(\Pi K_Q \Pi^\top\). By uniform permutation symmetry, \(\mathbb E_\Pi[\Pi K_Q \Pi^\top]\) has constant diagonal entries and constant off-diagonal entries. Moreover, conjugation by \(\Pi\) preserves the trace \(\operatorname{tr}(K_Q)\), and since \(K_Q\) is centered (zero row sums), the averaged matrix also has zero row sums. The unique matrix satisfying all three properties is
\begin{equation}\label{eq:app-c1}
 \mathbb E_\Pi[\Pi K_Q \Pi^\top] = \frac{\operatorname{tr} K_Q}{n-1}\,P,
\end{equation}
which can be verified directly since \(P = I_n - \mathbf 1\mathbf 1^\top / n\) has zero row sums and \(\operatorname{tr}(P) = n-1\). Substituting Eq.~\eqref{eq:app-c1} into Eq.~\eqref{eq:linear-cka}, noting that permutation preserves \(\lVert K_Q\rVert_F\) and that \(P K_H = K_H\) implies \(\langle P, K_H\rangle_F = \operatorname{tr}(K_H)\), we obtain
\[
 \mathbb E_\Pi[U_{\mathrm{shuffle}}]
 = \frac{\operatorname{tr}(K_Q)\,\operatorname{tr}(K_H)}{(n-1)\lVert K_Q\rVert_F\lVert K_H\rVert_F}
 = \frac{\sqrt{r(K_Q)\,r(K_H)}}{n-1},
\]
which is the \(\mathrm{Rank}\) term. Writing \(K_M = \frac{\operatorname{tr}(K_M)}{n-1} P + E_M\) for \(M \in \{Q, H\}\), we have \(\langle P, E_M\rangle_F = \operatorname{tr}(K_M) - \frac{\operatorname{tr}(K_M)}{n-1}(n-1) = 0\). Expanding \(\langle K_Q, K_H\rangle_F\) therefore eliminates both cross terms, and normalizing by \(\lVert K_Q\rVert_F\lVert K_H\rVert_F\) yields the exact orthogonal decomposition in Eq.~\eqref{eq:rank-rel}.

\compactparagraph{Verification of the four-point example.}
Both row orderings have identical variances along the two coordinate axes, so \(r(K_Q) = r(K_H) = 2\) and \(\mathrm{Rank} = 2/3\). Under the original ordering, \(K_H = K_Q\), giving \(U = 1\) and \(\mathrm{Rel} = 1/3\). After swapping rows 2 and 3 (North and West), the four inner products between the two columns of \(\mathbf Y\) and the two columns of \(\mathbf X\) are \(1, -1, -1, 1\), whose squares sum to \(4\); each side has column Gram matrix \(2I_2\), so the product of Frobenius norms is \(8\). By the coordinate identity in Section~\ref{sec:app-b}, \(U = 4/8 = 1/2\), hence \(\mathrm{Rel} = 1/2 - 2/3 = -1/6\).

\compactparagraph{Verification of the spectral representativeness bound.}
Both ratios in Eq.~\eqref{eq:spectral-rep} are at most \(1\). Projecting \(\Gamma_Y = \operatorname{Cov}(Y)\) onto \(W\) and applying the law of total covariance yields \(W^\top \Gamma_Y W = \Gamma_Z + \operatorname{Cov}(W^\top b_O)\). Since \(\operatorname{Cov}(W^\top b_O)\) is positive semidefinite, neither projection onto \(W\) nor conditional centering can increase the trace or Frobenius norm, so \(f_{\mathrm{tr}} = \operatorname{tr}(\Gamma_Z)/\operatorname{tr}(\Gamma_Y) \in [\eta, 1]\) and \(f_{\mathrm{F}} = \lVert\Gamma_Z\rVert_F / \lVert\Gamma_Y\rVert_F \in [\eta, 1]\). Substituting into Eq.~\eqref{eq:eff-rank} gives \(r(\Gamma_Y)/r(\Gamma_Z) = (f_{\mathrm{F}} / f_{\mathrm{tr}})^2\), from which \(\eta^2 \le r(\Gamma_Y)/r(\Gamma_Z) \le \eta^{-2}\) follows immediately.

\clearpage\endgroup

%% file: supplement/experiments.tex
\qhsuppstart
\begingroup
\qhsupplayout
\pdfbookmark[0]{Supplementary Material}{qh-supp:root}

\begin{center}
  \vspace*{0.1in}
  {\Large\bfseries QH Align: Pre-Adaptation Selection of Vision--Language--Action Models\\
  via First-Step Noise--Representation Alignment\par}
  \vspace{0.55em}
  {\large\bfseries Supplementary Material II: Experimental Details and Extended Results\par}
  \vspace{0.45em}
\end{center}

\pdfbookmark[1]{Abstract}{qh-supp:abstract}
\section*{Abstract}

\begingroup
\setlength{\parindent}{0pt}
\setlength{\parskip}{5.5pt}
The main paper scores pretrained vision-language-action (VLA) models using a small set of target demonstrations. Can the shortlist still retain models worth adapting when the observation source, verification budget, or deployment environment changes? QH Align freezes the candidate weights and uses linear centered kernel alignment (CKA) between the native initial action noise and the action-head input representation at the action network's first call. This yields the screening score \(U\). Limited verification selects a shortlisted model using closed-loop scores on a few shared tasks. Selection regret measures its downstream score gap to the best model in the same candidate pool.

The main paper summarizes the Twin task-coverage comparison at a fixed observation count. Are the shortlist and verification outcomes consistent across coverage settings, and does increasing the total number of observations improve selection? In Twin, broader task coverage changes some full-ranking positions while leaving the shortlist and verified regret stable. More observations improve selection slightly in Dojo and leave it unchanged in Twin (\qhsuppref{S1.1}).

The main paper aggregates results by real-robot setting. At the level of individual tasks, which method selects better models from the same observations, mixed-observation or per-frame scoring? By strict success, mixed-observation scoring improves the top pick for ARX X5, Piper, and dual-arm UR5e, ties for Piper X, and increases regret for dual-arm Franka.

The aggregate rankings in the main paper summarize overall performance. When two models trade places across tasks, can task-wise scoring correctly order both models on both tasks? Neither method does so for any tested reversal. Direct verification remains necessary for task-wise selection (\qhsuppref{S1.2}).

The main paper uses rank-biased overlap (RBO) to measure agreement at the top of a ranking. Across the same candidate subsets, does it track the cost of excluding strong candidates more closely than full-ranking correlation and other metrics? RBO has the strongest association with exclusion loss, with a weaker relationship in Dojo. We therefore use RBO for agreement at the top and regret for the actual cost of selection (\qhsuppref{S1.3}).

The main paper scores models using target demonstrations. When demonstrations for the target task group are unavailable, are observations from other groups more useful than their historical scores? In Dojo, observations from other groups lead to better selections.

The main paper uses independently sampled panels to reduce sampling effects. Does distributing the same number of observations over more independent demonstrations change the shortlist? In Twin, QH Align retains the same models when the source task group changes or observations come from more trajectories (\qhsuppref{S2.1}).

Table~3 of the main paper compares methods at given shortlist sizes and verification task counts. At a fixed total number of verification scores, should the budget cover more candidates or more tasks? A narrow shortlist risks omitting strong candidates, while a wider one leaves fewer verification tasks per candidate. The intermediate allocation yields the lowest regret in Dojo.

The main paper compares final regret under the same budget. At a given regret level, which screening method needs less verification? In the budget sweep, QH Align needs fewer model-task scores than random screening (\qhsuppref{S2.2}).

The main paper measures the selected model's overall performance. If historical results are missing for one task category, can the shortlist retain its strongest model? A moderately larger shortlist retains more specialists. With memory-task scores held out, QH Align retains the strongest Dojo candidate for memory tasks, which the shortlist based on other categories' scores omits (\qhsuppref{S2.3}).

\newpage
The main paper reports aggregate cross-environment screening results. For individual simulation transfer directions, where are the target winners most often missed? Source leaderboards miss winners in both directions between Twin and Coliseum. Target observations retain the best shared candidate in every tested direction (\qhsuppref{S3}).

Table~5 reports the gains from filling shortlist slots when external scores are missing. How stable are those gains across different masks, and where does the remaining regret arise? After reserving a slot for the highest-ranked candidate with a score, filling from target observations yields less variation in final regret than random filling. Withholding the external top pick's score or one family's scores still reduces exclusions and regret when slots are filled from target observations. Most of the remaining loss comes from selecting the wrong shortlisted model (\qhsuppref{S4}).

The main paper compares filling strategies based on the external leaderboard and target scores. Does the value of reserving a slot for the source top pick vary across candidate pools? In the full Dojo pool, filling improves on the external leaderboard, and target scores alone yield lower regret. In the smaller initialization-matched pool, retaining the source top pick and filling the second slot, using target scores alone, and fusing the two rankings all yield the same two candidates. The value of retaining the source top pick depends on its target performance (\qhsuppref{S4.1}).

Figure~5 shows that action alignment distinguishes FR3 experts with identical perceptual scores. Which tasks account for the real-robot differences, and can a lower-alignment recipe tie for best? Action alignment puts the higher-success experts first within this group, with differences concentrated in fruit placement. A DROID expert with lower alignment also ties for best (\qhsuppref{S5}).

Figure~6 shows the benefits of reading the first call in Dojo and Twin. Along the full sampling trajectory, can a later readout improve the ranking or top pick on other benchmarks? The first call gives better selections than the last call in Dojo and Twin. Some middle and later calls improve the full ranking in Casa365, and top-pick performance in Coliseum changes little across calls (\qhsuppref{S6.1}).

Figure~6 compares the action-head input with other readouts. Where does its advantage hold when compared with internal layers and explicit action predictions on each benchmark? The action-head input ranks candidates more accurately in the extended pools and picks a stronger model in Dojo than the action prediction does. Other readouts improve the top pick in some Coliseum sub-rankings (\qhsuppref{S6.2}).

Figure~6 compares linear CKA and local-neighbor metrics. Can two metrics with the same full-ranking correlation select different top models? In randomized Twin, linear CKA selects the strongest model, while the nearest-neighbor overlap top pick has higher regret. Local metrics can retain stronger candidates in some Coliseum sub-rankings (\qhsuppref{S6.3}). These comparisons motivate the first call, action-head input, and linear CKA as a common default.

The main paper pairs each initial noise sample with the hidden representation it produced. Does model selection change when the inputs and representations stay fixed and only the pairing is shuffled? Shuffling reduces agreement at the top and increases direct-selection regret overall.

The main paper notes that high alignment can arise from noise retention. After equalizing the noise contribution to variation in the representation, does correct pairing still improve the top pick? The gain is concentrated in Casa365 (\qhsuppref{S7.1}).

The main paper uses valid action coordinates to construct noise features. When the GR00T base and specialized checkpoints receive identical inputs, what changes in the noise response accompany higher alignment? The specialized checkpoint's velocity response on scored coordinates is closer to the expected response. Its hidden representation is less sensitive to noise outside those coordinates, and alignment increases (\qhsuppref{S7.2}).

Figure~5 compares adapted FR3 experts. Including the screening overhead, can screening before adaptation save compute while retaining strong recipes? A retrospective calculation from completed FR3 jobs shows that adapting only shortlisted candidates substantially reduces GPU time and retains one of the two recipes tied for best on the robot (\qhsuppref{S8}).

We provide the task atlas (\qhsuppref{S9}), scoring implementation (\qhsuppref{S10}), evaluation protocols (\qhsuppref{S11}), and per-candidate scores for simulation (\qhsuppref{S12}) and real robots (\qhsuppref{S13}).
\endgroup

\clearpage
{\small\qhsuppcontents}

\qhsupppart{Supplementary Experiments}

\qhsuppsection{S1}{Model Rankings Across Environments}

Section~4.2 of the main paper reports aggregate rankings in simulation and on real robots and summarizes screening under limited task coverage. We extend those results with comparisons at larger observation counts, mixed-observation scoring within individual real-robot tasks, and evidence for the use of RBO to assess agreement at the top.

\qhsuppsettings

The observation coverage and scale comparisons reuse frozen simulation checkpoints and held-out verification scores. The real-robot diagnostic uses each task's own observations and public downstream labels. The ranking-metric diagnostic reuses frozen scores for archived candidates and computes all metrics on the same candidate subsets. Inputs and numerical settings are specified for each comparison below.

\qhsuppsub{S1.1}{Coverage of the Target Task Set}

Section~4.2 of the main paper summarizes the task-coverage test at a fixed observation budget. We report the full comparison and replay archived runs at different observation counts to ask whether more observations improve the shortlist or the verified selection.

\qhsuppsettings

The RoboTwin 2.0 (Twin) task-coverage comparison~\qhsuppcite{robotwin} uses \qhsuppPiHalf, X-VLA, GigaBrain-0.7, and ABot-M0. Panels B0 and B1 each contain 16 demonstration observations under standard conditions and use the same nested task sets. Coverage levels A, B, C, and D contain 1, 2, 4, and 8 source tasks, respectively, with 16, 8, 4, and 2 observations per task. The nested order is lift the pot, move the medicine bottle onto the pad, open the laptop, stack the blocks, rotate the QR code, place the can in the basket, flip the switch, and scan the object. Frame allocation uses seed 20261117. For each candidate, all coverage levels and panels share 16 native noise samples, with seeds 613020 through 613035. Scores are averaged over cyclic blocks within each panel, then candidates are ranked independently by panel. Both target conditions use the same 50 tasks and 1,225 unordered two-task verification splits. Direct selection takes the top-ranked candidate. Verification retains two candidates, compares them on two shared tasks, and evaluates the selection on the remaining tasks. The randomized evaluation also uses observations from standard conditions.

The first comparison of observation counts reuses an early Dojo multi-grid replay with 20 candidates and 42 tasks. The smaller setting uses one grid per panel for B0 and B1, and the larger setting uses three. A grid pairs 16 observations with 16 native noise samples, giving 512 and 1,536 observation-noise queries per model, respectively. Both settings share 861 unordered two-task splits. Each fold retains two candidates, verifies on two tasks, and compares strict success on the remaining 40 tasks. The replay uses its archived candidate and task scope.

An archived subgrid comparison additionally holds block length and noise count fixed. The smaller and larger settings retain 8 and 16 observations per grid, respectively, with 16 native noise samples and eight-row mixed blocks in both. Each setting uses 256 paired draws. Dojo uses 22 candidates, 34 tasks, and 561 verification splits, with equal weighting of four task groups at test time. Twin uses the four candidates trained under the shared protocol listed above and 1,225 splits, with separate evaluation under standard and randomized conditions. Both settings retain two candidates and verify on two tasks. The comparison reuses saved forward passes.

\qhsuppresults

\qhsuppdata{S1}
\qhsuppdata{S1g}
\qhsuppdata{S1sub}

\qhsuppconclusion{For these Twin candidates, distributing a fixed number of observations across more tasks changes part of the full ranking while leaving the shortlist, top pick, and verified regret stable. A larger observation set produces a small gain in the archived Dojo replay. With block length held constant, Dojo excludes fewer strong candidates, and Twin's selections are unchanged. These results support forming an initial shortlist with limited observations. Additional collection is most valuable where it changes which strong candidates reach verification.}

\qhsuppsub{S1.2}{Task-wise Selection on Public Real-Robot Records}

Section~4.2 of the main paper summarizes real-robot performance by setting. We compare fixed- and mixed-observation alignment for direct selection within individual tasks and test whether the two scores detect reversals in model order across tasks.

\qhsuppsettings

RoboDojo's ARX X5, Piper, and Piper X each use six tasks and four registered candidates, with public progress and strict success as separate downstream references. RoboMIND's dual-arm UR5e and dual-arm Franka each use six tasks and the candidates \qhsuppPiZero, \qhsuppPiHalf, and XR-1 Stage~2, with strict success as the reference. Dual-arm Franka comes from Table~2 of the RoboMIND release and serves as an auxiliary diagnostic~\qhsuppcite{robodojo,robomind}. Frozen weights and tasks are listed in \qhsupptref{S34} and \qhsupptref{S33}.

Each task supplies its own observations. We score both panels on the same task inputs and average their scores equally. The fixed-observation score \(C\) pairs one fixed frame in a block with different noise samples, then averages the alignment scores across observations. The mixed-observation score \(U\) uses different observations of that task across rows within a block and retains the cyclic pairing. Each method directly selects its highest-ranked model for the task. Regret is averaged equally over tasks. A reversal occurs when the public scores give two candidates opposite strict orders on two tasks. A hit requires predicting the correct order on both tasks.

\qhsuppresults

\qhsuppdata{S2}
\qhsuppdata{S2rev}

\qhsuppconclusion{Mixed observations reduce strict-success selection losses for ARX X5, Piper, and dual-arm UR5e and tie on Piper X. They improve selection for all three RoboDojo platforms under the public progress endpoint. On dual-arm Franka, mixed observations are more likely to select a candidate with lower success. The reversal diagnostic for both RoboMIND platforms shows limited ability to detect changes in the relative performance of models across tasks. Mixed observations can improve individual top picks, while the gains from setting-level screening do not necessarily extend to every real-robot task.}

\qhsuppsub{S1.3}{Ranking Metrics and Shortlist Loss}

The main paper uses Spearman correlation, RBO, and selection regret. We compare full-ranking and top-weighted metrics on the same candidate subsets to test which metric best reflects the cost of omitting strong candidates.

\qhsuppsettings

The archived Dojo, standard Twin, and Casa365 pools in \qhsupptref{S32} contain 20, 16, and 12 candidates, respectively. We rank candidates by \(U\), averaging mixed-observation scores from B0 and B1 equally at the shared first-call action-head readout. We enumerate all subsets of size 10, 8, and 6, giving 184,756, 12,870, and 924 subpools, respectively. We retain the top two in each subpool. Exclusion loss is the best public score in the subpool minus the best public score in the shortlist. Dojo uses public progress, Twin uses standard-condition success, and Casa365 uses its total score. We measure how well each ranking metric tracks selection by its Spearman correlation with negative exclusion loss across subpools. The downstream scores used to compute the metrics also define the losses.

Full-ranking Spearman correlation measures agreement in rank positions. Longest common subsequence (LCS) coverage is the length of the longest common subsequence divided by the candidate count. For each candidate, mean maximum rank violation (MMRV)~\qhsuppcite{simpler} takes the largest absolute downstream score gap among pairs whose predicted and ground-truth strict preferences disagree. It assigns zero when there is no violation and averages over candidates. The table uses \(-\mathrm{MMRV}\) to put all metrics in the same direction. RBO weights overlap at earlier depths more heavily and uses persistence \(p=0.5\), as defined in \qhsuppref{S11}.

\qhsuppresults

\qhsuppdata{S3}

\qhsuppconclusion{The front of the ranking determines the shortlist. Swapping lower-ranked candidates can change full-ranking correlation while leaving the candidates available for verification unchanged. Subsequent verification cannot recover excluded candidates. RBO gives more weight to early overlap and has a stronger association with lower exclusion loss than the other metrics on each benchmark in the table, although that association is weaker in Dojo. The main paper therefore uses RBO to check whether strong candidates appear near the top, Spearman correlation to describe full-ranking agreement, and exclusion loss and final regret to measure decision costs directly. The subpools reuse the same models and scores, so the correlations characterize these candidates.}

\qhsupppart{Extended Results for the Main Experiments}

\qhsuppsection{S2}{Verification Design and Shortlist Robustness}

Section~4.3 of the main paper compares screening methods under a shared task budget. We test whether QH Align's shortlist advantage persists when the observation source or allocation of verification costs changes. The comparisons cover task-group holdouts, fixed-cost allocation, and retention of specialists.

\qhsuppsettings

Selection regret, exclusion loss, and verification loss on shared tasks follow \qhsuppref{S11}. The comparisons reuse recorded closed-loop scores and compare screening methods on identical target test splits. Any changes in the candidate or task scope are specified in the corresponding subsection.

\qhsuppsub{S2.1}{Coverage of Observation and Verification Tasks}

Section~4.3 does not separately test the effects of the source task group and the distribution of a fixed number of observations across demonstrations. We hold target verification tasks fixed and compare held-out observation groups and trajectory sampling schemes.

\qhsuppsettings

Dojo uses 22 candidates with strict-success records. Twin uses \qhsuppPiHalf, X-VLA, GigaBrain-0.7, and ABot-M0 from the shared training protocol. Each source task uses two panels with 16 observations each. Cross-group screening uses observations from one of the three groups outside the target group. The target-group method uses observations of the target group, and the historical baseline uses closed-loop scores from other task groups. For Dojo, we additionally report archived mixed-observation screening across all groups. Each method retains two candidates and verifies on two tasks from the same target group. We first average over source tasks within each group, then weight target groups equally. Both Twin downstream conditions use demonstrations collected under standard conditions.

On the same ten source tasks, the Twin trajectory comparison draws 16 windows per panel either from one or two trajectories or as one window from each of 16 trajectories. The two allocations match relative frame positions and share native noise, candidate weights, and verification folds. We compare 60 pairs of score vectors, using individual panels or the average of both. Sensorimotor alignment uses the same observation windows and the next seven motion samples, with ten nearest neighbors per panel.

\qhsuppresults

\qhsuppdata{S6}
\qhsuppdata{S6traj}

\qhsuppconclusion{In Dojo, observations from other groups retain stronger candidates than those groups' historical scores, and archived mixed observations from all groups yield the lowest regret. In Twin, changing the source group or distributing windows across more trajectories preserves QH Align's shortlist of GigaBrain-0.7 and \qhsuppPiHalf. The sensorimotor baseline's verified selection varies with the trajectory allocation, indicating that the mixed-observation shortlist is more stable to this sampling change in the tested pool.}

\qhsuppsub{S2.2}{Allocation of a Fixed Verification Budget}

Table~3 of the main paper fixes the shortlist size and number of verification tasks. At the same total scoring cost, we test how to divide the budget between candidates and tasks and whether improved shortlist coverage offsets the reduction in verification evidence.

\qhsuppsettings

The replay uses the archived 20-candidate Dojo pool in \qhsupptref{S32}, including its world-action entries. Fixed-observation \(C\) and mixed-observation \(U\) use the same first-call action-head input and weight B0 and B1 equally. The 42 tasks are divided into generalization, fine control, long-horizon, memory, and open-ended tasks, containing 12, 8, 8, 6, and 8 tasks, respectively. We reserve four randomly chosen tasks per category for verification and use a nested prefix of \(v\) tasks. All strategies share the other 22 test tasks. In each category, we select one of the \(K\) shortlisted candidates. The reference is the best score in the full candidate pool on held-out tasks in that category. The category test weights are \(8/22,4/22,4/22,2/22,4/22\).

The budget \(B=5Kv\) counts one score for each shortlisted candidate and verification task in each of the five categories. At \(B=30\), levels A, B, and C use \((K,v)=(2,3),(3,2),(6,1)\), respectively. The fixed-budget comparison uses 8,192 paired splits with seed 20261105. The random-family baseline first draws three distinct families, then uniformly draws one model from each. The budget sweep uses 8,192 additional paired splits with seed 20261107. It uses \(v=0\) for \(K=1\) and \(v=1,\ldots,4\) for \(2\leq K\leq20\), giving 77 configurations per screening rule. Targets A and B require mean final regret of at most 5 and 6 percentage points (pp), respectively. The budget counts model-task scores. Execution and training costs are measured separately.

\qhsuppresults

\qhsuppdata{S7}
\qhsuppdata{S8}

\qhsuppconclusion{At the same score budget, widening the QH Align shortlist reduces the risk of excluding strong candidates, but using too few verification tasks increases the loss from choosing the wrong finalist. Balancing shortlist size against verification tasks per category yields the lowest regret. For both target levels in the archived sweep, QH Align reaches the target with fewer scores than random screening.}

\qhsuppsub{S2.3}{Retaining Task Specialists}

Overall regret in the main paper evaluates the model ultimately selected for deployment. We ask whether an overall ranking also retains candidates that excel in a specific category by measuring category-level gaps and holding out historical labels.

\qhsuppsettings

We use the same Dojo pool of 20 candidates and 42 tasks in five categories and compare shortlist levels A, B, C, and D, with \(K=1,2,3,4\) candidates, respectively. The category gap is the best mean category score in the full pool minus the best in the shortlist, and the maximum category gap is the largest gap across five categories. Task-wise exclusion loss compares the best score in the two pools per task and averages those gaps. The label holdout retains three candidates each time. The historical baseline uses strict-success scores in the other four categories. Fixed- and mixed-observation scoring use their original panels, which may include unlabeled observations from the target category.

\qhsuppresults

\qhsuppdata{S9}
\qhsuppdata{S10}

\qhsuppconclusion{Moderately expanding the QH Align shortlist retains more category specialists. Historical scores from other categories miss DM0.5-MEM, the strongest candidate on memory tasks, while both alignment shortlists retain it. Unlabeled target observations can recover strong candidates obscured by historical scores. Deployment still requires comparing the shortlisted models on the target tasks.}

\qhsuppsection{S3}{Cross-Environment Selection}

Table~4 of the main paper shows representative simulation transfer directions and a physical target. We expand the simulation comparison to all directions and check whether observations retain the best target candidate.

\qhsuppsettings

Each direction uses a recorded set of shared candidates under the following frozen protocol. Bidirectional transfer between Dojo and Twin uses 11 candidates per direction. Dojo and Casa365 share four, and Twin and Casa365 share three. The shared pools for Dojo and the Coliseum instruction, manipulation, and spatial sub-rankings have five, four, and four candidates, respectively, in each direction. Twin shares five with each of these sub-rankings. Casa365 and Coliseum instruction share three in each direction. There are 20 directions in total. The source-leaderboard method ranks models by source downstream scores. The target-observation method computes \(U\) from target demonstrations. Both retain two candidates and use target scores only for evaluation. Exclusion loss is the difference between the best target score in the shared pool and the best target score in the shortlist.

\qhsuppresults

\qhsuppdata{S11b}

\qhsuppconclusion{Target observations retain the best target candidate for verification in every recorded simulation direction. Source-leaderboard omissions are concentrated in bidirectional transfer between Twin and Coliseum. Target observations improve access to strong candidates at verification. The final choice depends on the comparison among finalists.}

\qhsuppsection{S4}{Selection with Incomplete External Scores}

Table~5 of the main paper reports shortlist completion with incomplete external coverage. We detail structured cases of missing scores and results across frozen masks to test whether completing the shortlist recovers candidates the external leaderboard cannot rank.

\qhsuppsettings

Of 22 Dojo candidates, eight have actual external scores. For random masking, six scores are retained from these eight candidates using 16 coverage masks fixed with seed 20261117. We also withhold the external top pick's score or the OpenPI family scores for \qhsuppPiZero{} and \qhsuppPiHalf, leaving seven or six external scores, respectively. Structured cases use 16 random fills fixed with seed 20261118. We fix one fill per mask before the replay. Screening ties follow the registered order. Verification ties receive equal weight.

Direct picks are evaluated on all 34 tasks. Limited verification retains two candidates and verifies them on two tasks in each of 561 splits. The external-only method takes the two highest-ranked covered candidates. Random filling and uncovered-only \(U\) filling retain the same external top pick and fill the second slot by random draw or by highest \(U\) among uncovered candidates, respectively. All-pool filling chooses by \(U\) from every candidate other than the retained top pick. The \(U\)-only method takes its top two. The reported range spans the minimum and maximum final regret over the 16 frozen repeats. The masks and ID numbers of the fill candidates appear in the next table, using the IDs from \qhsupptref{S27}.

\qhsuppdata{S14}

\qhsuppresults

\qhsuppdata{S13}

\qhsuppconclusion{Filling with target \(U\) reduces shortlist exclusion loss in every missing-score setting. Random filling uses the same verification slots but recovers omitted strong candidates less consistently. Verification can still select a weaker finalist, which accounts for the difference between gains in exclusion loss and gains in final regret.}

\qhsuppsub{S4.1}{Combining the Source Top Pick with Target Scores}

The missing-score experiment in the main paper leaves open what to do when a source top pick is available. We compare retaining it and filling from target observations, using target scores alone, and fusing rankings from both domains.

\qhsuppsettings

The 22-candidate Dojo pool has eight recorded external scores and uses the same 561 verification splits. The initialization-matched pool for Coliseum manipulation to Dojo has five candidates with registered IDs 1, 4, 5, 10, and 16. In both pools, each method retains two candidates and verifies on the same two target tasks, with the best held-out score in the corresponding pool as the reference. The fusion baseline ranks candidates by \(U\) separately in each domain and averages the two ranks equally to form the shortlist. The source-top-pick method fills the remaining slot with the highest target \(U\) among the other candidates.

\Needspace{12\baselineskip}
\qhsuppresults

\qhsuppdata{S15}

\qhsuppconclusion{In the full Dojo pool, target observations can considerably reduce exclusions while retaining the external top pick. Target \(U\) alone yields lower final regret. In the smaller initialization-matched pool, target observations, retaining the source top pick, and fusing both rankings yield the same pair. The benefit of retaining the external top pick depends on whether it is also strong in the target environment.}

\qhsuppsection{S5}{Action Pretraining Recipes within the GR00T N1.7 Family}

Figure~5 of the main paper compares action alignment and perceptual scores within one model family. We report task-wise terminal outcomes and deployment conditions, along with video adjudication and error measurements, to test whether action alignment can distinguish recipes with identical perceptual features.

\qhsuppsettings

The five GR00T N1.7 experts are initialized from the general-purpose 3B release (Naive)~\qhsuppcite{grootn17}, DROID~\qhsuppcite{droiddataset}, LIBERO~\qhsuppcite{libero}, SimplerEnv Bridge, and SimplerEnv Fractal~\qhsuppcite{simpler}, respectively. Both training batches use the same early-stopping rule, and the registered deployment steps in that order are 1,920, 1,160, 1,960, 1,960, and 1,920. We run ten trials per expert for each of five tasks, for 250 trials total. The tasks are nesting cups, placing an orange, placing a banana, closing a drawer, and placing a block before closing the drawer. Adjudicators view video from three cameras with model identities masked and inspect denser terminal frames when needed. Strict success requires video confirmation of the terminal conditions, including release and stable support, as well as placing the block before closing the drawer for the compound task. For Naive, 31 trials use translational stiffness 200. The remaining trials use 280. The results reflect the actual deployed recipes.

The representation comparison uses the same two validation panels, each with 16 observations and 16 native float32 noise samples. The full noise tensor is \(40\times132\), and scoring uses ten action channels at the first 15 valid action positions. The readout is the first-call action-head input. Offline position root-mean-square error (RMSE) uses the first 12 action positions in single-request replay across 32 validation demonstrations, with two fixed seeds and 16 anchors per demonstration. We compute trajectory errors, average within each task, and weight the five tasks equally. Execution tracking RMSE aligns issued end-effector targets with measured positions at 50~Hz, retaining source sampling gaps of at most 200~ms. We take the median across trials within each task and average the five task medians equally. Figure~5 subtracts the mean across the five experts from each metric.

\qhsuppresults

\qhsuppdata{S16}
\qhsuppdata{S17}

\qhsuppconclusion{Within the subgroup that shares vision-language features and sensorimotor scores, action alignment distinguishes candidates with different strict terminal success. The task breakdown locates the differences in fruit placement. The offline position and execution tracking errors give different rankings from success. DROID also ties for best terminal success in this pool despite a lower alignment score. These results support using action alignment to screen experts that perceptual features have difficulty distinguishing. The comparison reflects the training and execution settings actually used.}

\qhsuppsection{S6}{Readout and Alignment Ablations}

Figure~6 of the main paper compares the default readout and alignment choices. We expand the comparison to top picks and shortlists for each setting, using matched inputs and candidates to assess the first call, the action-head input, and linear CKA.

\qhsuppsettings

Each ablation changes only the specified readout location or metric. Native queries, candidate models, and downstream scores are shared. We use each benchmark's recorded task endpoints and report nondefault conditions under their own settings.

\qhsuppsub{S6.1}{Which Native Call to Read}

Figure~6 highlights the benefit of the first call. We compare readouts along the solver trajectory for each benchmark and examine paired first-to-last differences for individual tasks.

\qhsuppsettings

For a configuration with \(N\) native calls, positions A, B, C, D, and E correspond to relative depths \(\lambda\in\{0,0.25,0.50,0.75,1\}\). We read call \(\ell=1+\lfloor\lambda(N-1)+0.5\rfloor\), where the floor after adding 0.5 rounds \(\lambda(N-1)\) to the nearest integer and calls are indexed from one. Positions mapping to the same native call reuse the readout. The candidate counts are 22 for Dojo, 11 for Twin, seven for Casa365, seven each for Coliseum instruction, manipulation, and spatial, and eight for Coliseum robustness. The Dojo across-call comparison uses public progress. The task-wise comparison uses the 34 shared Dojo tasks and the 50 standard and 50 randomized tasks in the six-candidate Twin verification pool. At each readout position, the same across-task \(U\) ranking is compared with the downstream ranking for each individual task. Dojo means weight its four task groups equally. Difference intervals use the 25th and 75th percentiles.

\qhsuppresults

\qhsuppdata{S19}
\qhsuppdata{S20}

\qhsuppconclusion{The first-call top pick outperforms the last-call pick in Dojo and Twin, and most task-wise comparisons also favor the first call. Middle or later readouts can improve the full ranking in Casa365. The Coliseum top picks are relatively insensitive to call position. The first call retains useful selection information in the main decision settings, while rankings evolve differently along sampling trajectories across benchmarks.}

\qhsuppsub{S6.2}{Where to Read the Action Network}

The main paper reports the primary comparison for the action-head input. We examine alternative depths inside the action blocks and compare the action-head input with explicit action predictions from the same call.

\qhsuppsettings

The depth comparison uses the archived pools in \qhsupptref{S32}, with 20, 16, and 12 candidates for Dojo, Twin, and Casa365, respectively. In a model with \(D\) action blocks, depths A, B, and C read block \(\lceil rD\rceil\), where the relative depths \(r\) are 0.25, 0.50, and 0.75, respectively, and the ceiling rounds up to the next block index. We also compare the last action block and the action-head input. B0 and B1 yield separate rankings.

The same-call tensor comparison reads four tensors from the same inputs and weights. It ranks the last action block, the action-head input including final modulation, and the native prediction by decreasing alignment to native noise. It ranks the clean-action estimate derived from the model's sampling parameterization by increasing alignment. Dojo uses the 20 candidates for which all four tensors are valid, excluding GO-1 and H-RDT, and reports progress and strict success. The two Twin conditions each use 11 candidates, Casa365 uses seven, and the Coliseum instruction, manipulation, spatial, and robustness sub-rankings use seven, seven, seven, and eight candidates, respectively. Exclusion loss is evaluated on the top two.

\qhsuppresults

\qhsuppdata{S21}
\qhsuppdata{S22}

\qhsuppconclusion{In the archived extended pools, the action-head input has the strongest full-ranking correlations in both panels. Under Dojo strict success, the explicit action prediction picks a substantially weaker model, whereas the action-head input retains the best candidate. Other readouts improve top picks in some Coliseum sub-rankings. The common readout point supports comparison across models, with gains that vary by task endpoint.}

\qhsuppsub{S6.3}{Measuring Query--Response Alignment}

The main paper uses linear CKA. With the readout fixed, we compare full and local alignment to see whether changes in correlation and model selection agree when using a nearest-neighbor metric.

\qhsuppsettings

The cyclic blocks are fixed, as are the initial noise matrix \(Q\) and first-call action-head input matrix \(H\), whose corresponding rows form a query--response pair. Dojo, Twin, Casa365, and the Coliseum instruction, manipulation, spatial, and robustness sub-rankings use 22, 11, seven, seven, seven, seven, and eight candidates, respectively. Each directed nearest-neighbor graph links each row to the \(k=4\) other rows with the highest cosine similarity, breaking exact ties by stable row order. Mutual nearest-neighbor overlap (mNN) divides the number of shared edges by the number of edges in either graph. The code-based centered kernel nearest-neighbor alignment (CKNNA) uses the intersection mask in the cross term and the corresponding within-space masks in the self terms. It adds \(10^{-6}\) to the normalization denominator. The paper-form CKNNA uses the archived local covariance formulation~\qhsuppcite{platonic}. Linear CKA~\qhsuppcite{cka} uses the complete centered Gram matrices. Exclusion loss is evaluated on the top two.

\qhsuppresults

\qhsuppdata{S23}

\qhsuppconclusion{In randomized Twin, metrics with similar full-ranking correlations can produce substantially different top picks, with linear CKA selecting a model closer to the target optimum. Local-neighbor metrics retain better candidates in some Coliseum sub-rankings. Linear CKA yields reliable top picks in the main Dojo and Twin comparisons and supplies a common computation across settings.}

\qhsuppsection{S7}{Query Pairing and Checkpoint Specialization}

The main paper pairs initial action noise with the hidden state it produced. We test the effect of that pairing under a controlled intervention and examine how specialization changes the response to valid action coordinates.

\qhsuppsettings

Both comparisons freeze observations and checkpoints and manipulate noise or noise--response labels at the same native first call. The first measures screening outcomes. The second measures selectivity to valid action coordinates within one model family.

\qhsuppsub{S7.1}{Pairing Each Hidden State with Its Generating Noise}

The main paper defines the correct noise--hidden-state pairing. We compare true and shuffled pairings to see what happens to model selection when the marginal inputs and hidden features are held fixed and only their correspondence changes.

\qhsuppsettings

For each checkpoint, we use the same first-call hidden features and observation groupings. True pairing preserves the correspondence established by generation. The shuffled condition applies the same permutation of the 16 noise labels to all observations within each of 128 independent draws. We average each candidate's scores over draws before ranking. In the equalized condition, we rescale noise-induced changes in \(H\) shared across observations to 50\% of centered variance. We then normalize the rows and repeat the comparison.

Nine downstream endpoints share seven sets of checkpoint scores. Dojo public progress and strict success, with equal weighting across four groups, share one score set. Standard and randomized Twin also share one. Casa365 uses the total score across 50 tasks, and Coliseum uses its four endpoints for instruction, manipulation, spatial, and robustness. We first average paired differences within each benchmark, then weight the four benchmarks equally. RBO uses persistence \(p=0.5\). The reduction in top-pick regret is shuffled minus true regret. The RBO gain is true minus shuffled RBO.

\qhsuppresults

\qhsuppdata{S24}

\qhsuppconclusion{Keeping the true correspondence for the same queries and hidden states brings the top of the ranking closer to the downstream ranking and reduces direct-selection loss overall. Twin shows a substantial change in top-ranked overlap, but the two top picks are separated by a small performance gap. After equalizing noise-related variance, the direct-selection gain is concentrated in Casa365. The correspondence itself carries screening information, whose benefit depends on the representation and the performance gaps between candidates.}

\qhsuppsub{S7.2}{GR00T N1.7 Specialization on RoboDojo}

The main paper constructs noise features from valid native action coordinates. We swap noise on scored coordinates and their complement within the same GR00T family to test whether higher alignment accompanies greater selectivity to those coordinates.

\qhsuppsettings

We use the simulated ARX X5 embodiment with ID 10 and compare the 3B base weights~\qhsuppcite{grootn17} with the official RoboDojo seed-0 checkpoint specialized for 60,000 steps~\qhsuppcite{robodojo}. Images, states, instructions, and noise are identical. Each of two panels contains 16 observations. We pair two sets of 16 native Gaussian noise samples and swap either only the 14 scored channels at the first four action positions or only their complement. Let \(\Delta Q\) and \(\Delta Y\) denote the change in scored-coordinate noise and in the corresponding native velocity output. The native straight-line flow-matching target~\qhsuppcite{flowmatch} is \(a-q\), with clean action \(a\) and noise \(q\), giving a reference slope of \(-1\). The response slope is \(\sum\langle\Delta Y,\Delta Q\rangle/\sum\|\Delta Q\|^2\), and the relative squared deviation is \(\sum\|\Delta Y+\Delta Q\|^2/\sum\|\Delta Q\|^2\). The sums cover the paired swaps in both panels. For a complement-only swap, we normalize the hidden response by taking half the mean squared norm of the hidden change and dividing it by the trace of the hidden covariance for the 32 noise samples at the same observation. Numerators and denominators are aggregated before division. We compute \(U\) on the original samples before intervention.

\qhsuppresults

\qhsuppdata{S25}

\qhsuppconclusion{After specialization, the velocity response to valid action noise approaches the native reference response. Noise on the complement changes the hidden states at scored positions only minimally. Alignment rises along with this selectivity. This matched-input comparison supports reading hidden features at valid action coordinates on the native first call.}

\qhsuppsection{S8}{Demonstration and Compute Costs on the Lab FR3}

Figure~5 compares adapted GR00T experts. We use the completed lab jobs to estimate how much training compute pre-adaptation screening could save by adapting only shortlisted initializations.

\qhsuppsettings

For the five initializations in \qhsuppref{S5}, we compute \(U\) before the first FR3 training update and retain the top two. Training and screening observations reuse the collected demonstrations, with normalization statistics fitted on the training split alone. Training demonstrations are recorded at 30~Hz. Screening uses one observation from each of four to eight held-out trajectories per task. Each observation contains three synchronized views, robot state, and instruction. Video duration counts recorded frames and excludes setup and reset. Shared demonstrations and video are counted once.

Each of a frozen model's two panels contains 16 observations and 16 noise samples, for 512 pairs in total. Screening uses no gradient updates. GPU timing includes model loading, solver checks, and diagnostics, with one GPU allocated for screening. Each adaptation job uses eight 40~GB A100s and optimizes 1.30 billion parameters with a batch size of 1,920. Terminal success follows \qhsuppref{S5}, with 50 trials per expert and the same adjudication rule. GPU-hours sum each job's duration multiplied by its allocated GPU count. The retrospective calculation uses the actual cost of the corresponding training jobs for both alternatives. CPU preparation includes one retry.

\qhsuppresults

\qhsuppdata{S26}
\qhsuppdata{S26r}
\qhsuppdata{S26t}

\qhsuppconclusion{Screening before adaptation substantially reduces training compute for these FR3 recipes. Shortlisted LIBERO and Naive achieve high terminal success in the physical trials. Excluded DROID also ties for best, so the retrospective result shows that fewer adaptation jobs can retain strong recipes. Screening still requires verification on the robot.}

\qhsupppart{Reproduction Protocols and Records}

\qhsuppsection{S9}{Real-Robot Task Atlas}

Figures~4 and~5 of the main paper summarize real-robot results. We show representative frames of the robots, workspaces, and object conditions used for the public rankings and the lab FR3 comparisons.

\qhsuppsettings

Each illustrated task uses one frame. The atlas covers 39 tasks or conditions from smaller task sets and four tasks from each of four DROID difficulty tiers, for 55 in total. The 18 RoboDojo tasks use the head camera, and the six tasks on each of the two RoboMIND platforms use overhead views~\qhsuppcite{robodojo,robomind}. The lab FR3 uses a third-person camera. PhAIL and DROID use external views from public replays~\qhsuppcite{phail,droid}. DROID task difficulty tiers use expected score cutoffs of \(60\%\), \(40\%\), and \(20\%\)~\qhsuppcite{phailabout}. The public task registry is in \qhsupptref{S33}, and the 64 DROID task IDs are in \qhsupptref{S35}.

\qhsupprecord

\input{supplement/task_atlas.tex}

\qhsuppconclusion{The atlas identifies the embodiment and workspace associated with each observation. Dual-arm Franka serves the auxiliary task-wise diagnostic. The everyday, specialized, and lab FR3 tasks correspond to separate single-arm deployment records.}

\qhsuppsection{S10}{First-Call Alignment}

Section~3 of the main paper defines first-call noise--representation alignment. We specify the native model interfaces, registered readouts, and numerical procedures for reproducing queries, blocks, and aggregate scores.

\qhsuppsettings

Weights stay frozen during scoring. We use each model's native observation format, noise distribution, and solver clock, with model and interface registered for each setting. The pairing and specialization comparisons in \qhsuppref{S7} use the same definitions.

\qhsuppsub{S10.1}{Native Queries and Readouts}

The main paper describes the first-call action-head input. We list the full native noise tensors, readout modules, valid action coordinates, and native evaluation counts for different generators.

\qhsuppsettings

A query pairs demonstration observation \(o_i\) with initial action noise \(q_j\), where \(i\) indexes observations and \(j\) indexes noise samples. Observations provide camera images, instructions, and robot state in the model's native format. Some interfaces also use observation history or state normalization fitted on calibration trajectories. Target action labels and downstream scores play no role in scoring. The network receives full noise in the registered shape, with the registered channel mask and precision. Non-action tokens follow the original forward pass. The OpenPI native solver~\qhsuppcite{openpi} proceeds from the noise endpoint \(t=1\) to \(t=0\), where \(t\) is solver time. GR00T~\qhsuppcite{grootn17} uses increasing solver time. Evo-1 samples uniformly from \([-1,1]\) before masking.

At the first action-network call, before the solver's first update, we extract the hidden tensor at each action position from the input of the native output projection, keeping pre-projection normalization and time modulation. If the native interface pools the entire sequence, we use the per-position tensor before pooling. The main simulation configuration scores the first four valid action positions. A row of \(Q\) concatenates the valid noise channels at those positions, and the corresponding row of \(H\) concatenates the full hidden vectors. Rows in both matrices refer to the same queries, and feature widths may differ. Some interfaces complete sampling before returning the readout. A full RDT~\qhsuppcite{rdt} or H-RDT run uses five native action-network evaluations, and some JAX configurations use ten. For new capture hooks, we compare native outputs before and after installation using the same actual observations and noise.

\qhsuppdata{S27}

\qhsuppconclusion{The native tensor registry permits comparison of frozen candidates with different architectures at a shared semantic readout point. The valid positions determine which coordinates enter the alignment matrices. Each generator still receives its full native input.}

\qhsuppsub{S10.2}{Cyclic Blocks and Panel Aggregation}

The main paper defines cyclic grouping and panel averaging. We specify indexing, reordering, and degenerate-block handling to reproduce scores from the full query grid.

\qhsuppsettings

Each panel contains \(n=16\) observations and \(n=16\) native noise samples. The full grid has \(n^2=256\) observation--noise queries. Observation, noise, and block indices run from 0 to \(n-1\). Row \(i\) of block \(b\) uses \((o_i,q_{(i+b)\bmod n})\), where \(\bmod n\) gives the remainder modulo \(n\). Each query \((o_i,q_j)\) belongs only to block \(b=(j-i)\bmod n\). Observation and noise orders are fixed before grouping. Shifting the other index only permutes block IDs and row order.

Within each block we normalize the rows of \(X\in\{Q,H\}\) to unit length to obtain \(\overline X\), then center its cosine Gram matrix for linear CKA~\qhsuppcite{cka}. The centering matrix is \(C_n=I_n-\mathbf{1}\mathbf{1}^{\top}/n\), where \(I_n\) is the \(n\times n\) identity and \(\mathbf{1}\) is a column vector of ones.
\begin{equation}
K_X=C_n\overline X\overline X^{\top}C_n,
\qquad a_{p,b}=\frac{\langle K_Q,K_H\rangle_F}
{\|K_Q\|_F\,\|K_H\|_F}.
\label{qh-supp:eq:cka}
\end{equation}
Here, \(a_{p,b}\) is the alignment score for panel \(p\) and block \(b\). The operators \(\langle\cdot,\cdot\rangle_F\) and \(\|\cdot\|_F\) denote the Frobenius inner product and norm, respectively. We capture features at native precision and use float64 for Gram matrices and CKA. We flag rows with nonfinite values or zero norm. A block is degenerate if the centered Gram norm is at most \(64\epsilon_{64}\) times the uncentered norm. We first floor the uncentered norm at the smallest positive normal float64 value, with float64 machine epsilon \(\epsilon_{64}=2^{-52}\).

For candidate \(m\) and target setting \(d\), B0 and B1 use different observation draws and native noise banks. We weight the 16 blocks in each panel equally and then average the two panels equally. If a panel has multiple registered grids, we first average their scores within that panel. The standard pair of panels uses 512 queries.
\begin{equation}
U_d(m)=\frac{1}{2}\sum_{p=1}^{2}\frac{1}{16}
          \sum_{b=0}^{15}a_{p,b}.
\label{qh-supp:eq:avg}
\end{equation}
We record the benchmark, task, trajectory, and frame IDs of the observations and rank candidates by decreasing \(U_d(m)\) in the target setting.

\qhsuppconclusion{Cyclic grouping uses each observation and each noise sample exactly once in a block and preserves the true query--response correspondence. Panel averaging repeats the measurement for the same candidate with independently sampled observations and noise.}

\qhsuppsection{S11}{Candidates, Evaluation Protocols, and Metrics}

Section~4.1 of the main paper summarizes candidates, downstream endpoints, and selection metrics. We specify prescreening eligibility, computation and tie handling, and the sensorimotor baseline protocol.

\qhsuppsettings

We match candidates to public leaderboards and author-reported results under the same evaluation protocol. Each record corresponds to a version, initial weights, deployment recipe, and native observation and action interface. Pre-adaptation is defined with respect to the exact target task set. Training for an embodiment or a broader task collection can supply initial weights, and we freeze the registered candidate before adaptation evaluation. The main simulation pools contain 22 Dojo, 11 Twin, seven Casa365, seven each for Coliseum instruction, manipulation, and spatial, and eight for Coliseum robustness. See \qhsuppref{S12} for score matching and candidate-level results.

The main Dojo~\qhsuppcite{robodojo} and RoboColiseum~\qhsuppcite{robocoliseum} rankings use public progress. Twin~\qhsuppcite{robotwin} uses success rates for 50 tasks each under standard and randomized conditions. The RoboCasa365 (Casa365) total~\qhsuppcite{robocasa365} covers 50 tasks, comprising 18 seen atomic, 16 seen compositional, and 16 unseen compositional tasks. Each table uses its stated endpoint. The simulation macro-average first averages settings within each benchmark and then weights the four benchmarks equally.

For full-ranking Spearman correlation, we compute Pearson correlation of the two rank vectors with ties assigned average ranks. Correlation is undefined for constant rank vectors. For RBO, tied orderings are equiprobable~\qhsuppcite{rbo,rboties}. Let \(a_i\) be the number of entries strictly ahead of candidate \(i\), and \(t_i\) the number of entries tied with it, including itself. Its probability of appearing in the top \(d\) is \(w_i(d)=\operatorname{clip}((d-a_i)/t_i,0,1)\), where clipping bounds the value to \([0,1]\). Superscripts identify the two rankings. Let \(M\) be the common candidate count, \(d=1,\ldots,M\) the rank depth, and \(p=0.5\) the persistence. The overlap at depth \(d\) is \(A_d\). Residual weight for a finite ranking is assigned to the final overlap \(A_M\).
\begin{equation}
 A_d=\frac{1}{d}\sum_i w_i^{(1)}(d)w_i^{(2)}(d),\qquad
 \mathrm{RBO}_{\mathrm{EXT}}=(1-p)\sum_{d=1}^{M}p^{d-1}A_d+p^M A_M .
\label{qh-supp:eq:rbo}
\end{equation}

From the full candidate pool \(\mathcal M\), screening produces the top-\(L\) shortlist \(\mathcal S_L\). Verification on \(T\) shared tasks selects \(\hat m\in\mathcal S_L\). Let \(s_{\mathrm{test}}(m)\) be candidate \(m\)'s downstream score on the shared held-out tasks. With \(L=1,T=0\), we select the top-ranked model directly. Regret \(R(L,T)\) is the score gap between the full-pool optimum and the selected model. Accounting within each split gives exclusion loss \(E\) and verification loss \(V\). Averaging over common splits with the same tie rule preserves the decomposition. All losses are in pp.
\begin{align}
 E&=\max_{m\in\mathcal M}s_{\mathrm{test}}(m)-\max_{m\in\mathcal S_L}s_{\mathrm{test}}(m),\notag\\
 V&=\max_{m\in\mathcal S_L}s_{\mathrm{test}}(m)-s_{\mathrm{test}}(\hat m),\notag\\
 R(L,T)&=\max_{m\in\mathcal M}s_{\mathrm{test}}(m)-s_{\mathrm{test}}(\hat m)=E+V .
\label{qh-supp:eq:regret}
\end{align}

The sensorimotor baseline \qhsuppSensorimotor{} compares the geometry of native perceptual features with that of future end-effector motion and gripper state~\qhsuppcite{sensorimotor}. It compares position, rotation, and gripper differences by dynamic time warping~\qhsuppcite{dtw}, then applies normalized centered kernel nearest-neighbor alignment. Reference motion uses seven future samples, and the directed graph uses \(k=10\) neighbors per row. The main reference pools use 48 windows per panel for Dojo, 64 for Twin, and 16 each for Casa365 and Coliseum. Under Coliseum robustness, \(U\) uses perturbed reset observations and \qhsuppSensorimotor{} uses demonstrations with reference motion.

\qhsuppsub{S11.1}{Simulation Candidate Eligibility and Reproduction}

The main paper lists the final candidate pools. We specify how task-level labels and the first-call readout determine eligibility, including reproduction of task settings and a controllable-noise check.

\qhsuppsettings

We first require a VLA architecture and a matching evaluation configuration, then check task-level scores and the registered frozen version. The tested OpenWAM-\(\alpha\) checkpoint~\qhsuppcite{openwam} uses independent noise in its video branch. This model appears in the archived comparison with an early extended pool. Depending on benchmark support and local resources, we reproduce task settings with closed-loop execution, offline open-loop replay, or both. Reproduced and reference values are put on the same \([0,1]\) scale, and settings pass when their absolute difference is below 0.05. The first call must receive controllable action noise and expose the input to the final action expert's output projection before the first native update. We hold the observation and solver time fixed while changing only the noise. On the audited inference path, ACoT-VLA~\qhsuppcite{acot} runs a coarse-action reasoner on the first call, with its final action expert starting on call 11, so it is excluded from the common first-call comparison.

Dojo has 22 candidates over 34 shared strict-success tasks. Seven of the 11 candidates in the main Twin pool have complete per-task scores on all 50 tasks in both standard and randomized conditions. Shared Twin verification in Table~3 uses \qhsuppPiHalf, X-VLA, \qhsuppPiZero, RDT, LingBot-VLA-v2, and ABot-M0. The task-coverage experiment uses the four candidates trained under the same protocol (\qhsuppref{S1.1}). The seven Casa365 candidates provide overall and subgroup scores. Three submissions in each Coliseum sub-ranking provide task-level records.

\qhsuppconclusion{Benchmark-level ranking and task-wise verification require public evidence at different granularities. Reproducing a task-wise comparison requires both shared task labels and a matching readout.}

\qhsuppsection{S12}{Simulation Rankings and Target Task Coverage}

Figure~3 and Table~1 of the main paper summarize benchmark rankings. We supply the scores and cross-leaderboard base-model matches needed to reproduce the rankings and coverage comparisons.

\qhsuppsettings

Each table follows the public target endpoint and uses frozen candidates, with candidate IDs linking to the native readout registry. Coliseum I, M, S, and R refer to instruction, manipulation, spatial, and robustness, respectively. Downstream scores use a 0--100 scale.

\qhsuppsub{S12.1}{Cross-Benchmark Matching and Simulation Rankings}

The main paper shows that benchmark leaderboards can yield different top picks. The supplement gives the complete directional results and candidate-level scores. Here we list shared base-model identities and the raw scores underlying the main simulation rankings.

\qhsuppsettings

The seven shared base models for Dojo and Twin are \qhsuppPiHalf, X-VLA, \qhsuppPiZero, InternVLA-A1, InternVLA-A1.5, RDT, and ABot-M0. We match base-model identity and use each benchmark's own deployed version for downstream scores. A reversal occurs when the two strict rankings order one of the 21 unordered model pairs oppositely. Top-pick regret is evaluated in the shared pool on the target benchmark. The main simulation pool sizes and endpoints are given in \qhsuppref{S11}. The two public Twin score columns report standard and randomized conditions. Other benchmarks use their main downstream outcomes.

\qhsuppresults

\qhsuppdata{S28}
\qhsuppdata{S29}
\qhsuppdata{S30}

\qhsuppconclusion{Models with the same base identities still change order across benchmarks, and regret of the source top pick depends on the transfer direction. Per-candidate \(U\), sensorimotor scores, and downstream results allow recomputation of the target rankings and show how screening gains vary across benchmarks.}

\qhsuppsub{S12.2}{Per-Candidate Scores for Observation Task Coverage}

The main paper summarizes the decisions under different task coverage. We report candidate scores from \qhsuppref{S1.1} so that readers can check which rank positions change.

\qhsuppsettings

Coverage levels A, B, C, and D include 1, 2, 4, and 8 tasks, respectively. Blocks are averaged equally within B0 and B1 separately. For each coverage level, both panels use 16 standard demonstration observations. Scores are matched to both standard and randomized downstream outcomes.

\qhsuppresults

\qhsuppdata{S31}

\qhsuppconclusion{Broader source-task coverage changes scores and some lower-ranked positions while preserving the shortlist for these candidates. This accounts for changes in full-ranking metrics without corresponding changes in regret.}

\qhsuppsub{S12.3}{Candidate Lists for the Readout-Depth Comparison}

Figure~6 of the main paper reports the readout-depth comparison. We list the archived extended pools and their identifiers for reproducing \qhsuppref{S6.2} and \qhsuppref{S1.3}.

\qhsuppsettings

The archived pools contain 20 Dojo, 16 standard Twin, and 12 Casa365 candidates. The main pools in Figure~6 also underwent the common eligibility checks. We retain archived candidate IDs. IDs 29, 33, 35, 36, and 37 correspond to OpenWAM-\(\alpha\), ABot-M0.5, LoopWAM, PatchWAM, and GigaWorld, respectively. The table retains the early world-action entries.

\qhsuppdata{S32}

\qhsuppconclusion{Holding the extended pool fixed makes readout positions comparable. Differences between the main pools reflect factors beyond network depth.}

\qhsuppsection{S13}{Real-Robot Rankings}

Figure~4 and Table~2 of the main paper aggregate several real-robot settings. We document how each checkpoint in the unified ranking matches a platform, tasks, and published records and provide scores within each setting.

\qhsuppsettings

The main records cover six real-robot settings and 92 tasks or object conditions, with 21 checkpoint--setting combinations and 11 distinct sets of weights. The additional dual-arm Franka setting is used only for the task-wise diagnostic in \qhsuppref{S1.2}. See \qhsuppref{S9} for representative task frames.

\qhsuppsub{S13.1}{Public Benchmark Records}

The main paper identifies the real-robot platforms and candidate scope. We provide the full task registry, weight versions, and corresponding public closed-loop records.

\qhsuppsettings

RoboDojo uses six tasks each on ARX X5, Piper, and Piper X, with progress and success matched to Table~2 of the benchmark paper~\qhsuppcite{robodojo}. The three platforms share four frozen scoring configurations. The two OpenPI base weights~\qhsuppcite{pi0,pi05,openpi} are also shared with RoboMIND. The six RoboMIND dual-arm UR5e tasks and six auxiliary dual-arm Franka tasks come from Table~2 of the release~\qhsuppcite{robomind}.

PhAIL v1.0 specialized FR3 uses four object conditions for box-to-box transfer. Strict success requires moving every object in the box. We aggregate within conditions, then weight conditions equally~\qhsuppcite{phail,phailprotocol}. DROID everyday FR3 uses four observation grids of 16 tasks each. Each of the 64 tasks contributes one pre-action observation from its public reference trajectory. Strict success is aggregated within each task and then averaged equally over tasks. The public records contain 67 GR00T, 66 MolmoAct2, and 67 OpenPI \qhsuppPiHalf{} trial trajectories~\qhsuppcite{droid}. The lab independently reproduces OpenPI using the public mirror and applies the tolerance in \qhsuppref{S11}.

\qhsuppdata{S33}
\qhsuppdata{S34}
\qhsuppdata{S35}

\qhsuppconclusion{Each public setting has its own fixed tasks, weights, and terminal adjudication. Registering those matches by embodiment and checkpoint enables aggregation of within-setting outcomes into a unified real-robot ranking.}

\qhsuppsub{S13.2}{Within-Setting Scores and Direct Selection}

The main paper's unified ranking shows aggregated within-setting win rates. We provide each checkpoint's \(U\), downstream performance, and top-pick outcomes by setting, along with the computation rule.

\qhsuppsettings

Let \(i\) index checkpoints, \(c\) denote a shared setting, and \(n_c\geq2\) be its candidate count. Let \(x_{ic}\) be the score of checkpoint \(i\) in that setting, with higher values preferred. The within-setting win rate \(W_{ic}(x)\) awards one point per win and half a point per tie, then divides by the \(n_c-1\) opponents. The sum runs over opponent \(j\), and \(\mathbf{1}\{\cdot\}\) is the indicator of its condition.
\begin{equation}
 W_{ic}(x)=\frac{1}{n_c-1}\sum_{j\ne i}
 \left[\mathbf{1}\{x_{ic}>x_{jc}\}+\tfrac{1}{2}\mathbf{1}\{x_{ic}=x_{jc}\}\right].
\label{qh-supp:eq:win}
\end{equation}
The unified ranking first averages eligible settings for each checkpoint within a protocol, then weights the protocols with observations for that checkpoint equally. The three RoboDojo platforms have equal weight within their protocol. Strict win rates compare task-averaged scores. Task-wise win rates compare individual task scores first, then average over tasks. The top-pick win rate uses strict success for \(x\). Direct selection takes the screening leader with zero verification tasks. We compute direct regret, top-ranked overlap, and full-ranking agreement separately for each setting, with strict success on a 0--100 scale.

\qhsuppresults

\qhsuppdata{S36}
\qhsuppdata{S37}
\qhsuppdata{S38}

\qhsuppconclusion{For selection by overall performance in a setting, \(U\) picks the strongest candidate on ARX X5 and dual-arm UR5e. Top picks can still miss on other platforms, which illustrates the difference between the unified ranking and direct deployment in a specific setting. The DROID candidate records permit separate recomputation of setting-level and task-wise win rates.}

\input{supplement/references.tex}
\par\endgroup

%% file: supplement/task_atlas.tex
\begingroup
\captionsetup{hypcap=false,list=no}
\newcommand{\qhsuppatlasgroup}[1]{%
  \par\smallskip\noindent\textbf{#1}\par\nopagebreak\noindent
}
\noindent
\begin{minipage}{\linewidth}
  \qhsuppatlasgroup{RoboDojo ARX X5}
  \begin{minipage}[t]{0.146\linewidth}
    \centering
    \includegraphics[width=\linewidth]{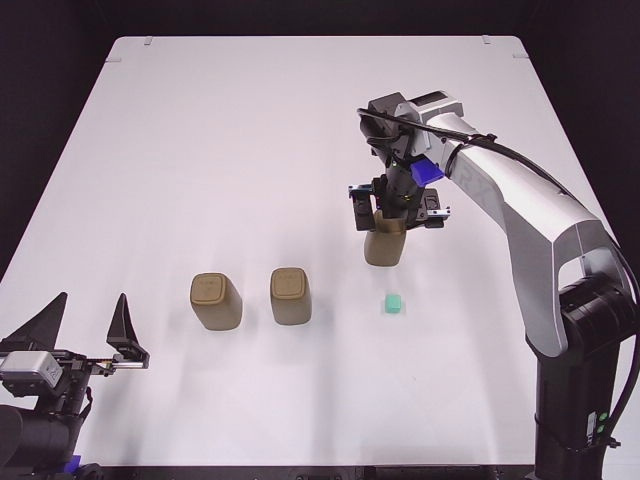}\par
    \vspace{1pt}\footnotesize Cover blocks\par
  \end{minipage}\hspace{0.016\linewidth}%
  \begin{minipage}[t]{0.146\linewidth}
    \centering
    \includegraphics[width=\linewidth]{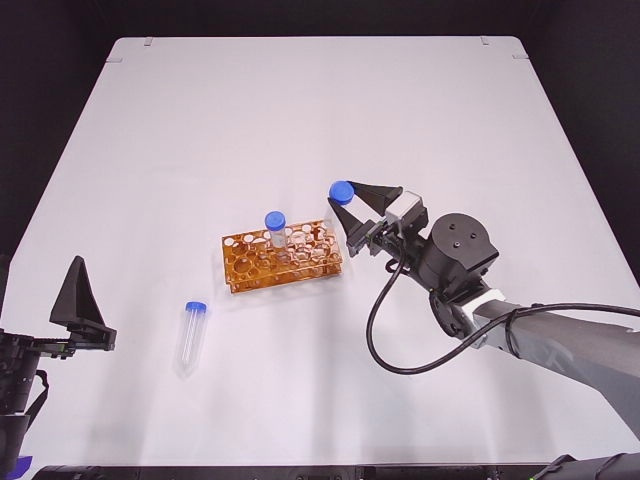}\par
    \vspace{1pt}\footnotesize Insert tube into rack\par
  \end{minipage}\hspace{0.016\linewidth}%
  \begin{minipage}[t]{0.146\linewidth}
    \centering
    \includegraphics[width=\linewidth]{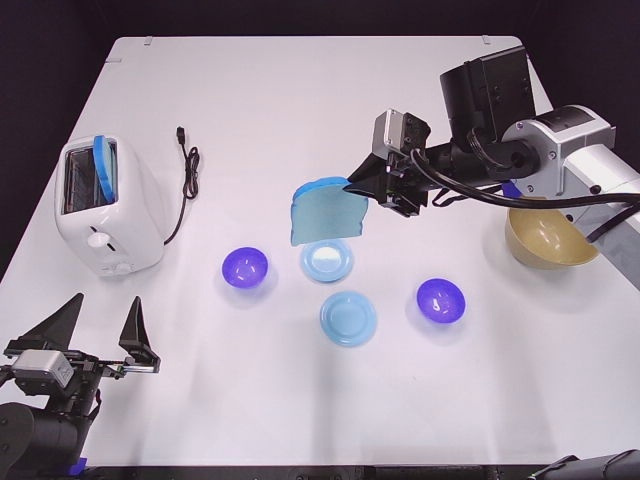}\par
    \vspace{1pt}\footnotesize Toast bread\par
  \end{minipage}\hspace{0.016\linewidth}%
  \begin{minipage}[t]{0.146\linewidth}
    \centering
    \includegraphics[width=\linewidth]{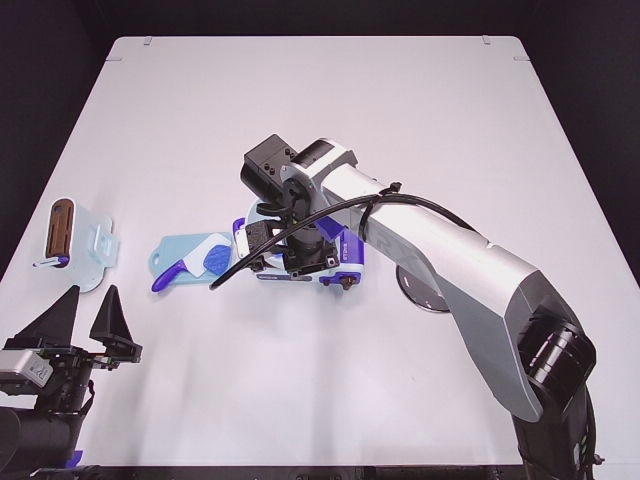}\par
    \vspace{1pt}\footnotesize Prepare food and cover pot\par
  \end{minipage}\hspace{0.016\linewidth}%
  \begin{minipage}[t]{0.146\linewidth}
    \centering
    \includegraphics[width=\linewidth]{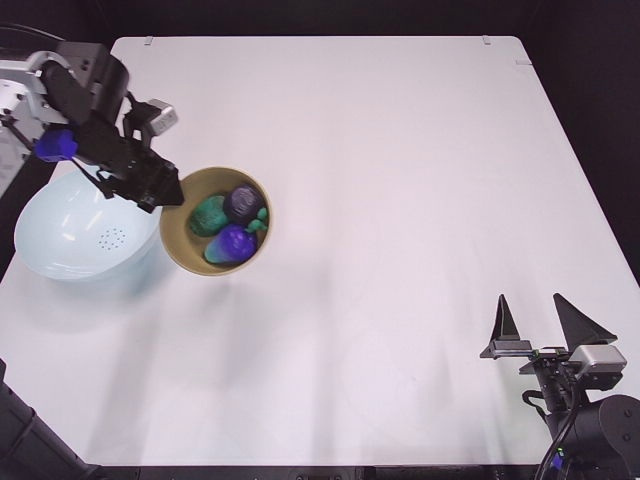}\par
    \vspace{1pt}\footnotesize Load and pour fruit into bowl\par
  \end{minipage}\hspace{0.016\linewidth}%
  \begin{minipage}[t]{0.146\linewidth}
    \centering
    \includegraphics[width=\linewidth]{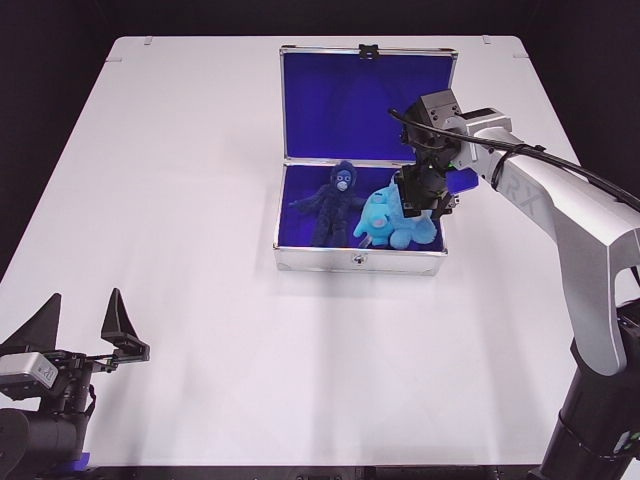}\par
    \vspace{1pt}\footnotesize Load and close safe\par
  \end{minipage}\hspace{0.016\linewidth}%

  \qhsuppatlasgroup{RoboDojo Piper}
  \begin{minipage}[t]{0.146\linewidth}
    \centering
    \includegraphics[width=\linewidth]{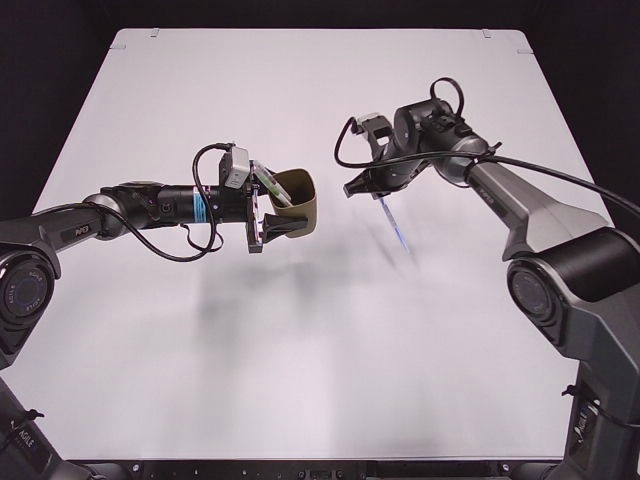}\par
    \vspace{1pt}\footnotesize Put pen in holder\par
  \end{minipage}\hspace{0.016\linewidth}%
  \begin{minipage}[t]{0.146\linewidth}
    \centering
    \includegraphics[width=\linewidth]{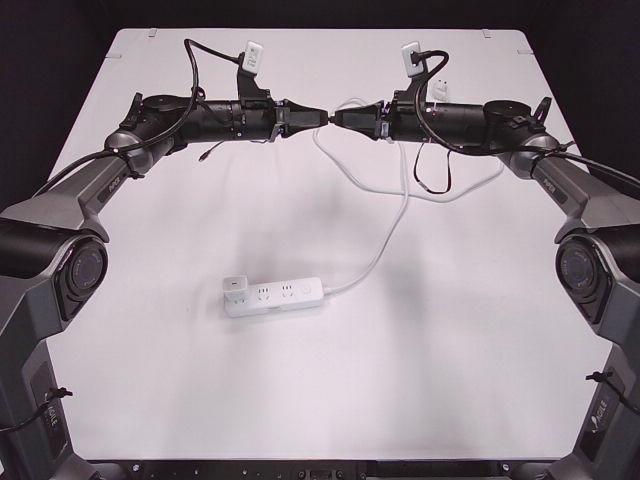}\par
    \vspace{1pt}\footnotesize Connect charger\par
  \end{minipage}\hspace{0.016\linewidth}%
  \begin{minipage}[t]{0.146\linewidth}
    \centering
    \includegraphics[width=\linewidth]{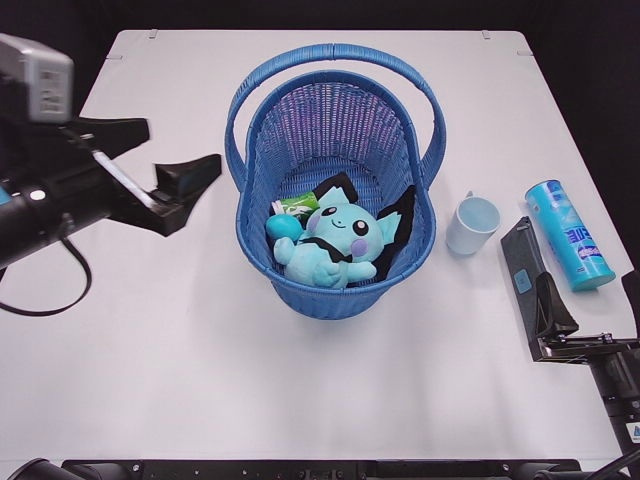}\par
    \vspace{1pt}\footnotesize Put items in basket\par
  \end{minipage}\hspace{0.016\linewidth}%
  \begin{minipage}[t]{0.146\linewidth}
    \centering
    \includegraphics[width=\linewidth]{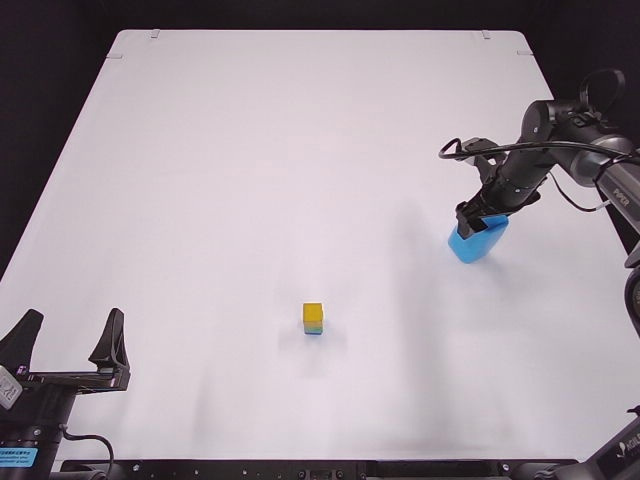}\par
    \vspace{1pt}\footnotesize Stack and cover blocks\par
  \end{minipage}\hspace{0.016\linewidth}%
  \begin{minipage}[t]{0.146\linewidth}
    \centering
    \includegraphics[width=\linewidth]{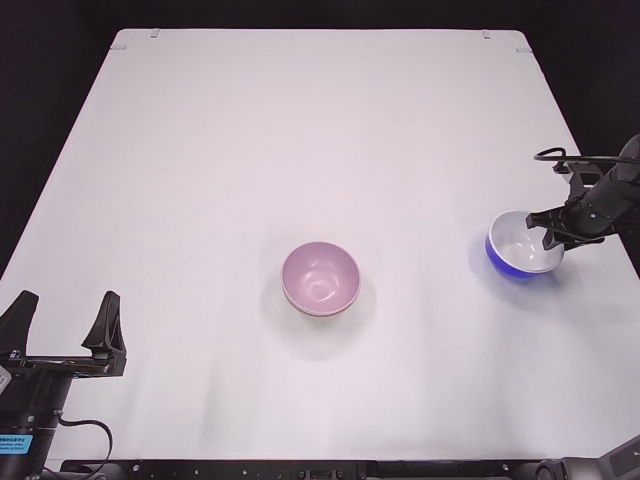}\par
    \vspace{1pt}\footnotesize Nest bowls\par
  \end{minipage}\hspace{0.016\linewidth}%
  \begin{minipage}[t]{0.146\linewidth}
    \centering
    \includegraphics[width=\linewidth]{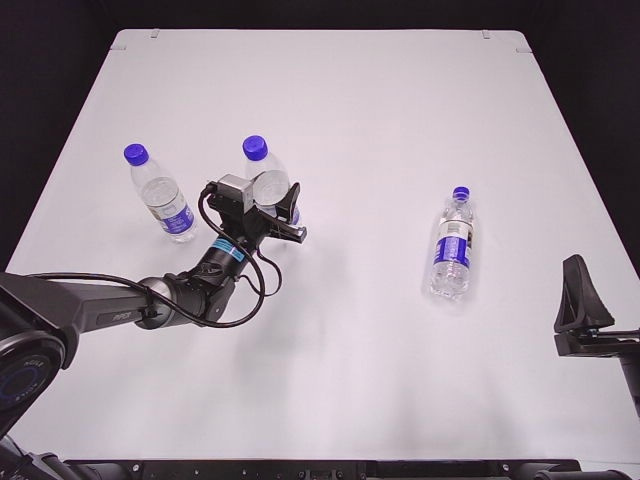}\par
    \vspace{1pt}\footnotesize Right bottle\par
  \end{minipage}\hspace{0.016\linewidth}%

  \qhsuppatlasgroup{RoboDojo Piper X}
  \begin{minipage}[t]{0.146\linewidth}
    \centering
    \includegraphics[width=\linewidth]{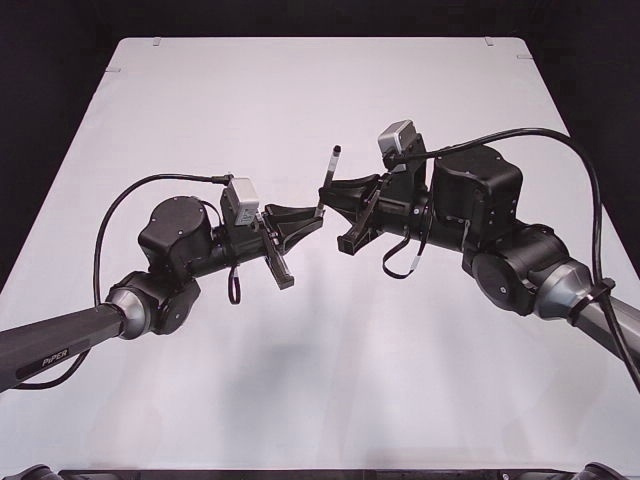}\par
    \vspace{1pt}\footnotesize Cap pen\par
  \end{minipage}\hspace{0.016\linewidth}%
  \begin{minipage}[t]{0.146\linewidth}
    \centering
    \includegraphics[width=\linewidth]{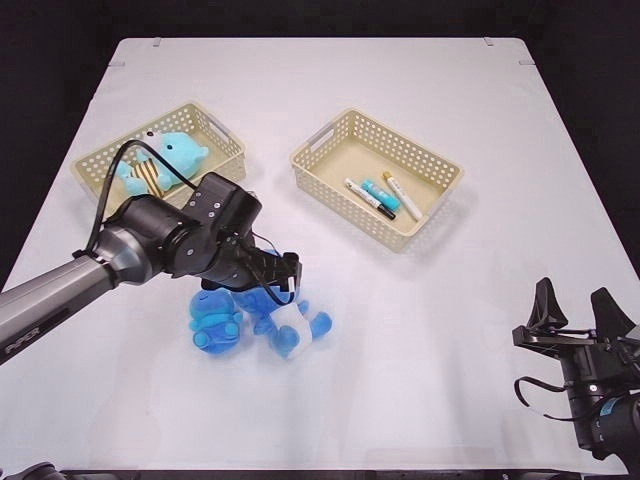}\par
    \vspace{1pt}\footnotesize Sort objects\par
  \end{minipage}\hspace{0.016\linewidth}%
  \begin{minipage}[t]{0.146\linewidth}
    \centering
    \includegraphics[width=\linewidth]{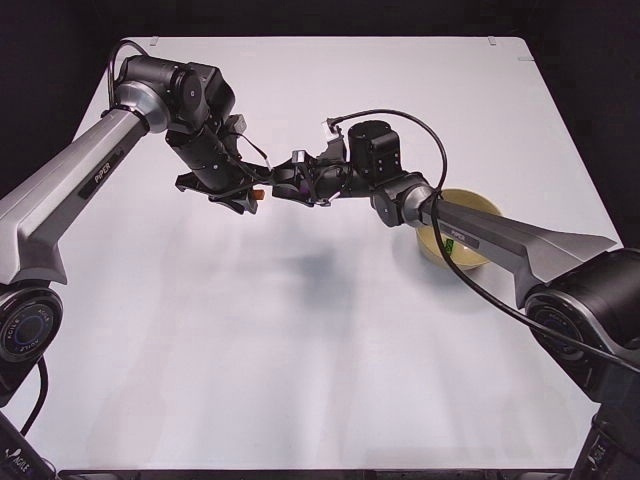}\par
    \vspace{1pt}\footnotesize Disassemble LEGO\par
  \end{minipage}\hspace{0.016\linewidth}%
  \begin{minipage}[t]{0.146\linewidth}
    \centering
    \includegraphics[width=\linewidth]{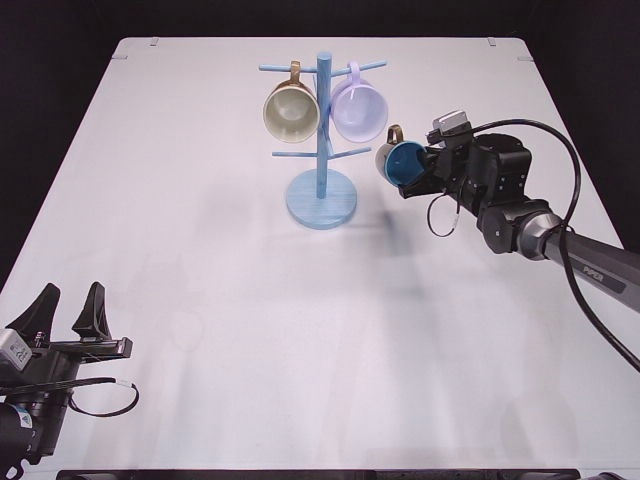}\par
    \vspace{1pt}\footnotesize Hang cup\par
  \end{minipage}\hspace{0.016\linewidth}%
  \begin{minipage}[t]{0.146\linewidth}
    \centering
    \includegraphics[width=\linewidth]{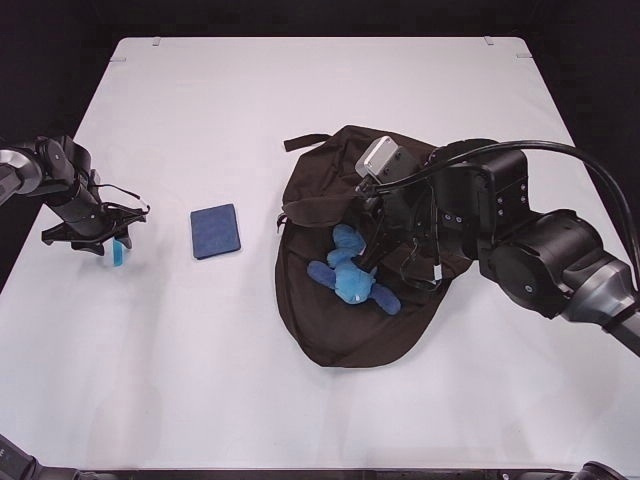}\par
    \vspace{1pt}\footnotesize Pack backpack\par
  \end{minipage}\hspace{0.016\linewidth}%
  \begin{minipage}[t]{0.146\linewidth}
    \centering
    \includegraphics[width=\linewidth]{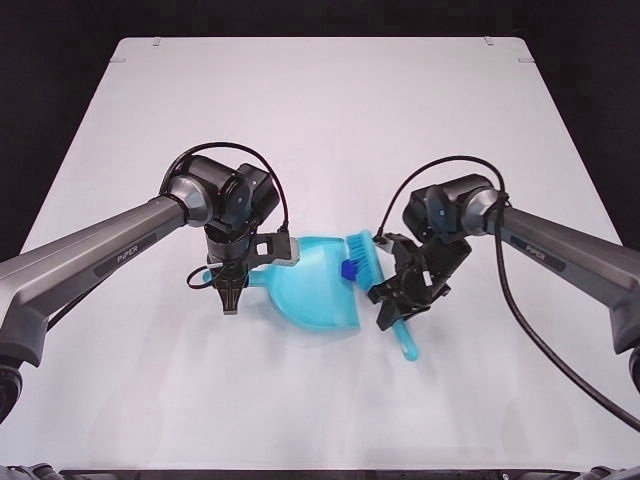}\par
    \vspace{1pt}\footnotesize Sweep blocks together\par
  \end{minipage}\hspace{0.016\linewidth}%

  \qhsuppatlasgroup{RoboMIND dual-arm UR5e}
  \begin{minipage}[t]{0.146\linewidth}
    \centering
    \includegraphics[width=\linewidth]{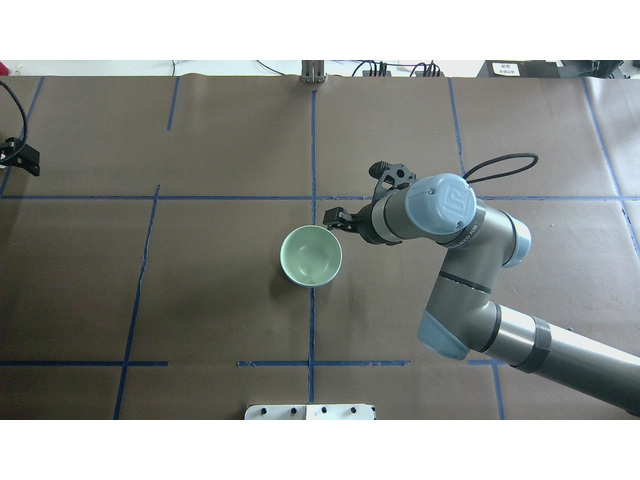}\par
    \vspace{1pt}\footnotesize UR1 Nest bowls\par
  \end{minipage}\hspace{0.016\linewidth}%
  \begin{minipage}[t]{0.146\linewidth}
    \centering
    \includegraphics[width=\linewidth]{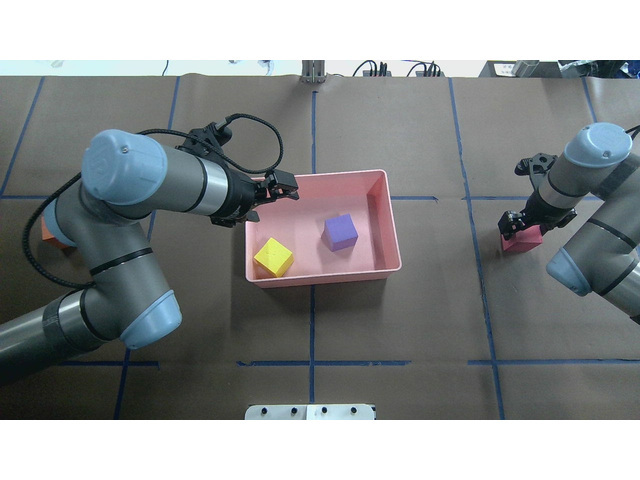}\par
    \vspace{1pt}\footnotesize UR2 Put blocks in box\par
  \end{minipage}\hspace{0.016\linewidth}%
  \begin{minipage}[t]{0.146\linewidth}
    \centering
    \includegraphics[width=\linewidth]{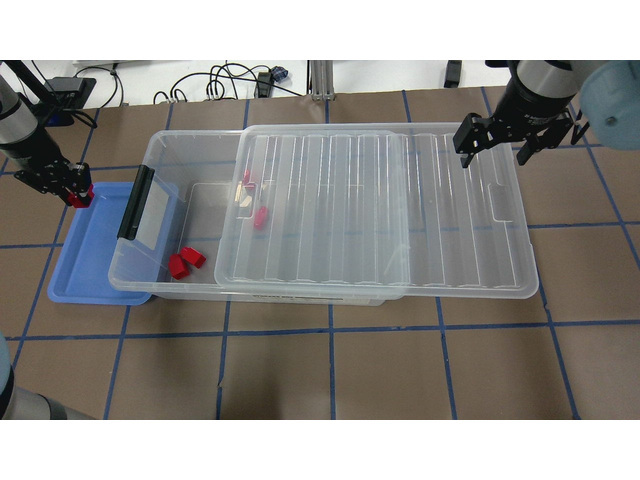}\par
    \vspace{1pt}\footnotesize UR3 Open box and retrieve blocks\par
  \end{minipage}\hspace{0.016\linewidth}%
  \begin{minipage}[t]{0.146\linewidth}
    \centering
    \includegraphics[width=\linewidth]{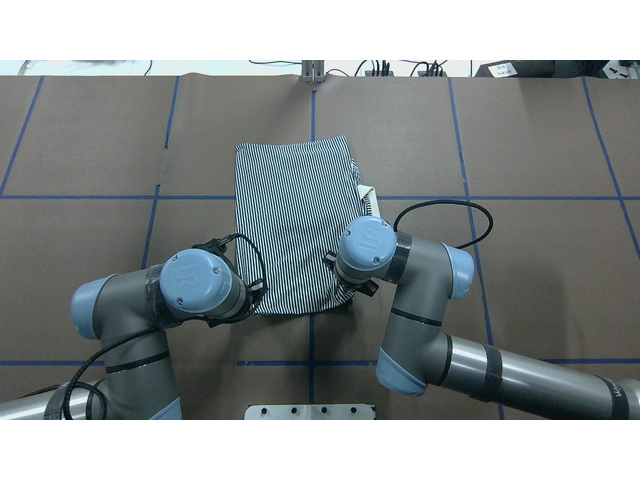}\par
    \vspace{1pt}\footnotesize UR4 Fold clothes\par
  \end{minipage}\hspace{0.016\linewidth}%
  \begin{minipage}[t]{0.146\linewidth}
    \centering
    \includegraphics[width=\linewidth]{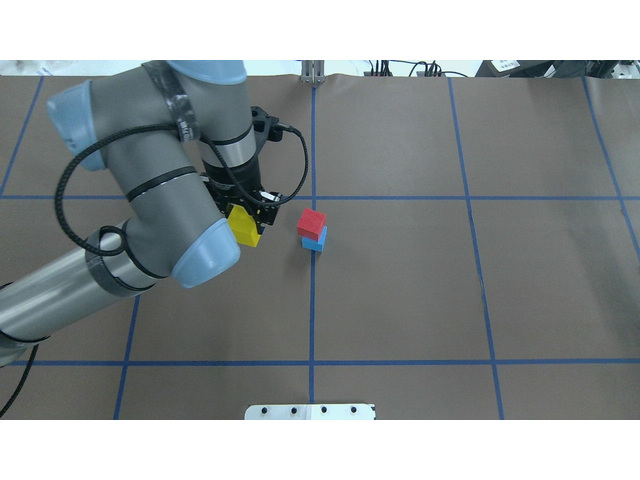}\par
    \vspace{1pt}\footnotesize UR5 Stack colored blocks\par
  \end{minipage}\hspace{0.016\linewidth}%
  \begin{minipage}[t]{0.146\linewidth}
    \centering
    \includegraphics[width=\linewidth]{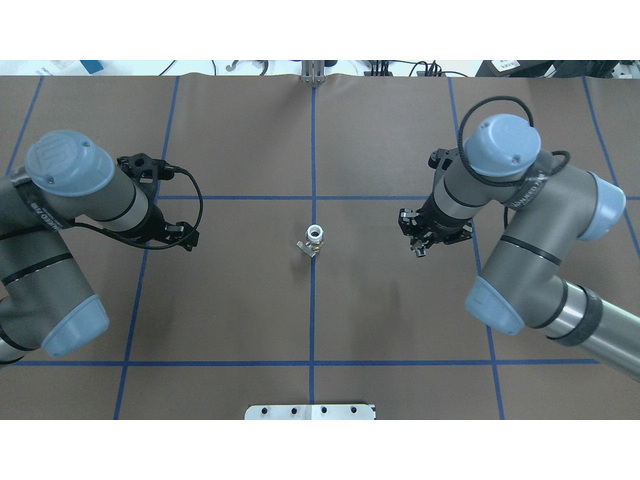}\par
    \vspace{1pt}\footnotesize UR6 Assemble valve fittings\par
  \end{minipage}\hspace{0.016\linewidth}%

  \qhsuppatlasgroup{RoboMIND dual-arm Franka}
  \begin{minipage}[t]{0.146\linewidth}
    \centering
    \includegraphics[width=\linewidth]{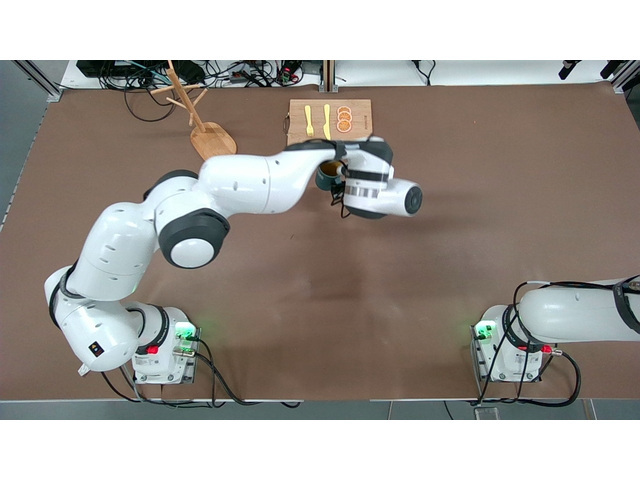}\par
    \vspace{1pt}\footnotesize FR1 Pass and hang cup\par
  \end{minipage}\hspace{0.016\linewidth}%
  \begin{minipage}[t]{0.146\linewidth}
    \centering
    \includegraphics[width=\linewidth]{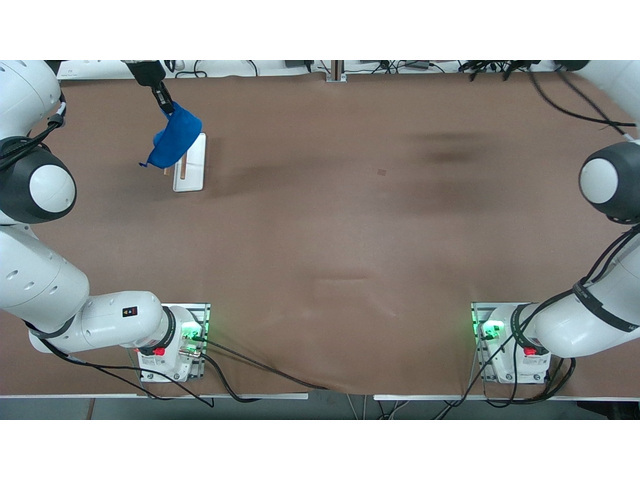}\par
    \vspace{1pt}\footnotesize FR2 Pass and hang towel\par
  \end{minipage}\hspace{0.016\linewidth}%
  \begin{minipage}[t]{0.146\linewidth}
    \centering
    \includegraphics[width=\linewidth]{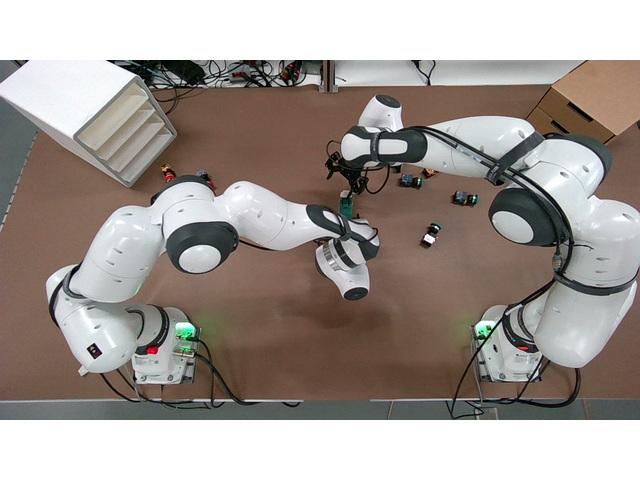}\par
    \vspace{1pt}\footnotesize FR3 Operate load switch\par
  \end{minipage}\hspace{0.016\linewidth}%
  \begin{minipage}[t]{0.146\linewidth}
    \centering
    \includegraphics[width=\linewidth]{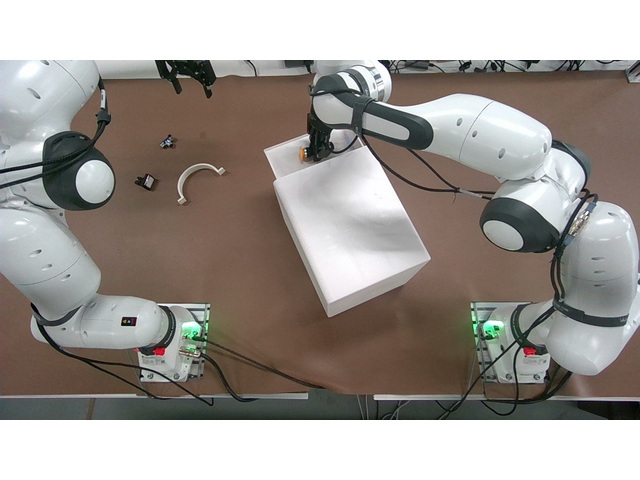}\par
    \vspace{1pt}\footnotesize FR4 Retrieve button from cabinet\par
  \end{minipage}\hspace{0.016\linewidth}%
  \begin{minipage}[t]{0.146\linewidth}
    \centering
    \includegraphics[width=\linewidth]{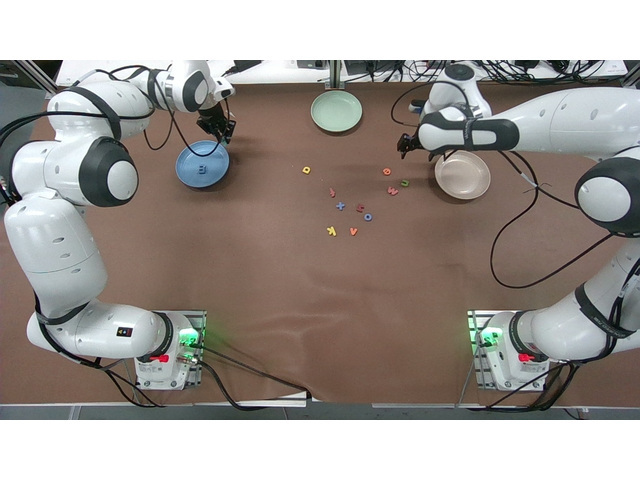}\par
    \vspace{1pt}\footnotesize FR5 Sort letters by group\par
  \end{minipage}\hspace{0.016\linewidth}%
  \begin{minipage}[t]{0.146\linewidth}
    \centering
    \includegraphics[width=\linewidth]{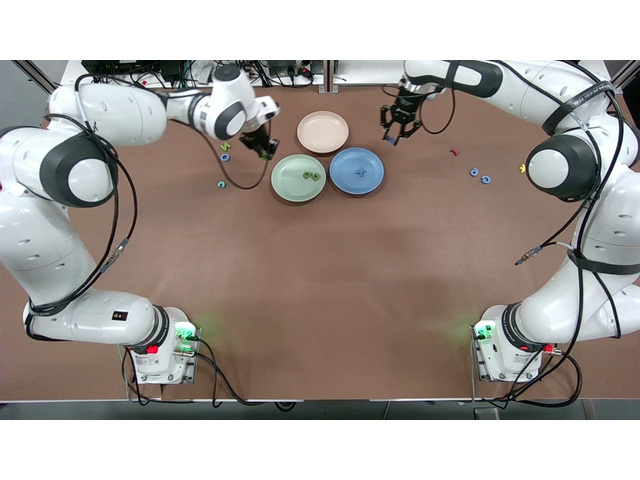}\par
    \vspace{1pt}\footnotesize FR6 Sort letters by color\par
  \end{minipage}\hspace{0.016\linewidth}%

  \captionof{figure}{Representative task inputs from RoboDojo and RoboMIND. RoboDojo uses head-camera views, and RoboMIND uses overhead views~\qhsuppcite{robodojo,robomind}. Dual-arm Franka is used for the task-wise diagnostic.}
  \label{qh-supp:fig:atlas-public}
\end{minipage}\par
\medskip

\noindent
\begin{minipage}{\linewidth}
  \qhsuppatlasgroup{PhAIL box-to-box transfer}
  \begin{minipage}[t]{0.146\linewidth}
    \centering
    \includegraphics[width=\linewidth]{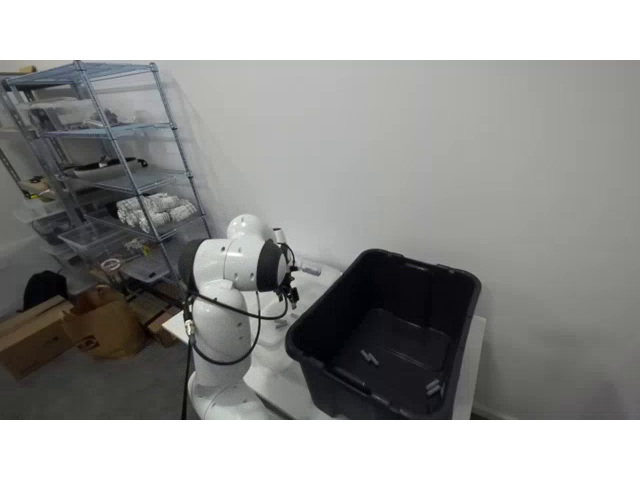}\par
    \vspace{1pt}\footnotesize Battery\par
  \end{minipage}\hspace{0.016\linewidth}%
  \begin{minipage}[t]{0.146\linewidth}
    \centering
    \includegraphics[width=\linewidth]{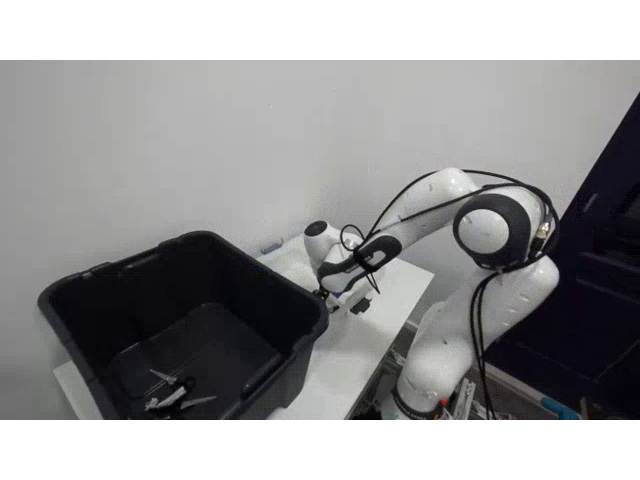}\par
    \vspace{1pt}\footnotesize Scissors\par
  \end{minipage}\hspace{0.016\linewidth}%
  \begin{minipage}[t]{0.146\linewidth}
    \centering
    \includegraphics[width=\linewidth]{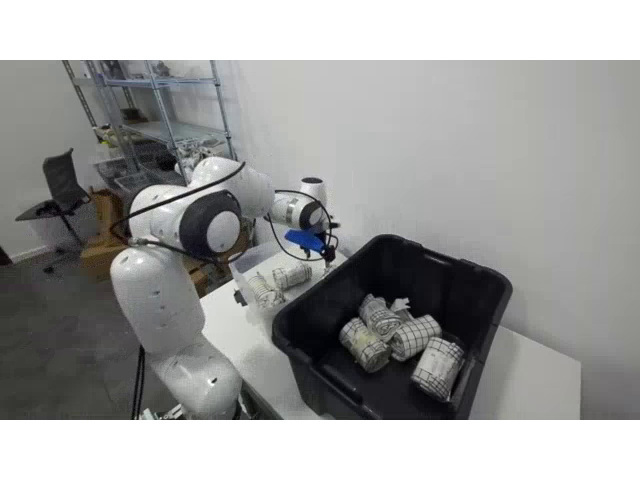}\par
    \vspace{1pt}\footnotesize Towel\par
  \end{minipage}\hspace{0.016\linewidth}%
  \begin{minipage}[t]{0.146\linewidth}
    \centering
    \includegraphics[width=\linewidth]{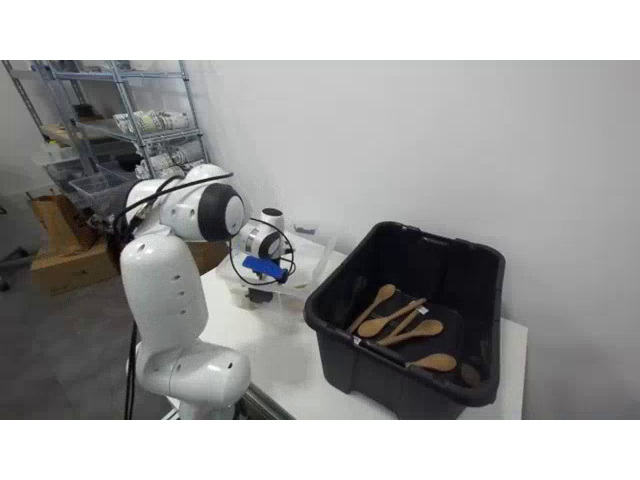}\par
    \vspace{1pt}\footnotesize Wooden spoon\par
  \end{minipage}\hspace{0.016\linewidth}%

  \qhsuppatlasgroup{Lab FR3}
  \begin{minipage}[t]{0.146\linewidth}
    \centering
    \includegraphics[width=\linewidth]{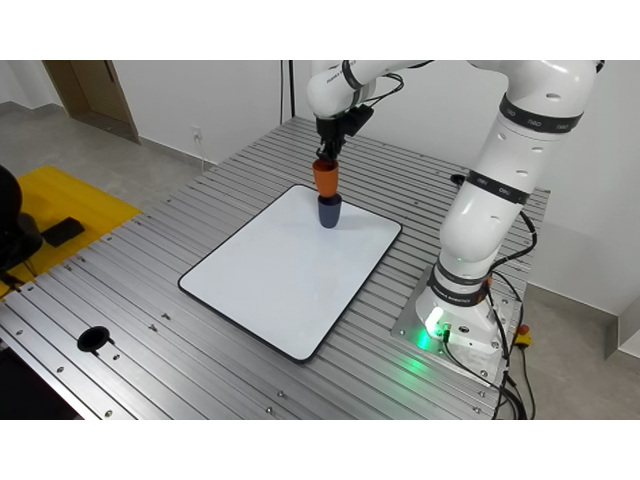}\par
    \vspace{1pt}\footnotesize Nest cups\par
  \end{minipage}\hspace{0.016\linewidth}%
  \begin{minipage}[t]{0.146\linewidth}
    \centering
    \includegraphics[width=\linewidth]{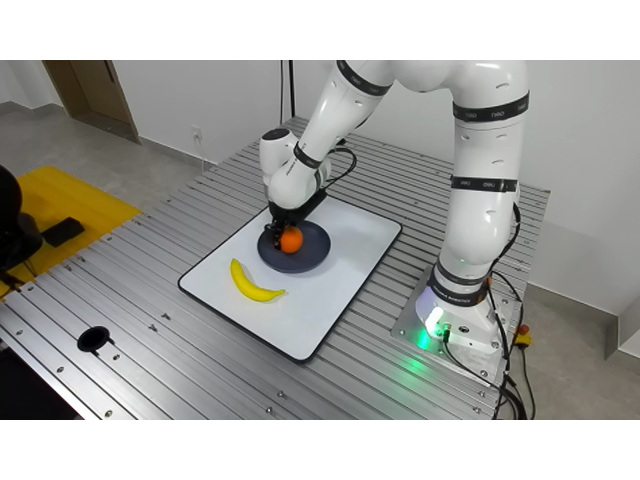}\par
    \vspace{1pt}\footnotesize Place orange on plate\par
  \end{minipage}\hspace{0.016\linewidth}%
  \begin{minipage}[t]{0.146\linewidth}
    \centering
    \includegraphics[width=\linewidth]{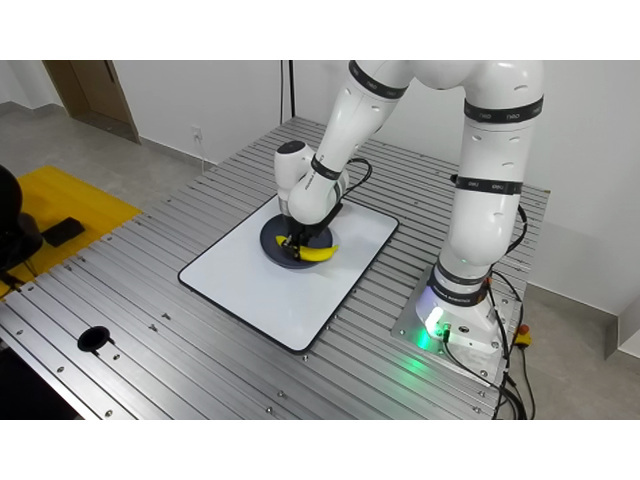}\par
    \vspace{1pt}\footnotesize Place banana on plate\par
  \end{minipage}\hspace{0.016\linewidth}%
  \begin{minipage}[t]{0.146\linewidth}
    \centering
    \includegraphics[width=\linewidth]{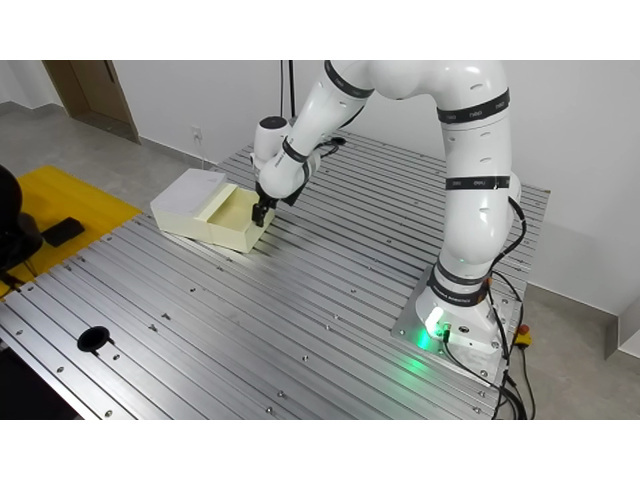}\par
    \vspace{1pt}\footnotesize Close drawer\par
  \end{minipage}\hspace{0.016\linewidth}%
  \begin{minipage}[t]{0.146\linewidth}
    \centering
    \includegraphics[width=\linewidth]{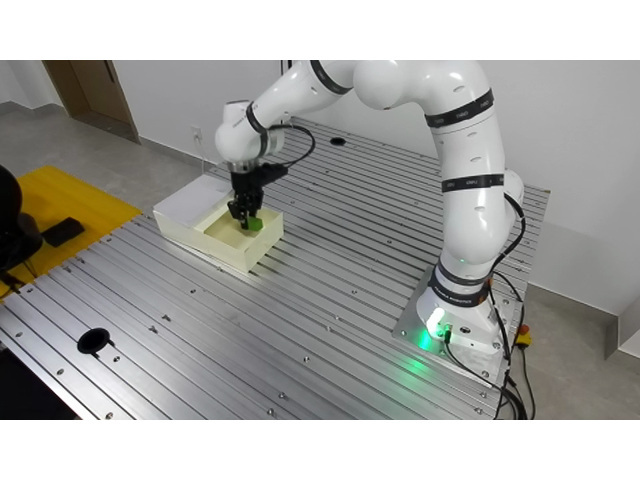}\par
    \vspace{1pt}\footnotesize Put block in drawer and close it\par
  \end{minipage}\hspace{0.016\linewidth}%

  \qhsuppatlasgroup{DROID, easy}
  \begin{minipage}[t]{0.146\linewidth}
    \centering
    \includegraphics[width=\linewidth]{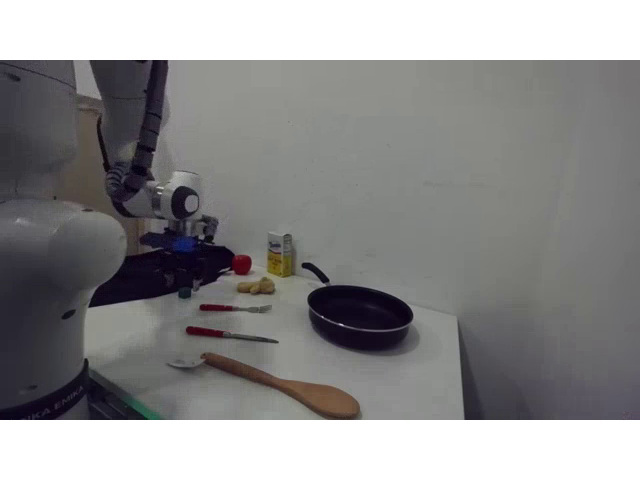}\par
    \vspace{1pt}\footnotesize Put green block in pot\par
  \end{minipage}\hspace{0.016\linewidth}%
  \begin{minipage}[t]{0.146\linewidth}
    \centering
    \includegraphics[width=\linewidth]{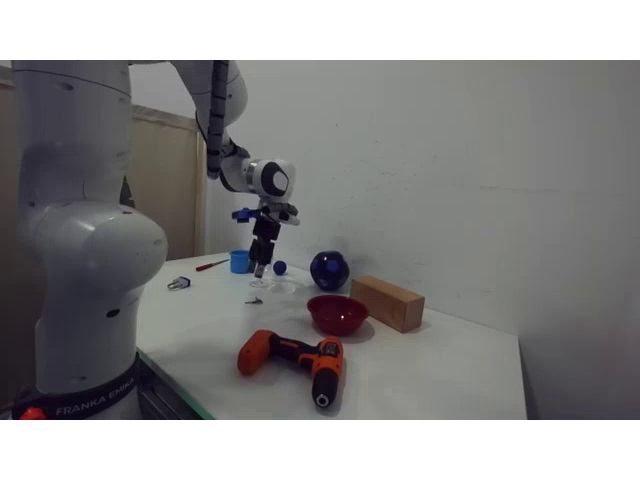}\par
    \vspace{1pt}\footnotesize Put key in bowl\par
  \end{minipage}\hspace{0.016\linewidth}%
  \begin{minipage}[t]{0.146\linewidth}
    \centering
    \includegraphics[width=\linewidth]{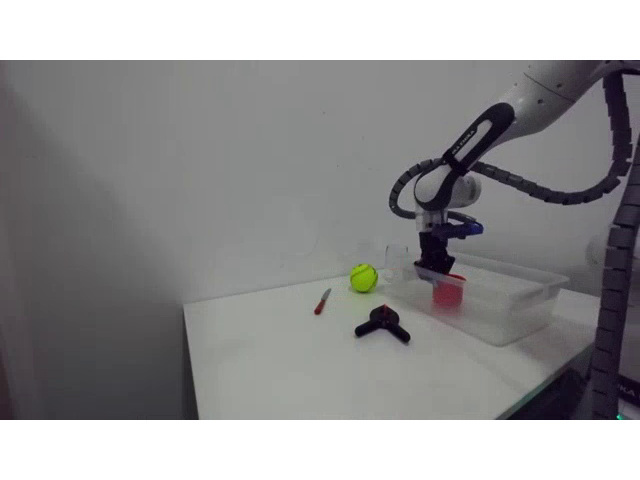}\par
    \vspace{1pt}\footnotesize Put red cup in box\par
  \end{minipage}\hspace{0.016\linewidth}%
  \begin{minipage}[t]{0.146\linewidth}
    \centering
    \includegraphics[width=\linewidth]{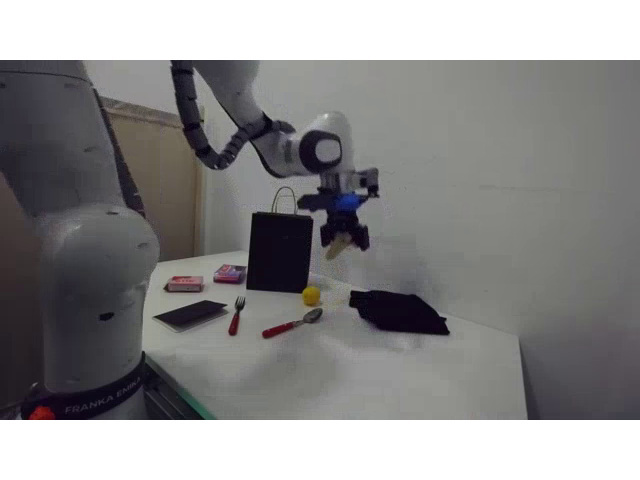}\par
    \vspace{1pt}\footnotesize Put toy in bag\par
  \end{minipage}\hspace{0.016\linewidth}%

  \qhsuppatlasgroup{DROID, medium}
  \begin{minipage}[t]{0.146\linewidth}
    \centering
    \includegraphics[width=\linewidth]{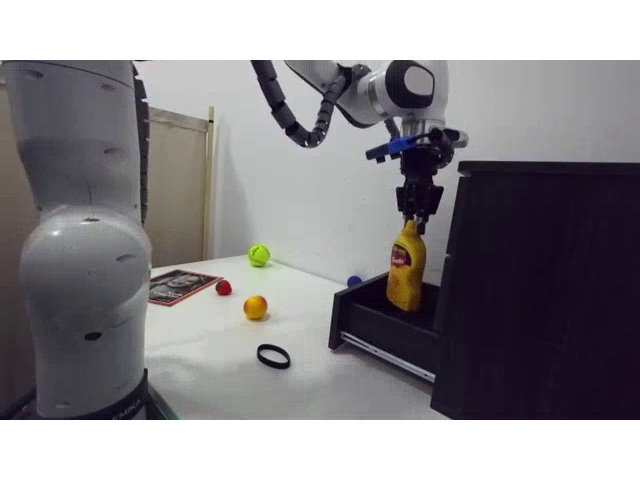}\par
    \vspace{1pt}\footnotesize Put bottle in drawer\par
  \end{minipage}\hspace{0.016\linewidth}%
  \begin{minipage}[t]{0.146\linewidth}
    \centering
    \includegraphics[width=\linewidth]{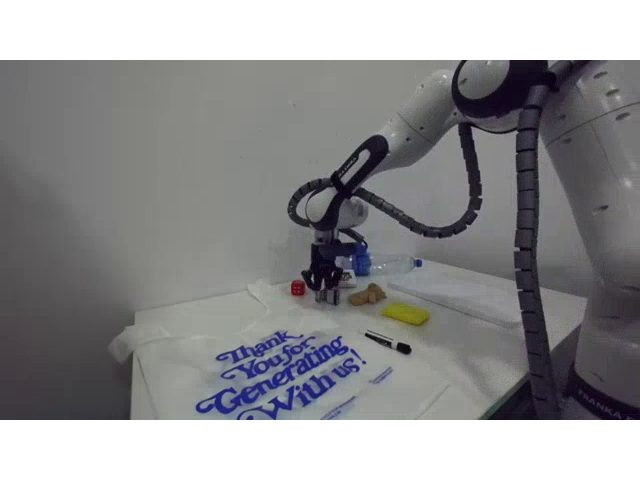}\par
    \vspace{1pt}\footnotesize Place key on tray\par
  \end{minipage}\hspace{0.016\linewidth}%
  \begin{minipage}[t]{0.146\linewidth}
    \centering
    \includegraphics[width=\linewidth]{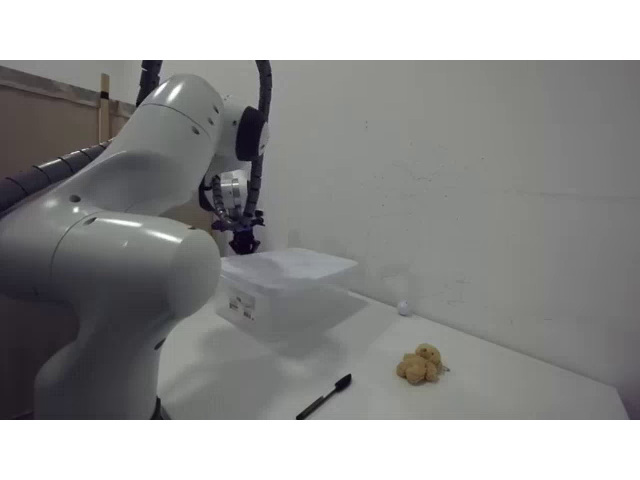}\par
    \vspace{1pt}\footnotesize Press lid\par
  \end{minipage}\hspace{0.016\linewidth}%
  \begin{minipage}[t]{0.146\linewidth}
    \centering
    \includegraphics[width=\linewidth]{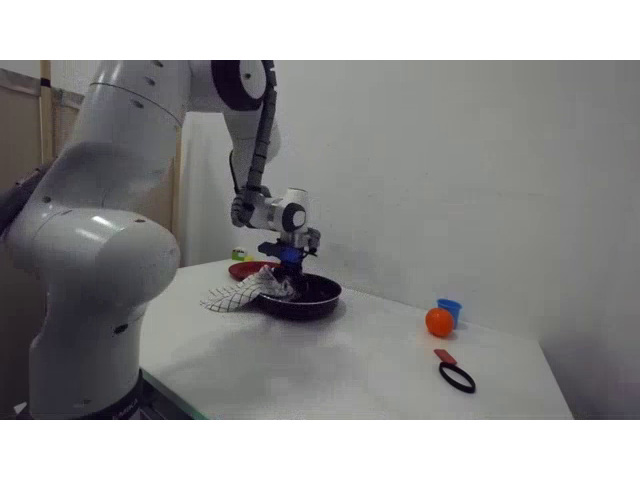}\par
    \vspace{1pt}\footnotesize Wipe pot with towel\par
  \end{minipage}\hspace{0.016\linewidth}%

  \qhsuppatlasgroup{DROID, hard}
  \begin{minipage}[t]{0.146\linewidth}
    \centering
    \includegraphics[width=\linewidth]{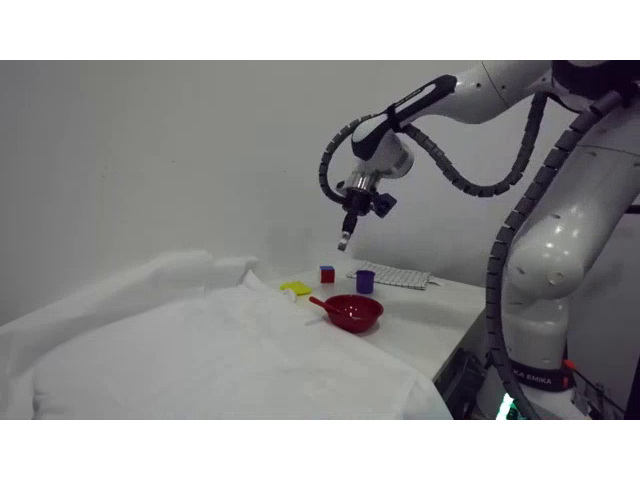}\par
    \vspace{1pt}\footnotesize Move spoon from bowl to cup\par
  \end{minipage}\hspace{0.016\linewidth}%
  \begin{minipage}[t]{0.146\linewidth}
    \centering
    \includegraphics[width=\linewidth]{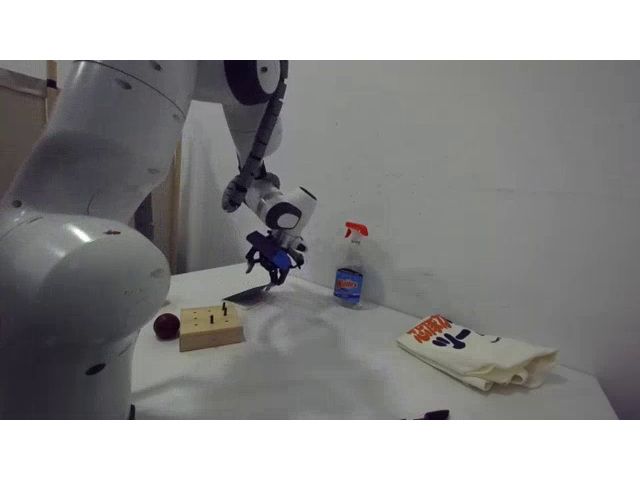}\par
    \vspace{1pt}\footnotesize Open book\par
  \end{minipage}\hspace{0.016\linewidth}%
  \begin{minipage}[t]{0.146\linewidth}
    \centering
    \includegraphics[width=\linewidth]{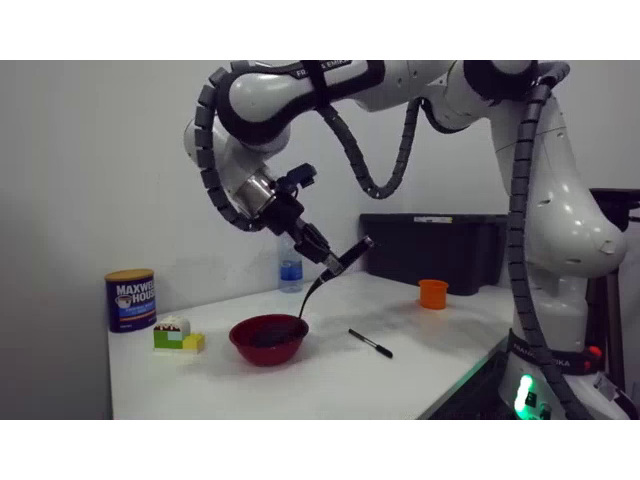}\par
    \vspace{1pt}\footnotesize Stir in bowl with spatula\par
  \end{minipage}\hspace{0.016\linewidth}%
  \begin{minipage}[t]{0.146\linewidth}
    \centering
    \includegraphics[width=\linewidth]{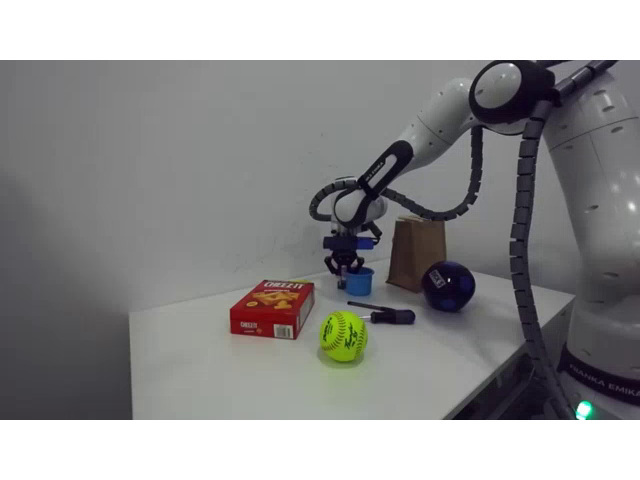}\par
    \vspace{1pt}\footnotesize Pick up pen and move cup\par
  \end{minipage}\hspace{0.016\linewidth}%

  \qhsuppatlasgroup{DROID, very hard}
  \begin{minipage}[t]{0.146\linewidth}
    \centering
    \includegraphics[width=\linewidth]{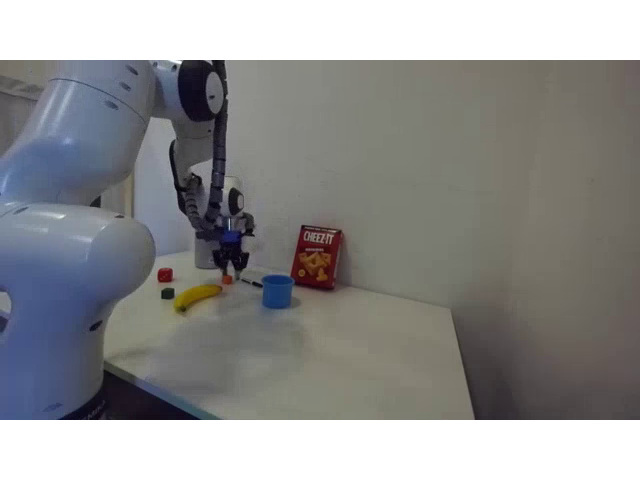}\par
    \vspace{1pt}\footnotesize Put block in cup\par
  \end{minipage}\hspace{0.016\linewidth}%
  \begin{minipage}[t]{0.146\linewidth}
    \centering
    \includegraphics[width=\linewidth]{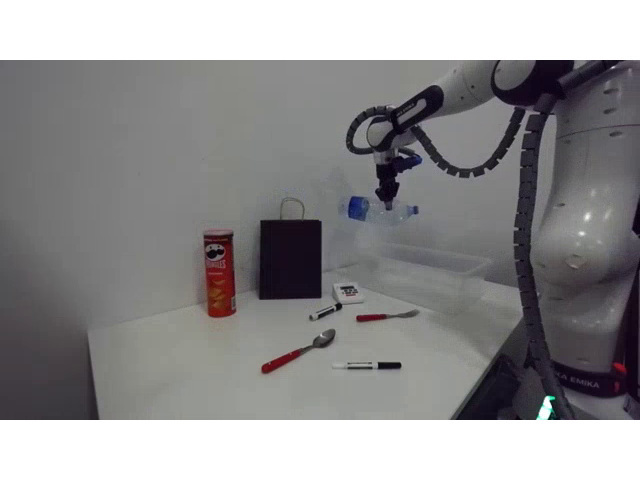}\par
    \vspace{1pt}\footnotesize Put bottle in box\par
  \end{minipage}\hspace{0.016\linewidth}%
  \begin{minipage}[t]{0.146\linewidth}
    \centering
    \includegraphics[width=\linewidth]{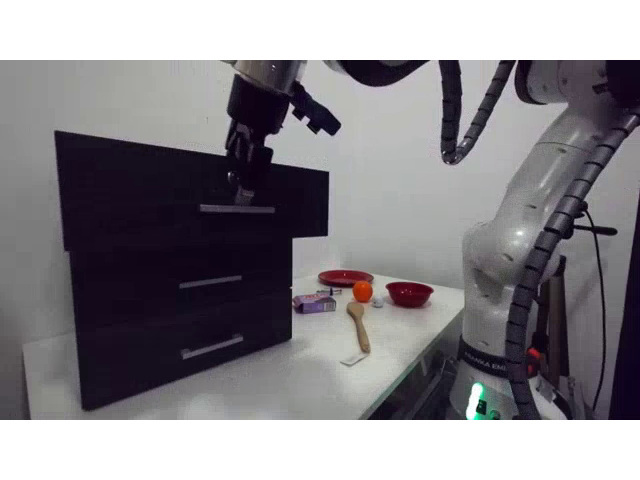}\par
    \vspace{1pt}\footnotesize Open drawer\par
  \end{minipage}\hspace{0.016\linewidth}%
  \begin{minipage}[t]{0.146\linewidth}
    \centering
    \includegraphics[width=\linewidth]{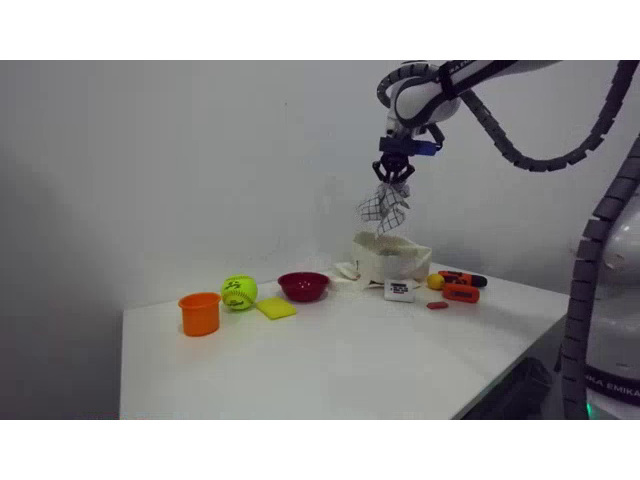}\par
    \vspace{1pt}\footnotesize Put towel in tote bag\par
  \end{minipage}\hspace{0.016\linewidth}%

  \captionof{figure}{Representative PhAIL, lab FR3, and difficulty-stratified DROID task inputs. Lab FR3 uses a third-person camera. PhAIL and DROID use external views from public replays~\qhsuppcite{phail,droid}. Expected task score cutoffs for the DROID tiers are 60\%, 40\%, and 20\%~\qhsuppcite{phailabout}.}
  \label{qh-supp:fig:atlas-fr3}
\end{minipage}\par
\endgroup

%% file: supplement/references.tex
\begin{qhsuppbibliography}
\qhsuppbibitem{cka} Simon Kornblith, Mohammad Norouzi, Honglak Lee, and Geoffrey Hinton. Similarity of neural network representations revisited. ICML, PMLR 97:3519--3529, 2019.
\qhsuppbibitem{rbo} William Webber, Alistair Moffat, and Justin Zobel. A similarity measure for indefinite rankings. ACM Transactions on Information Systems, 28(4):20:1--20:38, 2010.
\qhsuppbibitem{rboties} Matteo Corsi and Juli\'an Urbano. The treatment of ties in rank-biased overlap. SIGIR, 2024. arXiv:2406.07121.
\qhsuppbibitem{sensorimotor} Yunfei Xie, Howard H. Qian, Shiyi Lan, Kaiyu Hang, and Chen Wei. Sensorimotor alignment: A platonic proxy for embodied policy success. arXiv:2610.31670, 2026.
\qhsuppbibitem{platonic} Minyoung Huh, Brian Cheung, Tongzhou Wang, and Phillip Isola. Position: The platonic representation hypothesis. ICML, PMLR 235:20617--20642, 2024.
\qhsuppbibitem{dtw} Hiroaki Sakoe and Seibi Chiba. Dynamic programming algorithm optimization for spoken word recognition. IEEE Transactions on Acoustics, Speech, and Signal Processing, 26(1):43--49, 1978.
\qhsuppbibitem{flowmatch} Yaron Lipman, Ricky T. Q. Chen, Heli Ben-Hamu, Maximilian Nickel, and Matt Le. Flow matching for generative modeling. ICLR, 2023.

\qhsuppbibitem{robodojo} Tianxing Chen, Yue Chen, Zixuan Li, et~al. RoboDojo: A unified sim-and-real benchmark for comprehensive evaluation of generalist robot manipulation policies. arXiv:2607.04434v1, 2026.
\qhsuppbibitem{robotwin} Tianxing Chen, Zanxin Chen, Baijun Chen, et~al. RoboTwin 2.0: A scalable data generator and benchmark with strong domain randomization for robust bimanual robotic manipulation. ICML, PMLR 306:13673--13699, 2026.
\qhsuppbibitem{robocasa365} Soroush Nasiriany, Sepehr Nasiriany, Abhiram Maddukuri, and Yuke Zhu. RoboCasa365: A large-scale simulation framework for training and benchmarking generalist robots. ICLR, 2026. arXiv:2603.04356.
\qhsuppbibitem{robocoliseum} Da Huang, Jichao Wang, Junhui Wu, et~al. Frontier LLMs enter the world of robotics: A cross-model evaluation on RoboColiseum. arXiv:2610.27865, 2026.
\qhsuppbibitem{robomind} Chengkai Hou, Kun Wu, Jiaming Liu, et~al. RoboMIND 2.0: A multimodal, bimanual mobile manipulation dataset for generalizable embodied intelligence. arXiv:2512.24653v3, 2026.
\qhsuppbibitem{phail} Positronic Robotics. Pick and Place. Physical AI Leaderboard v1.0, Franka FR3 public evaluation and rollout records, 2026.
\qhsuppbibitem{phailprotocol} Positronic Robotics. Physical AI Leaderboard. Version 1.0 white paper, 2026.
\qhsuppbibitem{droid} Positronic Robotics. DROID: Everyday tasks on Franka FR3. Physical AI Leaderboard, public evaluation and rollout records, 2026.
\qhsuppbibitem{phailabout} Positronic Robotics. About the Physical AI Leaderboard. PhAIL documentation on evaluation metrics and task difficulty, 2026.
\qhsuppbibitem{droiddataset} Alexander Khazatsky, Karl Pertsch, Suraj Nair, et~al. DROID: A large-scale in-the-wild robot manipulation dataset. Robotics: Science and Systems, 2024.
\qhsuppbibitem{libero} Bo Liu, Yifeng Zhu, Chongkai Gao, Yihao Feng, Qiang Liu, Yuke Zhu, and Peter Stone. LIBERO: Benchmarking knowledge transfer for lifelong robot learning. NeurIPS Datasets and Benchmarks, 2023.
\qhsuppbibitem{simpler} Xuanlin Li, Kyle Hsu, Jiayuan Gu, et~al. Evaluating real-world robot manipulation policies in simulation. CoRL, PMLR 270:3705--3728, 2025.

\qhsuppbibitem{grootn17} NVIDIA. Isaac GR00T N1.7. Official model cards for the GR00T-N1.7-3B base and GR00T-N1.7-DROID policy releases, 2026.
\qhsuppbibitem{pi0} Kevin Black, Noah Brown, Danny Driess, et~al. \qhsuppPiZero{}: A vision-language-action flow model for general robot control. arXiv:2410.24164, 2024.
\qhsuppbibitem{pi05} Kevin Black, Noah Brown, James Darpinian, et~al. \qhsuppPiHalf{}: A vision-language-action model with open-world generalization. CoRL, PMLR 305:17--40, 2025.
\qhsuppbibitem{openpi} Physical Intelligence. OpenPI: Open-source robot policies from Physical Intelligence. Software and checkpoint documentation, including the \texttt{pi0\_base} and \texttt{pi05\_base} releases.
\qhsuppbibitem{xvla} Jinliang Zheng, Jianxiong Li, Zhihao Wang, et~al. X-VLA: Soft-prompted transformer as scalable cross-embodiment vision-language-action model. arXiv:2510.10274, 2025.
\qhsuppbibitem{internvlaa1} Junhao Cai, Zetao Cai, Jiafei Cao, et~al. InternVLA-A1: Unifying understanding, generation and action for robotic manipulation. arXiv:2601.02456, 2026.
\qhsuppbibitem{xr1} Shichao Fan, Kun Wu, Zhengping Che, et~al. XR-1: Towards versatile vision-language-action models via learning unified vision-motion representations. ICML, PMLR 306:28838--28882, 2026.
\qhsuppbibitem{smolvla} Mustafa Shukor, Dana Aubakirova, Francesco Capuano, et~al. SmolVLA: A vision-language-action model for affordable and efficient robotics. arXiv:2506.01844, 2025.
\qhsuppbibitem{molmoact2} Haoquan Fang, Jiafei Duan, Donovan Clay, et~al. MolmoAct2: Action reasoning models for real-world deployment. arXiv:2605.02881, 2026.
\qhsuppbibitem{rdt} Songming Liu, Lingxuan Wu, Bangguo Li, et~al. RDT-1B: A diffusion foundation model for bimanual manipulation. arXiv:2410.07864, 2024.
\qhsuppbibitem{openwam} Yuran Wang, Siqiao Huang, Mingleyang Li, et~al. OpenWAM: An open, modular exploration towards systematic world-action model pretraining. arXiv:2609.07398, 2026.
\qhsuppbibitem{acot} Linqing Zhong, Yi Liu, Yifei Wei, et~al. ACoT-VLA: Action chain-of-thought for vision-language-action models. CVPR, 2026. arXiv:2601.11404.
\end{qhsuppbibliography}